\documentclass{article}

\usepackage{microtype}
\usepackage{graphicx}
\usepackage{adjustbox}
\usepackage{booktabs}
\usepackage{amsmath,amssymb,amsthm}
\usepackage{multirow}
\usepackage{tabularx}
\usepackage{enumitem}
\usepackage[table]{xcolor}
\usepackage{tcolorbox}
\newcommand{\oursrule}[1]{\noalign{\vskip-0.55ex}\multicolumn{#1}{@{}c@{}}{\xleaders\hbox to 3.6pt{\hss\rule[0.5ex]{2.1pt}{0.4pt}\hss}\hfill}\\[-1.35ex]}
\usepackage{xspace}
\usepackage{pifont}
\usepackage{stfloats}
\usepackage{placeins}
\usepackage{hyperref}

\usepackage[preprint]{icml2026}
\definecolor{linkazure}{HTML}{1B6A99}
\hypersetup{linkcolor=linkazure,citecolor=linkazure,urlcolor=linkazure}

\newcounter{icmlalg}
\newenvironment{icmlalgorithm}[2][t]{%
  \begin{figure}[#1]
  \refstepcounter{icmlalg}%
  \small
  \hrule height 0.8pt\vspace{3pt}%
  \noindent\textbf{Algorithm \theicmlalg:} #2\par\vspace{2pt}%
  \hrule height 0.4pt\vspace{4pt}%
}{%
  \vspace{2pt}\hrule height 0.8pt%
  \end{figure}
}

\definecolor{klein4hdr}{HTML}{EBF3FE}
\definecolor{klein4hi}{HTML}{DBEEF8}
\definecolor{klein9hdr}{HTML}{E9F7F1}
\definecolor{klein9hi}{HTML}{DBEEF8}
\definecolor{qwenhdr}{HTML}{FDF1EA}
\definecolor{qwenhi}{HTML}{DBEEF8}
\definecolor{vinciehdr}{HTML}{F3EFFB}
\definecolor{sensehi}{HTML}{DBEEF8}

\renewcommand{\topfraction}{0.92}

\renewcommand{\bottomfraction}{0.75}
\renewcommand{\textfraction}{0.05}
\renewcommand{\floatpagefraction}{0.82}

\newcommand{\ours}{ForceEdit\xspace}
\newcommand{\klein}{FLUX.2-klein-4B\xspace}
\newcommand{\kleinnine}{FLUX.2-klein-9B\xspace}
\newcommand{\kleinbase}{FLUX.2-klein-base-4B\xspace}
\newcommand{\qwen}{Qwen-Image-Edit-2511\xspace}
\newcommand{\sense}{SenseNova-U1.5-8B-MoT\xspace}
\newcommand{\vincie}{VINCIE-3B\xspace}
\newcommand{\sg}{\operatorname{sg}}

\definecolor{markyes}{HTML}{0B6FA4}\definecolor{markpart}{HTML}{B98A3E}\definecolor{markbad}{HTML}{B0473A}
\newcommand{\cmark}{\textcolor{markyes}{\ding{51}}}
\newcommand{\xmark}{\textcolor{black!35}{\ding{55}}}
\newcommand{\pmark}{\textcolor{markpart}{$\triangle$}}

\icmltitlerunning{ForceEdit: Scaling Multi-Turn Image Editing to 1,000 Turns}

\begin{document}

\twocolumn[
  \icmltitle{ForceEdit: Scaling Multi-Turn Image Editing to 1,000 Turns}

  \begin{icmlauthorlist}
    \icmlauthor{Chia-Ming Lee}{albany,nycu}
    \icmlauthor{Ming-Ching Chang}{albany}
    \icmlauthor{Xin Li}{albany}
    \icmlauthor{Yu-Lun Liu}{nycu}
    \icmlauthor{Chih-Chung Hsu}{nycu}
  \end{icmlauthorlist}

  \icmlaffiliation{albany}{University at Albany, SUNY}
  \icmlaffiliation{nycu}{National Yang Ming Chiao Tung University}
  \icmlcorrespondingauthor{Chia-Ming Lee}{zuw408421476@gmail.com}

  \icmlkeywords{Multi-Turn Image Editing, Rectified Flow, Self-Forcing, Progressive Anchor Blending, ICML}

  \vskip 0.03in
  \begin{center}
    {\scriptsize\textbf{Project:} \href{https://ming053l.github.io/ForceEdit/}{\texttt{ming053l.github.io/ForceEdit}} \;\;$\cdot$\;\; \textbf{Code:} \href{https://github.com/ming053l/ForceEdit}{\texttt{github.com/ming053l/ForceEdit}} \;\;$\cdot$\;\; \textbf{Weights:} \href{https://huggingface.co/ming0531/ForceEdit}{\texttt{huggingface.co/ming0531/ForceEdit}}}
  \end{center}
  \vskip 0.03in
  \centering
  {\includegraphics[width=\textwidth]{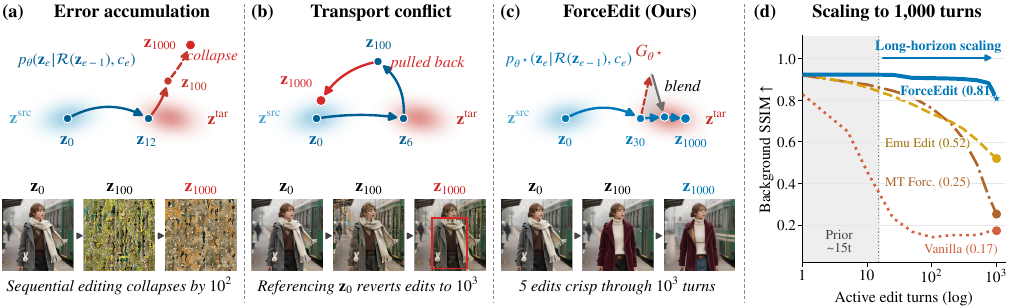}}
  \vspace{-11pt}
  \captionof{figure}{\textbf{Scaling multi-turn image editing across long horizons.} \textbf{(a)}~Standard sequential editing compounds re-encoding and color bias until scenes collapse by Turn~100 and Turn~1,000. \textbf{(b)}~Referencing source $\mathbf{z}_0$ every turn pulls edits back, reverting deletions through Turn~1,000 (red box). \textbf{(c)}~\ours removes the per-turn color bias and, before each turn, blends the input with a progressive anchor that absorbs every accepted edit, so unedited regions stay clean and all five edits stay crisp through Turn~1,000 (\sense). \textbf{(d)}~On ActiveEdit-1000, \ours scales far beyond ${\sim}15$ turns and plugs into open-source editors with negligible overhead.}
  \label{fig:toy}
  \vskip 0.08in
]

\printAffiliationsAndNotice{}

\begin{abstract}
Few-step rectified-flow editors break down when one image is edited over many turns. Chaining edits through pixel-space re-encoding compounds reconstruction error and guidance bias until the scene collapses, whereas conditioning every turn on the source keeps the background only by reverting deletions and blocking global edits.
We trace these failures to two separate causes, \emph{operator-level error accumulation} and a \emph{state-level transport conflict}, and introduce \textbf{\ours}, which addresses each with its own module.
\textbf{Debiased Self-Forcing (DSF)} fine-tunes a small LoRA on the editor's own re-encoded rollouts and removes the teacher's uniform color bias on unedited tokens; it needs no paired targets and trains in under 1.5 GPU-hours.
\textbf{Progressive Anchor Blending (PAB)} keeps a single constant-memory anchor that pulls unedited regions back during denoising, absorbs verified local edits, and resets on global edits.
Across 11 open-weight editors from four architecture families, \ours outperforms filtering, rollout-tuning, KV-cache, and sparse-token baselines at nearly unchanged cost. It keeps edits and backgrounds stable for \textbf{1,000 turns}, combines with sparse-token acceleration, and transfers without retraining to multi-turn video editing on Wan2.2-5B and LTX-2.5~22B for 100 turns.
\end{abstract}
\vspace{-0.20in}

\section{Introduction}
\label{sec:intro}

Real creative editing, from iterative portrait retouching~\citep{lee2026irismix} to agentic design, rarely ends with one prompt: a user swaps a coat, removes a bag, adjusts glasses, and keeps refining the scene for dozens or hundreds of turns.
Few-step rectified-flow editors~\citep{lipman2023flow,bfl2025kontext,bfl2025flux2}, however, regenerate the entire image on every turn.
When each output is decoded to pixels and re-encoded, small reconstruction residuals and guidance bias compound until untouched faces and backgrounds collapse well before Turn~100 (Fig.~\ref{fig:toy}a).
Conditioning every turn on the source image stops this drift, but it also pulls edits backward: deletions return even after 1,000 turns (Fig.~\ref{fig:toy}b) and global edits stall, while methods that cache past frames saturate after 8--16 turns (Fig.~\ref{fig:toy}d).

Existing methods leave three problems open (Table~\ref{tab:method_compare}):
\begin{enumerate}[leftmargin=15pt,topsep=2pt,itemsep=1.5pt,parsep=0pt]
\item \textbf{Operator-Level Error Accumulation.} Every turn adds lossy VAE and 8-bit reconstruction error plus a systematic color bias from guidance or distillation (even in VAE-free editors), and this bias accumulates across turns~\citep{zhou2025multiturn,chen2025edival}, compounding \emph{linearly}.
\item \textbf{State-Level Transport Conflict.} Unedited regions must stay on the clean manifold while edited regions move to a new target; pinning to the source $\mathbf{z}_0$ reverts deletions and stalls global edits, while open chaining drifts.
\item \textbf{No Constant-Cost Long-Horizon Memory.} Stateless filters and rollout tuning~\citep{sheynin2024emu,wang2026vaelfa,liao2026freqedit,zhao2026mtopsd,li2026tailsteer} drift because nothing anchors them, while history-based editors~\citep{qu2025vincie,xu2026anchoredit,chen2026mtforcing} need video pretraining or KV caches that saturate within 8--16 turns.
\end{enumerate}

\begin{table*}[t]
\centering
\caption{\textbf{Comparison of multi-turn stabilization methods.} \ours uniquely pairs 1,000-turn long-term stability with a zero-KV progressive state anchor and few-step inference at low cost across architectures (\cmark: yes; \pmark: partial; \xmark: no).}
\label{tab:method_compare}
\setlength{\tabcolsep}{3.8pt}
\footnotesize
\renewcommand{\arraystretch}{0.84}
\resizebox{\textwidth}{!}{%
\begin{tabular}{@{}llcccccc@{}}
\toprule
\textbf{Method} & \textbf{Paradigm} & \shortstack{\textbf{Long-Term}\\\textbf{Editing}} & \shortstack{\textbf{Zero-KV}\\\textbf{State Anchor}} & \shortstack{\textbf{No Post-Hoc}\\\textbf{Artifacts}} & \shortstack{\textbf{Low Training}\\\textbf{Cost}} & \shortstack{\textbf{Few-Step}\\\textbf{Inference}} & \shortstack{\textbf{Model-}\\\textbf{Agnostic}} \\
\midrule
Emu Edit~\citep{sheynin2024emu} & Post-hoc RGB filter & \xmark & \xmark & \xmark & \cmark~(training-free) & \cmark & \cmark \\
VAE-LFA~\citep{wang2026vaelfa} & Low-frequency latent EMA & \xmark & \xmark & \xmark & \cmark~(training-free) & \cmark & \pmark \\
FreqEdit~\citep{liao2026freqedit} & Wavelet velocity & \xmark & \xmark & \cmark & \cmark~(training-free) & \pmark & \cmark \\
SpotEdit~\citep{qin2026spotedit} & Sparse token reuse & \xmark & \xmark & \cmark & \cmark~(training-free) & \cmark & \pmark \\
Revelio~\citep{lin2026revelio} & Sparse edit-map LoRAs & \pmark~(latent-only) & \xmark~(ref KV) & \cmark & \xmark~(564k, 2$\times$r64) & \cmark~(4--8 steps) & \pmark \\
VINCIE~\citep{qu2025vincie} & Video-prior DiT & \xmark & \xmark & \cmark & \xmark~(10M videos) & \xmark~(50 steps) & \xmark \\
AnchorEdit~\citep{xu2026anchoredit} & Video KV sink cache & \pmark & \pmark~(static KV) & \cmark & \xmark~(8$\times$A100) & \xmark~(KV cache) & \xmark \\
MT-OPSD~\citep{zhao2026mtopsd} & On-policy rollout & \xmark & \xmark & \cmark & \pmark~(LoRA) & \xmark~(30 steps) & \cmark \\
TailSteer~\citep{li2026tailsteer} & Trajectory-tail tuning & \xmark & \xmark & \cmark & \xmark~(8$\times$H100) & \xmark~(28--50 steps) & \cmark \\
MT Forcing~\citep{chen2026mtforcing} & Paired DMD + FIFO8 KV & \pmark~(8-frame) & \pmark~(8-img KV) & \cmark & \xmark~(full, paired) & \cmark~(8 steps) & \xmark \\
\oursrule{8}
\rowcolor{klein4hi}
\textbf{\ours (Ours)} & \textbf{Debiased self-forcing + anchor} & \cmark~\textbf{(1,000t)} & \cmark~\textbf{(1-img, $O(1)$)} & \cmark & \cmark~\textbf{(LoRA, $<$1.5 GPU-h)} & \cmark~\textbf{(4--8 steps)} & \cmark~\textbf{(11 models, 4 archs)} \\
\bottomrule
\end{tabular}%
}
\end{table*}

\begin{figure*}[t]
\centering
\includegraphics[width=\textwidth]{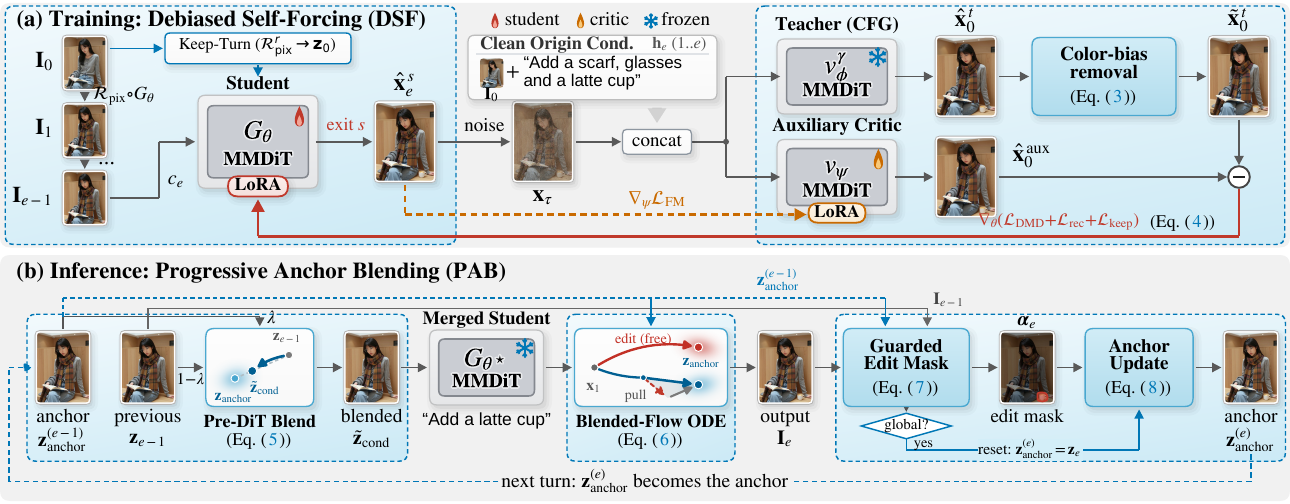}
\vspace{-15pt}
\caption{\textbf{Overview of \ours.} DSF removes the per-turn bias at its source and PAB keeps one constant-size anchor that absorbs accepted edits, so errors stop compounding and editing scales to 1,000 turns. \textbf{(a)}~Training with \textbf{DSF}: the student LoRA is distilled on its own re-encoded rollouts toward a source-conditioned teacher whose color bias is removed (Eqs.~\ref{eq:debias}--\ref{eq:objective}). \textbf{(b)}~Inference with \textbf{PAB}: the anchor $\mathbf{z}_{\text{anchor}}^{(e-1)}$ is blended into the conditioning input (Eq.~\ref{eq:hybrid}) and into the late denoising steps (Eq.~\ref{eq:blended_flow}); a guarded edit mask (Eq.~\ref{eq:mask_reset}) then updates or resets the anchor (Eq.~\ref{eq:anchor_update}). Blue: parameter-free operations; red: trained LoRAs and gradients.}
\label{fig:arch}
\end{figure*}

Scaling few-step editing to \textbf{1,000 turns} at constant memory raises two separate questions: \emph{(1)~how to stop each turn from adding systematic drift}, and \emph{(2)~how to anchor unedited content without pulling accepted edits backward}. \textbf{\ours} answers them with two independent modules (Fig.~\ref{fig:arch}).

For~(1), \textbf{Debiased Self-Forcing (DSF)} tunes a rank-16 LoRA on the editor's own re-encoded rollouts and subtracts the teacher's uniform color bias on unedited tokens. Single-turn editing skill is intact, so correcting this low-dimensional bias takes under 1.5 GPU-hours without paired targets, and the LoRA merges into the weights at no inference cost.

For~(2), \textbf{Progressive Anchor Blending (PAB)} keeps one anchor, initialized at $\mathbf{z}_0$. It blends the anchor into the conditioning input before denoising (no extra tokens), steers unedited regions back during denoising, writes verified local edits into the anchor through a guarded mask, and resets the anchor on global edits. Deletions stay permanent, memory stays constant, and both modules work across architectures.

Our contributions are as follows:
\begin{itemize}[leftmargin=*,topsep=2pt,itemsep=1.5pt,parsep=0pt]
\item We show that multi-turn collapse comes from a compounding low-dimensional operator bias rather than lost editing skill, and that a lightweight self-forcing LoRA without paired targets removes it (Secs.~\ref{sec:diagnosis}--\ref{sec:weight_forcing}).
\item We propose a single progressive anchor that makes open-loop chaining contractive at constant memory, without video pretraining or caches (Sec.~\ref{sec:state_anchor}).
\item Across 11 image editors from four families and two video editors, \ours keeps 1,000-turn processes stable at nearly unchanged cost (Sec.~\ref{sec:experiments}).
\end{itemize}

\vspace{-4pt}\section{Related Work}
\label{sec:related}

\vspace{-2pt}\noindent\textbf{Few-Step Instruction-Based Image Editing.}~Single-turn instruction~\citep{brooks2023instructpix2pix} and inversion editors~\citep{meng2022sdedit,hertz2023p2p} have been superseded by in-context rectified-flow transformers~\citep{lipman2023flow,liu2023rectified,bfl2025kontext,bfl2025flux2} distilled into 4--8 Euler steps~\citep{meng2023distillation,sauer2024add,poole2022dreamfusion,wang2023vsd,yin2024dmd,yin2024dmd2}. Across multi-turn chains~\citep{zhang2023magicbrush,zhou2025multiturn,chen2025edival}, however, pixel re-encoding~\citep{almog2025reedvae} and guidance bias rapidly compound into severe visual drift.

\vspace{-2pt}\noindent\textbf{Multi-Turn Stabilization.}~\emph{Inference-time filters} copy pixels, align latents, or re-inject high frequencies~\citep{sheynin2024emu,wang2026vaelfa,liao2026freqedit}; they treat the symptoms after each turn and leave seams or color casts. \emph{History-based editors} condition on video histories or KV sinks~\citep{qu2025vincie,xu2026anchoredit,xiao2024streamingllm} at high cost, while \emph{static-reference controls}~\citep{avrahami2022blended,avrahami2023blended,lugmayr2022repaint,couairon2023diffedit,tumanyan2023pnp,cao2023masactrl,yin2025consistedit,lee2026irismix} conflict with cumulative deletions and global edits. \emph{Sparse-token editors}~\citep{chen2026regione,qin2026spotedit,lin2026revelio} skip unedited latent tokens, which is fast in closed latent loops but breaks under pixel re-encoding and falls back to dense steps on global edits or VAE-free backbones. PAB instead keeps one anchor that absorbs local edits and resets on global edits, at $O(1)$ memory and under pixel re-encoding.

\vspace{-2pt}\noindent\textbf{Self-Forcing and Rollout Tuning.}~To reduce exposure bias~\citep{ning2023input}, video generators train on their own rollouts instead of clean targets~\citep{chen2024diffusionforcing,huang2025selfforcing,yin2025causvid}. Recent multi-turn editors apply the same idea by aligning rollouts with clean trajectories or teachers~\citep{zhao2026mtopsd,li2026tailsteer,chen2026mtforcing}, but they tune the full model or rely on caches, and they inherit the teacher's bias. \ours removes this bias with under 1.5\,h of LoRA tuning and, together with the anchor, reaches 1,000 turns without video pretraining or caches (Table~\ref{tab:method_compare}).

\vspace{-4pt}\section{An Autoregressive View of Drift}
\label{sec:diagnosis}

Multi-turn editing is an autoregressive process: each turn feeds its own small error into the next. A rectified-flow MMDiT editor~\citep{lipman2023flow,bfl2025kontext} maps an image to latent tokens $\mathbf{z}$ (or pixels directly in VAE-free editors such as \sense) and denoises from Gaussian noise in $K$ Euler steps ($1{=}\sigma_0{>}\dots{>}\sigma_K{=}0$), $\mathbf{x}_{k+1} = \mathbf{x}_k - (\sigma_k - \sigma_{k+1})\,v_\theta(\mathbf{x}_k; \mathbf{z}_{\text{cond}}, c, \sigma_k)$, conditioned on a reference state $\mathbf{z}_{\text{cond}}$ and an instruction $c$. An $E$-turn editing process that starts from the clean source $\mathbf{z}_0$ factorizes as
\begin{equation}
p_\theta(\mathbf{z}_{1:E} \mid \mathbf{z}_0, c_{1:E}) = \prod_{e=1}^{E} p_\theta\bigl(\mathbf{z}_e \mid \mathcal{R}_{\text{pix}}(\mathbf{z}_{e-1}), c_e\bigr),
\label{eq:dynamics}
\end{equation}
where $\mathcal{R}_{\text{pix}}$ decodes a turn to an 8-bit image and re-encodes it (identity when latents are passed directly). Editors are trained on clean images but run on re-encoded outputs, so every turn sees inputs it never saw in training. This is exposure bias~\citep{williams1989teacherforcing,bengio2015scheduled,ranzato2016sequence}, which training on self-rollouts is designed to remove~\citep{huang2025selfforcing}.

\begin{figure}[!ht]
\centering
\vspace{-8pt}
\includegraphics[width=0.94\columnwidth]{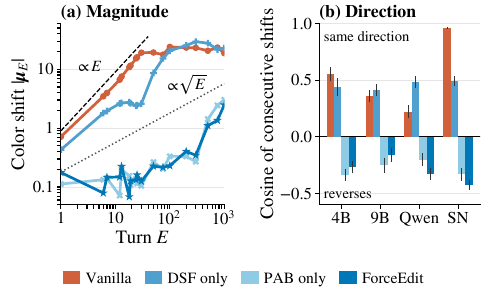}
\vspace{-6pt}
\caption{\textbf{Operator-level error accumulation, measured.} (a)~Color shift of unedited pixels over 1,000 turns (\sense): vanilla and \emph{DSF only} drift linearly; anchoring keeps it small. (b)~On LME-Local-15, vanilla keeps the direction of consecutive per-turn shifts on every backbone, whereas \ours reverses it, because the anchor pulls each new shift back toward the clean state.}
\label{fig:error_chain}
\vspace{-8pt}
\end{figure}

A stable process must keep the unedited background intact while carrying out and keeping each edit. We identify two independent failure mechanisms (Fig.~\ref{fig:toy}):
\begin{enumerate}[leftmargin=15pt,topsep=1pt,itemsep=1pt,parsep=0pt]
\item \textbf{Operator-Level Error Accumulation (Fig.~\ref{fig:error_chain}).} On unedited regions each turn adds two errors: (i)~\emph{reconstruction error} from the VAE and 8-bit quantization in $\mathcal{R}_{\text{pix}}$~\citep{almog2025reedvae}, which costs $2.75$\,dB over 12 turns, and (ii)~a \emph{guidance color bias} $\boldsymbol{\delta}$~\citep{ho2022cfg} that pushes unedited colors in the same backbone-specific direction every turn (darker and yellower on the VAE-free \sense). Every per-turn shift points the same way, so the bias does not average out but grows \emph{linearly} as $E\boldsymbol{\delta}$ and produces neon casts by Turn~15.
\item \textbf{State-Level Transport Conflict.} Unedited regions must stay tied to the clean manifold, whereas edited regions must move to a new target (Fig.~\ref{fig:toy}b). Pinning every turn to the static $\mathbf{z}_0$, as direct source attention does, pulls edits back: deletions return even at Turn~1,000 and global edits stall. Removing the anchor instead lets the background drift as a random walk.
\end{enumerate}

\vspace{-3pt}
Fixing only one level is therefore not enough: anchoring a biased operator writes its color shift into the anchor, and a debiased operator without an anchor still drifts.

\vspace{-4pt}\section{Methodology}
\label{sec:method}

Following this diagnosis, \ours has two independent parts (Fig.~\ref{fig:arch}): \textbf{DSF} removes the per-turn operator drift at training time (Sec.~\ref{sec:weight_forcing}), and \textbf{PAB} anchors unedited regions without reverting edits at inference time (Sec.~\ref{sec:state_anchor}).

\vspace{-4pt}\subsection{Training: Debiased Self-Forcing (DSF)}
\label{sec:weight_forcing}

\vspace{-2pt}\noindent\textbf{Key Idea.}~The two errors in Sec.~\ref{sec:diagnosis} are low-dimensional (codec residuals and a uniform color shift $\boldsymbol{\delta}$), and single-turn editing skill is intact, so the editor need not be retrained. A rank-16 LoRA~\citep{hu2022lora} trained on rollouts absorbs both errors: unrolling through $\mathcal{R}_{\text{pix}}$ with keep-turn recovery cancels the reconstruction error, and subtracting the teacher's color bias cancels $\boldsymbol{\delta}$. No paired targets are needed, and the LoRA merges back into the base weights.

\vspace{-2pt}\noindent\textbf{Origin-Conditioned Self-Rollouts.}~Teacher-forced editors see only clean single-step transitions $p_\theta(\cdot \mid \mathbf{z}_0, c)$ in training, which causes exposure bias once they are unrolled through $\mathcal{R}_{\text{pix}}$ (Fig.~\ref{fig:arch}a). We instead train the LoRA on rollout states with origin-conditioned self-forcing~\citep{huang2025selfforcing} and distribution matching distillation~\citep{yin2024dmd2}. On each turn~$e$ of an $E$-turn rollout from $\mathbf{z}_0$, we sample one exit step $s \in \{0,\dots,K{-}1\}$: steps ${<}s$ and ${>}s$ run gradient-free to save memory and feed turn~$e{+}1$, while step~$s$ yields a differentiable clean estimate $\hat{\mathbf{x}}_e^s = \mathbf{x}_s - \sigma_s v_\theta(\mathbf{x}_s; \mathcal{R}_{\text{pix}}(\mathbf{z}_{e-1}), c_e, \sigma_s)$. We re-noise $\hat{\mathbf{x}}_e^s$ to $\mathbf{x}_\tau = (1{-}\tau)\sg(\hat{\mathbf{x}}_e^s) + \tau\boldsymbol{\epsilon}$ ($\tau \in (0,1)$, stop-gradient $\sg$) and query frozen CFG teacher $v_\phi^\gamma$ and critic $v_\psi$:
\begin{equation}
\begin{aligned}
\hat{\mathbf{x}}_0^{\text{t}} &= \mathbf{x}_\tau - \tau\,v_\phi^\gamma(\mathbf{x}_\tau; \mathbf{z}_0, \mathbf{h}_e, \tau), \\
\hat{\mathbf{x}}_0^{\text{aux}} &= \mathbf{x}_\tau - \tau\,v_\psi(\mathbf{x}_\tau; \mathbf{z}_0, \mathbf{h}_e, \tau).
\end{aligned}
\label{eq:teacher_critic}
\end{equation}
Conditioned on $\mathbf{z}_0$ and the edit history $\mathbf{h}_e$, the teacher models the clean one-hop target distribution, while the critic $v_\psi$ (a LoRA fit to rollouts by flow matching) tracks the student's drifted distribution; their score gap steers rollouts back onto the clean manifold without paired targets or blur.

\vspace{-2pt}\noindent\textbf{Color-Bias Removal on Unedited Tokens.}~Origin conditioning keeps multi-turn drift out of the teacher, but distilling directly toward $\hat{\mathbf{x}}_0^{\text{t}}$ still copies its uniform CFG shift $\boldsymbol{\delta}$ into every step of Eq.~\eqref{eq:dynamics}. A uniform bias shifts all tokens equally, whereas a local edit moves only some of them. We therefore take the half of the tokens $B$ with the smallest squared shift $\|\hat{\mathbf{x}}_0^{\text{t}}[n] - \mathbf{z}_0[n]\|_2^2$ and subtract their mean shift:
\begin{equation}
\tilde{\mathbf{x}}_0^{\text{t}} = \hat{\mathbf{x}}_0^{\text{t}} - \boldsymbol{\mu}_{\text{bias}}, \quad \boldsymbol{\mu}_{\text{bias}} = \frac{1}{|B|}\sum_{n \in B}\bigl(\hat{\mathbf{x}}_0^{\text{t}}[n] - \mathbf{z}_0[n]\bigr).
\label{eq:debias}
\end{equation}
This yields a drift-free target that keeps the edit, again without paired supervision. For large edits, 1D Otsu thresholding~\citep{otsu1979threshold} on log token shifts selects the background (or the median split when the shifts are unimodal).

\vspace{-2pt}\noindent\textbf{Training Objective.}~To align rollouts with the debiased teacher and cancel re-encoding residuals directly, we optimize the student LoRA $\theta$ with
\begin{equation}
\mathcal{L} = \frac{1}{E}\sum_{e=1}^{E}\bigl(\ell_e^{\text{DMD}} + \lambda_{\text{keep}}\,\ell_e^{\text{keep}}\bigr) + \lambda_{\text{rec}}\,\mathcal{L}_{\text{rec}}.
\label{eq:objective}
\end{equation}
Here $\ell_e^{\text{DMD}} = \frac{1}{2}\|\hat{\mathbf{x}}_e^s - \sg(\hat{\mathbf{x}}_e^s - \tilde{\mathbf{g}}_e)\|_2^2$ follows the clipped debiased score difference $\tilde{\mathbf{g}}_e \propto \hat{\mathbf{x}}_0^{\text{aux}} - \tilde{\mathbf{x}}_0^{\text{t}}$; $\mathcal{L}_{\text{rec}}$ is an MSE loss for recovering the clean $\mathbf{z}_0$ from repeatedly re-encoded inputs under keep prompts; and $\ell_e^{\text{keep}}$ regularizes unedited regions at late denoising steps. Since the base editor already edits well in a single turn, the LoRA converges in under 1.5 GPU-hours and is merged into $\theta^\star$ at no inference cost.

\vspace{-4pt}\subsection{Inference: Progressive Anchor Blending (PAB)}
\label{sec:state_anchor}

\begin{figure}[!ht]
\centering
\vspace{-4pt}
\includegraphics[width=\columnwidth]{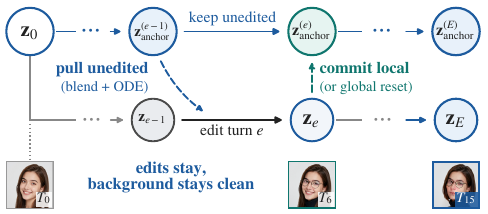}
\vspace{-15pt}
\caption{\textbf{Key idea of PAB.} A single progressive anchor pulls unedited regions back toward the clean state within each turn, and absorbs verified local edits or resets on global edits. Edits therefore persist and the background stays clean through Turn~15.}
\label{fig:pab_idea}
\vspace{-6pt}
\end{figure}

\vspace{-2pt}\noindent\textbf{Key Idea.}~Even a debiased operator leaves finite-step residuals that accumulate in an open-loop chain, while a static anchor pulls edited regions back toward $\mathbf{z}_0$. A pretrained rectified-flow editor already follows its conditioning latents and straight flow paths faithfully; what it lacks is a clean reference that \emph{moves} with the accepted edits. PAB (Figs.~\ref{fig:arch}b and~\ref{fig:pab_idea}) provides this reference as a single \textbf{progressive anchor} $\mathbf{z}_{\text{anchor}}^{(e)}$, initialized at $\mathbf{z}_0$, and needs no training. Unedited regions are pulled back toward the anchor \emph{inside} the denoiser, so self-attention blends the seams instead of pixels being copied. Each verified local edit is written into the anchor, and global edits reset it, so memory stays constant in the number of turns.

\vspace{-2pt}\noindent\textbf{Anchor Blending before Denoising.}~Before turn~$e$, we blend the anchor into the conditioning input~\citep{avrahami2022blended,avrahami2023blended} with weight $\lambda_{\text{anchor}} \in (0, 1]$:
\begin{equation}
\tilde{\mathbf{z}}_{\text{cond}} = (1 - \lambda_{\text{anchor}})\, \mathbf{z}_{e-1} + \lambda_{\text{anchor}}\, \mathbf{z}_{\text{anchor}}^{(e-1)}.
\label{eq:hybrid}
\end{equation}
This pulls the conditioning back toward the clean anchor without adding tokens, and self-attention blends the boundaries (Fig.~\ref{fig:toy}c).

\begin{figure*}[t]
\centering
\includegraphics[width=0.95\textwidth]{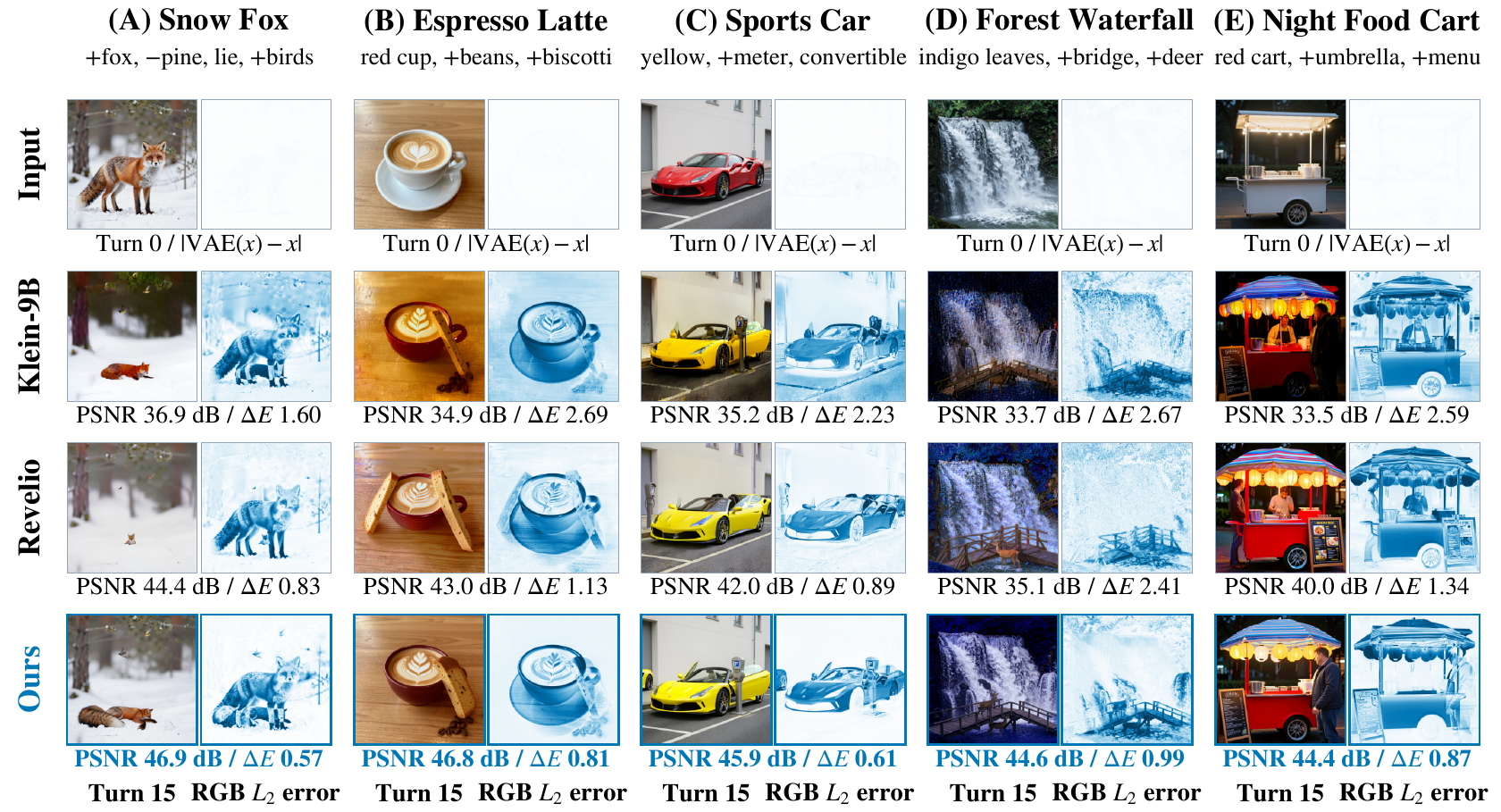}
\vspace{-3pt}
\caption{\textbf{Qualitative comparison at Turn~15 on \kleinnine (LME-Local-15).} Each pair shows the Turn-15 result and its RGB $L_2$ distance to Turn~0 (white is zero; the Input row shows the VAE round-trip error), with unedited-region PSNR/$\Delta E$ below. Unanchored and sparse-token editors accumulate background drift and erode subjects, whereas \ours keeps the background error near zero.}
\label{fig:qual_grid}
\vspace{-7pt}
\end{figure*}

\vspace{-2pt}\noindent\textbf{Blended-Flow Anchoring.}~To remove the remaining background jitter within a turn without copying pixels, we act on the late denoising steps, once the one-step clean estimate has stabilized (step~3 of the 4-step editors; steps~5--7 of the 8-step \sense). There we estimate the edit mask $\boldsymbol{\alpha}_e$ online (Eq.~\ref{eq:mask_reset}), project unedited tokens onto the anchor path $\mathbf{x}_{\text{geo}}(\sigma){=}(1{-}\sigma)\mathbf{z}_{\text{anchor}}^{(e-1)}{+}\sigma\boldsymbol{\epsilon}$, and mix the velocity with the anchor velocity $v_{\text{anchor}}{=}(\mathbf{x}_\sigma{-}\mathbf{z}_{\text{anchor}}^{(e-1)})/\sigma$ using $\beta{=}0.5$:
\vspace{-3pt}
{\belowdisplayskip=6pt\belowdisplayshortskip=6pt
\begin{equation}
\begin{aligned}
\mathbf{x}_{\sigma_{k+1}} &\leftarrow \boldsymbol{\alpha}_e\!\odot\!\mathbf{x}_{\sigma_{k+1}} + (1{-}\boldsymbol{\alpha}_e)\!\odot\!\mathbf{x}_{\text{geo}}(\sigma_{k+1}), \\
v_\theta &\leftarrow \bigl(1{-}\beta(1{-}\boldsymbol{\alpha}_e)\bigr)v_\theta + \beta(1{-}\boldsymbol{\alpha}_e)\,v_{\text{anchor}}.
\end{aligned}
\label{eq:blended_flow}
\end{equation}}%
Both terms are disabled on global edits. The early steps stay free, so new objects, shadows, and lighting can form, while the late steps steer unedited regions back onto the anchor path and self-attention blends the boundaries. Unlike pixel copying after the fact, this removes background jitter and seam halos without extra tokens or attention hooks (\qwen also anchors in RGB; \sense works in pixel space). LQR-guided inversion~\citep{zhou2025multiturn} uses this velocity but pulls every pixel to a fixed source--previous blend; PAB pulls only unedited tokens to the moving anchor, inversion-free.

\vspace{-2pt}\noindent\textbf{Guarded Edit Mask and Anchor Update.}~Over 1,000 turns, small jitter on keep turns must not leak into the anchor. A pixel therefore counts as edited only if its median-centered CIE-Lab color differs from \emph{both} the previous frame ($d_e^{\text{prev}}$) and the current anchor ($d_e^{\text{anchor}}$); this ignores global exposure shifts and pixels that return to their earlier color:
\vspace{-4pt}
{\belowdisplayskip=7pt\belowdisplayshortskip=7pt
\begin{equation}
\boldsymbol{\alpha}_e = \operatorname{Pool}\!\bigl(\mathcal{M}\bigl(\min(d_e^{\text{prev}}, d_e^{\text{anchor}})\bigr)\bigr).
\label{eq:mask_reset}
\end{equation}}%
Here $\mathcal{M}$ keeps candidate changes that are strong and spatially smooth (rejecting high-frequency ringing), then dilates and feathers them into $\boldsymbol{\alpha}_e$. After denoising yields $\mathbf{z}_e$, we write local edits into the anchor, or reset the anchor when the edit is global, i.e., when the changed area or the median color shift is large:
\vspace{-5pt}
\begin{equation}
\mathbf{z}_{\text{anchor}}^{(e)} = \begin{cases}
\mathbf{z}_e, & \text{global edit,} \\
(1{-}\boldsymbol{\alpha}_e)\!\odot\!\mathbf{z}_{\text{anchor}}^{(e-1)}\!+\!\boldsymbol{\alpha}_e\!\odot\!\mathbf{z}_e, & \text{else.}
\end{cases}
\label{eq:anchor_update}
\end{equation}
\vspace{-9pt}
\vspace{-4pt}\subsection{Why \ours Scales to Long-Horizon Turns}
\label{sec:scaling}

DSF and PAB turn open-loop editing into a bounded loop with constant cost, for three reasons.
(i)~\emph{Bounded error:} DSF cancels the systematic bias ($\boldsymbol{\delta}\!\to\!0$) and codec loss, and PAB pulls unedited regions toward $\mathbf{z}_{\text{anchor}}^{(e-1)}$ every turn, which reverses each new shift instead of letting it add up, so the error stays bounded.
(ii)~\emph{Clean state:} the guarded mask writes only verified edits into the anchor, and global resets follow scene-wide changes.
(iii)~\emph{Constant cost:} the LoRA is merged into $\theta^\star$ and one anchor is kept (no extra tokens or cache), so latency and memory stay flat through Turn~1,000.

\vspace{-4pt}\section{Experiments}
\label{sec:experiments}

\begin{table*}[t]
\centering
\caption{\textbf{Multi-turn editing on four backbones.} \ours stabilizes latent, dual-encoder, and VAE-free editors alike, and lets 4--8-step editors surpass 30--50-step baselines without suppressing local or global edits. All runs are zero-shot with $512{\times}512$ pixel re-encoding (\textbf{bold}: best, \underline{underline}: second best per backbone; $^*$pixel-space LFA; $^\dagger$$256{\times}256$).}
\label{tab:public}
\setlength{\tabcolsep}{2.1pt}
\footnotesize
\renewcommand{\arraystretch}{0.83}
\resizebox{\textwidth}{!}{%
\begin{tabular}{@{}clccccccccc|ccccccc@{}}
\toprule
& & & \multicolumn{8}{c|}{\textbf{LME-Local-15 (10 Categories, 15 Turns, Zero-Shot)}} & \multicolumn{7}{c}{\textbf{MSE-Bench (Mixed Local+Global, 5 Turns, Zero-Shot)}} \\
\cmidrule(lr){4-11}\cmidrule(lr){12-18}
\textbf{Model} & \textbf{Method} & \textbf{Steps} & PSNR$\uparrow$ & LPIPS$\downarrow$ & $\Delta E$$\downarrow$ & T15 DINO$\downarrow$ & Pix.$\downarrow$ & DRS$\uparrow$ & CC$\uparrow$ & Edit$\uparrow$ & S-PSNR$\uparrow$ & T5 DINO$\downarrow$ & T5 LPIPS$\downarrow$ & Pix.$\downarrow$ & DRS$\uparrow$ & CC$\uparrow$ & Edit$\uparrow$ \\
\midrule
 & Vanilla & 4 & 28.01 & 0.0330 & 5.45 & 0.3805 & 3.59 & 3.93 & 7.11 & 3.70 & 17.56 & 0.4631 & 0.7350 & 4.92 & 4.11 & 7.00 & 4.65 \\
 & Emu Edit~\citep{sheynin2024emu} & 4 & \underline{35.30} & 0.0167 & \underline{1.43} & \underline{0.2946} & \underline{1.76} & 4.36 & 7.76 & 4.20 & 17.96 & 0.4455 & 0.7188 & 4.16 & 4.11 & 7.12 & \underline{4.80} \\
 & VAE-LFA~\citep{wang2026vaelfa} & 4 & 30.39 & 0.0485 & 5.38 & 0.3669 & 2.39 & 4.11 & 7.78 & \textbf{4.30} & 19.09 & 0.4502 & \textbf{0.6260} & 4.45 & 3.87 & 6.93 & 4.50 \\
 & FreqEdit~\citep{liao2026freqedit} & 4 & 28.08 & 0.0330 & 5.38 & 0.3770 & 3.52 & 3.91 & 7.55 & 3.95 & 18.26 & 0.4516 & 0.7155 & 5.40 & 4.08 & 7.38 & \underline{4.80} \\
 & ConsLoRA~\citep{consist2026lora} & 4 & 28.83 & 0.0299 & 4.38 & 0.3568 & 2.33 & 4.17 & 7.52 & \underline{4.25} & \underline{19.41} & \textbf{0.4307} & 0.7331 & \textbf{2.85} & \textbf{4.26} & \underline{7.57} & \textbf{4.85} \\
\cmidrule(l){2-18}
 & DSF only (few-shot) & 4 & 31.08 & 0.0230 & 3.51 & 0.3250 & 2.79 & 4.28 & 7.80 & 4.10 & 18.63 & 0.4392 & 0.7016 & 4.02 & 4.16 & 7.38 & \underline{4.80} \\
 & PAB only (training-free) & 4 & 32.53 & \underline{0.0143} & 3.42 & 0.3014 & 1.93 & \textbf{4.47} & \textbf{7.91} & 4.15 & 18.12 & 0.4514 & 0.7281 & 3.72 & 4.22 & \textbf{7.60} & \textbf{4.85} \\
\rowcolor{klein4hi}
\cellcolor{white}\multirow{-8.4}{*}{\shortstack[c]{\textbf{FLUX.2-}\\\textbf{klein-4B}}} & \textbf{\ours (Ours)} & \textbf{4} & \textbf{41.31} & \textbf{0.0038} & \textbf{1.23} & \textbf{0.2805} & \textbf{1.17} & \textbf{4.47} & \underline{7.90} & 4.15 & \textbf{19.62} & \underline{0.4327} & \underline{0.6894} & \underline{2.90} & \underline{4.24} & \textbf{7.60} & \textbf{4.85} \\
\midrule
 & Vanilla & 4 & 29.07 & 0.0279 & 4.51 & 0.3906 & 2.82 & 4.11 & 7.37 & 4.20 & 17.45 & 0.4842 & 0.7647 & 7.52 & 4.15 & 7.62 & \textbf{4.95} \\
 & Emu Edit~\citep{sheynin2024emu} & 4 & \underline{38.28} & \underline{0.0096} & \textbf{0.67} & 0.3410 & 1.55 & 4.43 & 7.76 & \underline{4.50} & 17.92 & 0.4793 & 0.7533 & 7.75 & \textbf{4.20} & 7.73 & 4.85 \\
 & VAE-LFA~\citep{wang2026vaelfa} & 4 & 31.55 & 0.0428 & 4.72 & 0.3879 & 1.97 & 4.11 & 7.40 & 4.20 & \underline{18.95} & 0.4888 & \textbf{0.6638} & 7.74 & 3.81 & 7.44 & 4.55 \\
 & FreqEdit~\citep{liao2026freqedit} & 4 & 29.32 & 0.0270 & 4.41 & 0.3996 & 2.52 & 4.02 & 7.38 & 4.20 & 17.94 & 0.4880 & 0.7483 & 6.87 & 4.14 & 7.76 & \textbf{4.95} \\
 & ConsLoRA~\citep{consist2026lora} & 4 & 30.12 & 0.0267 & 3.98 & 0.3972 & 2.40 & 4.19 & 7.12 & 4.15 & 18.23 & 0.4872 & 0.7564 & 6.99 & \textbf{4.20} & 7.70 & 4.85 \\
 & SpotEdit~\citep{qin2026spotedit} & 4 & 34.65 & 0.0148 & 2.57 & 0.3754 & \textbf{1.40} & 4.20 & 7.42 & 4.30 & 18.37 & \textbf{0.4486} & 0.7337 & 7.07 & 4.02 & 7.62 & 4.60 \\
 & Revelio~\citep{lin2026revelio} & 4 & 35.17 & 0.0147 & 2.47 & 0.3791 & \underline{1.53} & 4.28 & 7.47 & 4.25 & \textbf{19.01} & 0.4737 & 0.7436 & 7.24 & 4.09 & \textbf{7.90} & 4.75 \\
 & MT-OPSD~\citep{zhao2026mtopsd} & 30 & 30.54 & 0.0349 & 4.00 & 0.4182 & 3.44 & 3.65 & 6.91 & 3.95 & 18.44 & 0.5261 & 0.7525 & \textbf{6.27} & 3.84 & 7.11 & 4.75 \\
 & TailSteer~\citep{li2026tailsteer} & 50 & 32.83 & 0.0190 & 2.75 & 0.3758 & 4.48 & 4.35 & \textbf{7.93} & 4.15 & 17.74 & \underline{0.4606} & 0.7397 & 7.27 & 4.10 & 7.67 & \underline{4.90} \\
\cmidrule(l){2-18}
 & DSF only (few-shot) & 4 & 31.96 & 0.0201 & 3.28 & 0.3776 & 2.21 & 4.23 & 7.41 & 4.20 & 17.64 & 0.4825 & 0.7414 & 7.52 & \underline{4.17} & 7.68 & 4.85 \\
 & PAB only (training-free) & 4 & 33.01 & 0.0114 & 3.11 & \underline{0.3349} & 2.27 & \underline{4.45} & 7.71 & \textbf{4.60} & 17.46 & 0.4840 & 0.7537 & 7.83 & \textbf{4.20} & \underline{7.88} & 4.70 \\
\rowcolor{klein9hi}
\cellcolor{white}\multirow{-12.4}{*}{\shortstack[c]{\textbf{FLUX.2-}\\\textbf{klein-9B}}} & \textbf{\ours (Ours)} & \textbf{4} & \textbf{41.76} & \textbf{0.0029} & \underline{1.19} & \textbf{0.3143} & 1.56 & \textbf{4.47} & \underline{7.77} & 4.45 & 18.85 & 0.4623 & \underline{0.6978} & \underline{6.48} & 4.14 & 7.47 & \underline{4.90} \\
\midrule
 & Vanilla & 4 & 23.57 & 0.1835 & 7.70 & 0.4227 & 6.50 & 4.31 & 5.39 & 4.25 & 17.80 & 0.4660 & 0.7069 & 7.04 & 4.24 & 7.59 & \underline{4.90} \\
 & Emu Edit~\citep{sheynin2024emu} & 4 & 24.79 & 0.1638 & 7.82 & 0.4264 & 5.62 & \textbf{4.45} & 5.77 & 4.40 & 18.21 & 0.4507 & \underline{0.6851} & 5.70 & 4.26 & \underline{7.70} & \textbf{4.95} \\
 & VAE-LFA~\citep{wang2026vaelfa} & 4 & 22.78 & 0.1875 & 8.90 & 0.4538 & 7.43 & 4.17 & 4.72 & 4.20 & \textbf{18.76} & 0.4625 & \textbf{0.6494} & 6.92 & 3.68 & 7.34 & 4.65 \\
 & FreqEdit~\citep{liao2026freqedit} & 4 & 24.74 & 0.1456 & 7.30 & 0.4127 & 6.82 & 4.30 & 5.25 & 4.25 & \underline{18.68} & \textbf{0.4364} & 0.6881 & \underline{5.67} & 4.23 & 7.60 & 4.85 \\
 & ConsLoRA~\citep{consist2026lora} & 4 & 23.38 & 0.1721 & 9.30 & 0.3975 & 7.75 & 4.33 & 5.43 & 4.05 & 17.93 & 0.4581 & 0.6987 & 5.85 & 4.27 & \underline{7.70} & 4.85 \\
 & MT-OPSD~\citep{zhao2026mtopsd} & 30 & 27.75 & \underline{0.0598} & \underline{4.85} & 0.4428 & 9.65 & 4.35 & \underline{6.80} & \textbf{4.50} & 16.11 & 0.5019 & 0.8461 & 9.72 & \textbf{4.38} & 7.26 & \textbf{4.95} \\
\cmidrule(l){2-18}
 & DSF only (few-shot) & 4 & \underline{27.95} & 0.0997 & 5.18 & \underline{0.3967} & \underline{4.54} & 4.28 & 5.76 & 4.40 & 18.23 & 0.4461 & 0.6881 & 6.17 & 4.22 & \textbf{7.75} & \underline{4.90} \\
 & PAB only (training-free) & 4 & 23.07 & 0.1736 & 8.13 & 0.4064 & 7.05 & 4.41 & 5.41 & 4.30 & 18.06 & \underline{0.4434} & 0.6873 & 6.03 & \underline{4.28} & 7.54 & \textbf{4.95} \\
\rowcolor{qwenhi}
\cellcolor{white}\multirow{-9.4}{*}{\shortstack[c]{\textbf{Qwen-Image-}\\\textbf{Edit-2511}}} & \textbf{\ours (Ours)} & \textbf{4} & \textbf{32.87} & \textbf{0.0546} & \textbf{3.32} & \textbf{0.3711} & \textbf{1.65} & \underline{4.44} & \textbf{7.37} & \underline{4.45} & 18.49 & 0.4598 & 0.6901 & \textbf{5.29} & 4.25 & 7.59 & 4.85 \\
\midrule
 & Vanilla & 8 & 29.47 & 0.0496 & 3.73 & 0.4695 & 0.90 & 4.14 & 6.57 & 4.00 & 19.91 & 0.4700 & 0.6457 & 1.55 & 4.28 & 7.58 & \underline{4.90} \\
 & Emu Edit~\citep{sheynin2024emu} & 8 & \underline{36.64} & \underline{0.0117} & \textbf{0.62} & 0.3260 & \textbf{0.49} & \underline{4.44} & 7.80 & \textbf{4.45} & 20.25 & 0.4604 & \underline{0.6102} & \textbf{1.00} & \underline{4.29} & \underline{7.84} & \textbf{4.95} \\
 & VAE-LFA$^*$~\citep{wang2026vaelfa} & 8 & 28.74 & 0.0645 & 5.10 & 0.4710 & 0.75 & 4.08 & 6.10 & 4.00 & 20.41 & 0.4696 & 0.6145 & 1.41 & 3.98 & 7.33 & 4.75 \\
 & FreqEdit~\citep{liao2026freqedit} & 8 & 29.74 & 0.0484 & 3.64 & 0.4753 & 0.90 & 4.09 & 6.97 & 3.90 & 19.93 & 0.4698 & 0.6454 & 1.50 & 4.26 & 7.62 & \underline{4.90} \\
 & TailSteer~\citep{li2026tailsteer} & 50 & 27.06 & 0.0910 & 5.24 & 0.6134 & 1.14 & 2.97 & 6.38 & 3.15 & 17.67 & 0.5385 & 0.6758 & \underline{1.15} & 4.01 & 7.57 & 4.65 \\
 & MT Forcing~\citep{chen2026mtforcing} & 8 & 25.39 & 0.0824 & 4.55 & \textbf{0.2956} & 0.88 & 4.34 & 7.70 & 4.20 & 18.41 & \textbf{0.3531} & \textbf{0.5847} & 4.75 & 4.15 & 7.45 & 4.55 \\
\cmidrule(l){2-18}
 & DSF only (few-shot) & 8 & 34.83 & 0.0306 & 2.23 & 0.3841 & 1.06 & 3.93 & 7.25 & 4.15 & \underline{20.57} & 0.4855 & 0.6467 & 1.31 & 4.06 & 7.73 & 4.85 \\
 & PAB only (training-free) & 8 & 34.47 & 0.0202 & 2.08 & 0.3299 & \underline{0.70} & \textbf{4.49} & \underline{7.85} & \underline{4.35} & 20.02 & 0.4740 & 0.6181 & 1.48 & \textbf{4.33} & 7.61 & \underline{4.90} \\
\rowcolor{sensehi}
\cellcolor{white}\multirow{-9.4}{*}{\shortstack[c]{\textbf{SenseNova-}\\\textbf{U1.5-8B}}} & \textbf{\ours (Ours)} & \textbf{8} & \textbf{43.82} & \textbf{0.0051} & \underline{0.88} & \underline{0.3206} & 0.77 & 4.40 & \textbf{7.92} & \textbf{4.45} & \textbf{20.69} & \underline{0.4145} & 0.6358 & 2.59 & 4.17 & \textbf{7.92} & \underline{4.90} \\
\midrule
\textbf{VINCIE-3B}$^\dagger$ & Video-prior~\citep{qu2025vincie} & 50 & 28.02 & 0.0711 & 4.94 & 0.5022 & 1.10 & 2.56 & 6.01 & 3.15 & 17.90 & 0.4337 & 0.7414 & 7.78 & 3.89 & 6.77 & 4.45 \\
\bottomrule
\end{tabular}%
}
\end{table*}

\begin{table}[!b]
\centering
\caption{\textbf{Multi-turn video editing.} PAB applied without training to spatiotemporal latents (3D-PAB) on Wan2.2-5B (81 frames) and LTX-2.5~22B (73 frames). Rows below the grey rule pass latents directly between turns (\textbf{bold}: best within each setting).}
\label{tab:video_main}
\setlength{\tabcolsep}{3.0pt}
\footnotesize
\renewcommand{\arraystretch}{0.76}
\resizebox{\columnwidth}{!}{%
\begin{tabular}{@{}lcccccc@{}}
\toprule
& \multicolumn{3}{c}{\textbf{Turn 10 (BG / Motion)}} & \multicolumn{2}{c}{\textbf{Turn 100}} & \textbf{Peak} \\
\cmidrule(lr){2-4}\cmidrule(lr){5-6}\cmidrule(lr){7-7}
\textbf{Method} & PSNR$\uparrow$ & SSIM$\uparrow$ & Flick.$\downarrow$ & PSNR$\uparrow$ & Flick.$\downarrow$ & VRAM \\
\midrule
\multicolumn{7}{@{}l}{\textbf{(a) Wan2.2-5B} (Lucy-Edit-Dev, 81f, Pixel)} \\
Vanilla~\citep{decart2025lucyedit} & 18.14 & 0.532 & 4.52 & -- & -- & 33.7\,G \\
\rowcolor{klein4hi}
\textbf{\ours 3D-PAB} & \textbf{28.27} & \textbf{0.923} & \textbf{2.66} & -- & -- & \textbf{33.8\,G} \\
\midrule
\multicolumn{7}{@{}l}{\textbf{(b) LTX-2.5~22B} (EditAnything v2, 73f, 3-Clip T10 \& T100)} \\
Vanilla~\citep{editanything2026ltx} & 12.35 & 0.758 & 8.29 & 8.58 & 19.39 & \textbf{22.4\,G} \\
3D Emu Edit & 15.37 & 0.814 & 6.59 & \textbf{24.57} & 2.84 & \textbf{22.4\,G} \\
Revelio Video~\citep{lin2026revelio} & 15.53 & 0.803 & 7.20 & 8.40 & 31.71 & 25.7\,G \\
\rowcolor{klein9hi}
\textbf{\ours 3D-PAB} & \textbf{18.71} & \textbf{0.902} & \textbf{4.80} & 24.43 & \textbf{2.59} & \textbf{22.4\,G} \\
\arrayrulecolor{black!20}\midrule\arrayrulecolor{black}
Revelio Video (latent) & 17.30 & 0.848 & 6.81 & \textbf{26.12} & \textbf{2.54} & 25.7\,G \\
\rowcolor{klein4hi}
\textbf{\ours 3D-PAB (latent)} & \textbf{18.94} & \textbf{0.902} & \textbf{5.07} & 24.45 & 2.63 & \textbf{22.4\,G} \\
\bottomrule
\end{tabular}%
}
\vspace{-4pt}
\end{table}

\begin{figure*}[!t]
\centering
\includegraphics[width=0.97\textwidth]{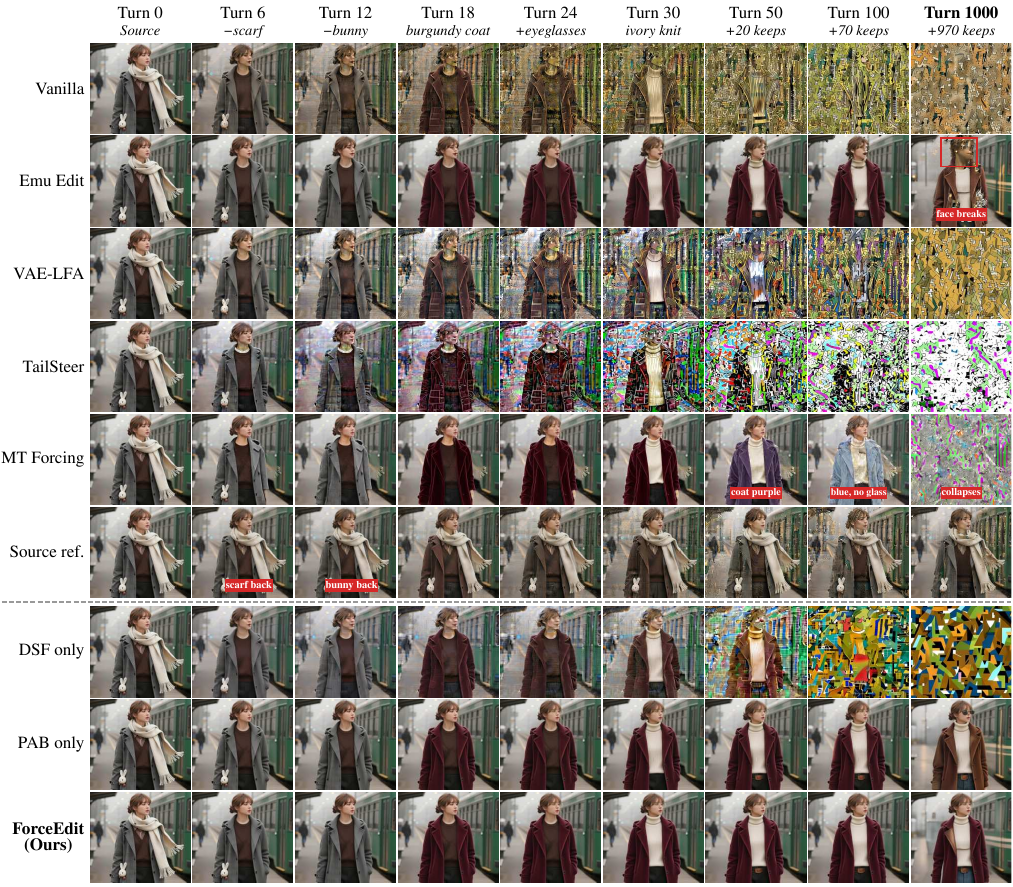}
\vspace{-6pt}
\caption{\textbf{Qualitative comparison over 1,000 turns on \sense.} Five cumulative edits (Turns~6--30) are followed by keep turns up to Turn~1,000. Baselines lie above the dashed line and \ours ablations below it. Red callouts mark reverted removals, attribute drift, and facial or global collapse; only the full \ours keeps every edit and the scene intact.}
\label{fig:teaser}
\end{figure*}

\vspace{-2pt}\noindent\textbf{Backbones and Training.}~The main paper reports four image backbones: the 4-step \klein and \kleinnine~\citep{bfl2025flux2}, the dual-encoder \qwen~\citep{wu2025qwenimage}, and the 8-step VAE-free \sense~\citep{sensenova2026u15}. We further test seven editors from four families (11 in total) and two open video editors, Wan2.2-5B~\citep{decart2025lucyedit} and LTX-2.5~22B~\citep{editanything2026ltx}, without training. Following~\citep{zhao2026mtopsd,li2026tailsteer}, DSF trains one rank-16 LoRA per backbone in under 1.5 GPU-hours without paired targets, on 160 chains for \klein and on 240 mixed chains plus 80 MagicBrush~\citep{zhang2023magicbrush} chains with Otsu debiasing for the others, all disjoint from the test sets. PAB uses $\lambda_{\text{anchor}}{=}0.90$ throughout.

\vspace{-2pt}\noindent\textbf{Baselines.}~We compare with the vanilla editor, Emu Edit~\citep{sheynin2024emu}, VAE-LFA~\citep{wang2026vaelfa}, FreqEdit~\citep{liao2026freqedit}, and ConsLoRA~\citep{consist2026lora} (scale $0.6$) on every backbone, and with official checkpoints where they exist: the sparse-token editors SpotEdit~\citep{qin2026spotedit} and Revelio~\citep{lin2026revelio} (\kleinnine), 30-step MT-OPSD~\citep{zhao2026mtopsd} (\kleinnine, \qwen), 50-step TailSteer~\citep{li2026tailsteer} (\kleinnine, \sense), 8-step MT Forcing~\citep{chen2026mtforcing} (\sense), and the 50-step video-prior \vincie~\citep{qu2025vincie}. AnchorEdit~\citep{xu2026anchoredit} has no public weights.

\vspace{-2pt}\noindent\textbf{Benchmarks and Metrics.}~We evaluate LME-Local-15~\citep{zhao2026mtopsd} (20 processes: 5 edits + 2 keeps each), MSE-Bench~\citep{qu2025vincie} (20 mixed 5-turn processes), Add \& Preserve~\citep{li2026tailsteer} (100 images $\times$ 10 edits, scored outside the edit box and by COA@10), 23 portrait chains, and two 1,000-turn stress tests: a portrait with 5 edits and 995 keep turns, and \texttt{ActiveEdit-1000} with 1,000 consecutive edits. We report PSNR$\uparrow$, LPIPS$\downarrow$~\citep{zhang2018lpips}, $\Delta E\downarrow$, DINOv2 distance$\downarrow$~\citep{oquab2024dinov2}, RoMa pixel shift (\texttt{Pix.}$\downarrow$)~\citep{he2025matchanything}, DRS$\uparrow$~\citep{chen2026mtedit,wu2025visualquality,zhao2026rali}, and blind Qwen3-VL-8B scores for content consistency (\texttt{CC}$\uparrow$) and edit success (\texttt{Edit}$\uparrow$)~\citep{bai2025qwen3vl}. All methods share the same seeds, instruction prompts, and pixel re-encoding.

\vspace{-4pt}\subsection{Comparison with Prior Methods}
\label{sec:open_domain}

\vspace{-2pt}\noindent\textbf{Qualitative Results.}~Figs.~\ref{fig:qual_grid} and~\ref{fig:teaser} compare stability from 15 to 1,000 turns. On 15-turn \kleinnine chains, the vanilla editor shifts the global tone and sparse-token copying erodes backgrounds and subjects, whereas \ours keeps the RGB difference of untouched regions near zero. Over 1,000 turns on \sense, open-loop editors diverge, static source referencing brings removed objects back, pixel copying breaks faces, and the 8-frame KV memory drifts once it is full; \ours keeps lighting and edits intact through Turn~1,000.

\vspace{-2pt}\noindent\textbf{Quantitative Results.}~Tables~\ref{tab:public} and~\ref{tab:add_preserve} support three findings.
\emph{1)~Anchoring the flow avoids the trade-off between copying and drift.}
Frequency and latent filters leave the directional bias intact, and pixel-copying and sparse-token editors (SpotEdit, Revelio) erode once each turn passes through pixels, ending 11.9\,dB below \ours on Add \& Preserve. Anchoring the flow keeps preservation flat and still resets cleanly on global edits.
\emph{2)~Preservation must not come from suppressing edits.}
Unanchored rollout tuning still drifts at a high step cost, and a persistent Turn-0 KV memory scores well on the background only because it leaves edits undone ($10.1\%$ COA@10) and then collapses once its cache is full. \ours leads on preservation and edit adherence at the same time.
\emph{3)~A clean anchor beats a growing history.}
Conditioning on past edited frames carries their re-encoding errors forward, whereas one updated anchor stays sharp at constant cost.

\begin{figure}[!t]
\centering
\centering\includegraphics[width=0.93\columnwidth]{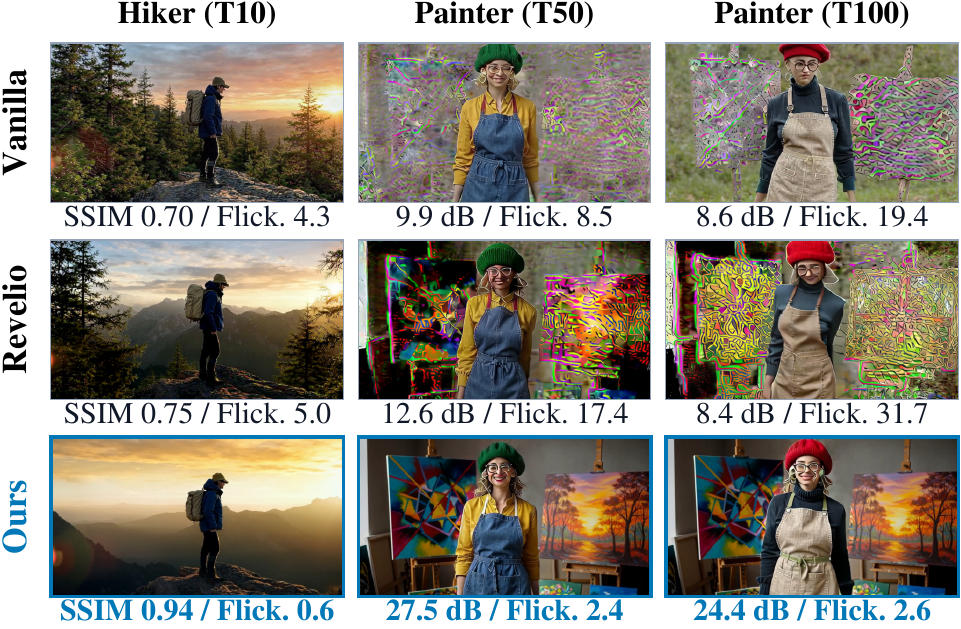}
\vspace{-5pt}
\caption{\textbf{Multi-turn video editing on LTX-2.5~22B.} Center frames of \emph{hiker} (Turn~10) and \emph{painter} (Turns~50 and 100, all edit turns). The vanilla editor and Revelio hallucinate trees and collapse, whereas 3D-PAB preserves the skyline and the painting.}
\label{fig:video_3x3_col}
\vspace{-3pt}
\end{figure}

\vspace{-2pt}\noindent\textbf{1,000 Active Edits and Video Editing.}~Stability also holds when every turn is an edit and when the editor is a video model. Over 1,000 consecutive edits on \sense (Fig.~\ref{fig:toy}d), unanchored editors, pixel copying, and fixed-window KV caches all collapse, whereas \ours keeps the background and edit adherence at constant latency. Applied without training to spatiotemporal video latents, PAB likewise stops spatial drift, hallucinations from earlier prompts, and flicker on Wan2.2-5B and LTX-2.5~22B for 100 turns at constant memory (Table~\ref{tab:video_main}, Fig.~\ref{fig:video_3x3_col}).

\vspace{-4pt}\subsection{Ablation Study and Efficiency}
\label{sec:ablations}

\begin{table*}[t]
\centering
\caption{\textbf{Comparison and ablation on Add \& Preserve (\kleinnine).} On 100 images with 10 pixel-re-encoded edits each~\citep{li2026tailsteer}, unanchored, filtering, and sparse-token baselines decay from Turn~5 to Turn~10, \emph{DSF only} drifts, and \emph{PAB only} keeps a mild tone shift; the full \ours stays flat (\textbf{bold}: best, \underline{underline}: second best).}
\label{tab:add_preserve}
\vspace{-4pt}
\setlength{\tabcolsep}{2.5pt}
\footnotesize
\renewcommand{\arraystretch}{0.84}
\resizebox{\textwidth}{!}{%
\begin{tabular}{@{}clccccccccccccccc@{}}
\toprule
& & & \multicolumn{3}{c}{\textbf{Turn 5 (Outside Box)}} & \multicolumn{9}{c}{\textbf{Turn 10 (Outside Box / Full)}} & \textbf{Decay} \\
\cmidrule(lr){4-6}\cmidrule(lr){7-15}\cmidrule(lr){16-16}
\textbf{Model} & \textbf{Method} & \textbf{Steps} & PSNR$\uparrow$ & SSIM$\uparrow$ & LPIPS$\downarrow$ & PSNR$\uparrow$ & SSIM$\uparrow$ & LPIPS$\downarrow$ & $\Delta E$$\downarrow$ & $|\Delta L^*|$$\downarrow$ & DINO$\downarrow$ & Full DINO$\downarrow$ & DRS$\uparrow$ & CC$\uparrow$ & $\Delta\text{PSNR}_{5\to10}$$\downarrow$ \\
\midrule
 & Vanilla & 4 & 20.58 & 0.683 & 0.188 & 16.13 & 0.447 & 0.403 & 21.45 & 3.50 & 0.2329 & 0.2701 & 3.10 & 9.55 & 4.45 \\
 & Emu Edit~\citep{sheynin2024emu} & 4 & 27.66 & \underline{0.923} & 0.053 & 24.55 & 0.890 & 0.089 & \underline{4.70} & 0.82 & 0.0370 & 0.0786 & 3.74 & \underline{9.96} & 3.11 \\
 & VAE-LFA~\citep{wang2026vaelfa} & 4 & 22.64 & 0.751 & 0.156 & 18.95 & 0.575 & 0.324 & 13.39 & \underline{0.63} & 0.2235 & 0.2618 & 3.17 & 9.82 & 3.69 \\
 & FreqEdit~\citep{liao2026freqedit} & 4 & 20.69 & 0.686 & 0.185 & 16.19 & 0.447 & 0.406 & 21.36 & 3.39 & 0.2345 & 0.2734 & 3.05 & 9.66 & 4.50 \\
 & ConsLoRA~\citep{consist2026lora} & 4 & 20.44 & 0.684 & 0.177 & 16.09 & 0.476 & 0.367 & 20.62 & 6.48 & 0.2189 & 0.2549 & 3.31 & 9.84 & 4.35 \\
 & SpotEdit~\citep{qin2026spotedit} & 4 & 25.38 & 0.810 & 0.095 & 20.15 & 0.609 & 0.281 & 14.57 & 1.25 & 0.0622 & 0.1118 & 3.52 & 9.80 & 5.24 \\
 & Revelio~\citep{lin2026revelio} & 4 & 25.39 & 0.808 & 0.097 & 20.16 & 0.611 & 0.282 & 14.58 & 1.46 & 0.0631 & 0.1083 & 3.53 & 9.89 & 5.23 \\
 & MT-OPSD~\citep{zhao2026mtopsd} & 30 & 20.29 & 0.690 & 0.239 & 16.00 & 0.511 & 0.518 & 22.02 & 6.30 & 0.2896 & 0.3259 & 2.86 & 8.52 & 4.29 \\
\cmidrule(l){2-16}
 & w/o Color-Bias Removal & 4 & 21.56 & 0.724 & 0.164 & 16.73 & 0.476 & 0.390 & 19.09 & 3.55 & 0.1800 & 0.2147 & 3.23 & 9.62 & 4.83 \\
 & w/o Rollout ($E{=}1$) & 4 & 21.47 & 0.727 & 0.152 & 16.90 & 0.502 & 0.343 & 20.11 & 3.06 & 0.1902 & 0.2276 & 3.20 & 9.64 & 4.57 \\
 & DSF only (few-shot) & 4 & 21.04 & 0.728 & 0.159 & 16.19 & 0.485 & 0.372 & 21.00 & 5.86 & 0.1799 & 0.2159 & 3.17 & 9.67 & 4.85 \\
 & PAB only (training-free) & 4 & \underline{28.37} & 0.893 & \underline{0.036} & \underline{28.03} & \underline{0.892} & \underline{0.036} & 5.36 & 0.75 & \underline{0.0076} & \underline{0.0481} & \textbf{3.84} & \textbf{10.00} & \underline{0.34} \\
\rowcolor{klein9hi}
\cellcolor{white}\multirow{-13.4}{*}{\shortstack[c]{\textbf{FLUX.2-}\\\textbf{klein-9B}}} & \textbf{\ours (Full)} & \textbf{4} & \textbf{32.19} & \textbf{0.929} & \textbf{0.015} & \textbf{32.04} & \textbf{0.929} & \textbf{0.016} & \textbf{3.58} & \textbf{0.27} & \textbf{0.0019} & \textbf{0.0421} & \underline{3.83} & \textbf{10.00} & \textbf{0.15} \\
\bottomrule
\end{tabular}%
}
\vspace{-5pt}
\end{table*}

\vspace{-2pt}\noindent\textbf{The Effect of Each Module.}~The $2{\times}2$ ablation (Tables~\ref{tab:public} and~\ref{tab:add_preserve}, Fig.~\ref{fig:teaser}) confirms that both modules are needed. \emph{DSF only} shrinks the color bias, but the remaining per-turn shifts still point the same way, so the background drifts over long horizons. \emph{PAB only} reverses each new shift and bounds the drift, but the biased operator slowly writes its color drift into the anchor (the coat in Fig.~\ref{fig:teaser} turns brown). Only the combination keeps both edits and background intact.

\vspace{-2pt}\noindent\textbf{The Effect of the DSF Terms.}~Ablating the terms of Eq.~\eqref{eq:objective} (Table~\ref{tab:add_preserve}) shows that each has its own role: without color-bias removal the image darkens ($|\Delta L^*|$ of $3.55$ vs.\ $0.27$), training without rollouts ($E{=}1$) does not remove exposure bias, and 1D Otsu prevents leakage on large edits.

\vspace{-2pt}\noindent\textbf{The Effect of the Guarded Mask.}~Static source referencing reverts removals (Fig.~\ref{fig:teaser}), whereas writing verified edits into the anchor keeps them permanent. Over 1,000 turns, the two-reference test and the smoothness filter keep keep-turn speckles out of the anchor, even under JPEG re-encoding.

\vspace{-2pt}\noindent\textbf{Generality and Cost.}~The VAE-free \sense and the dual-encoder \qwen also drift, and the same recipe of a merged LoRA and a single anchor stabilizes all four families (11 editors) at nearly unchanged cost (Table~\ref{tab:efficiency}). \ours also stacks with sparse-token acceleration: on Revelio (FLUX.2-klein-9B) it cuts the per-turn time from 901 to 502\,ms.

\begin{table}[t]
\centering
\caption{\textbf{Runtime, memory, and training cost} on one RTX PRO~6000. \textit{Rel.} is the per-turn time relative to the vanilla editor in (a) and to \ours on the same backbone in (b); $^\dagger$cost grows with the number of turns.}
\label{tab:efficiency}
\vspace{-4pt}
\setlength{\tabcolsep}{3.0pt}
\footnotesize
\renewcommand{\arraystretch}{0.82}
\resizebox{\columnwidth}{!}{%
\begin{tabular}{@{}lc@{\hspace{4pt}}crrr@{}}
\toprule
\textbf{Method} & \textbf{Steps} & \textbf{Weights / Train} & \textbf{Mem.} & \textbf{Per-Turn} & \textbf{Rel.} \\
\midrule
\multicolumn{6}{@{}l}{\textbf{(a) Single-backbone overhead} (\klein, $576{\times}768$, 100 turns)} \\
\addlinespace[1.2pt]
Vanilla & 4 & -- & 16.0\,GiB & 689\,ms & 1.00$\times$ \\
VAE-LFA & 4 & training-free & 16.0\,GiB & 692\,ms & 1.00$\times$ \\
FreqEdit & 4 & training-free & 16.0\,GiB & 697\,ms & 1.01$\times$ \\
Emu Edit & 4 & training-free & 16.0\,GiB & 701\,ms & 1.02$\times$ \\
ConsLoRA & 4 & 368\,MB LoRA & 16.3\,GiB & 808\,ms & 1.17$\times$ \\
\rowcolor{klein4hi}
\textbf{\ours (Ours)} & \textbf{4} & \textbf{46\,MB, 1.5\,h} & \textbf{16.0\,GiB} & \textbf{782\,ms} & \textbf{1.13$\times$} \\
\midrule
\multicolumn{6}{@{}l}{\textbf{(b) Cross-paradigm latency \& memory} ($512{\times}512$, 30--100 turns)} \\
\addlinespace[1.2pt]
MT-OPSD (Klein-9B) & 30 & 333\,MB LoRA & 33.7\,GiB & 14,295\,ms & 15.9$\times$ \\
TailSteer (Klein-9B) & 50 & full (8$\times$H100) & 33.0\,GiB & 19,682\,ms & 21.8$\times$ \\
\rowcolor{klein9hi}
\textbf{\ours (Klein-9B)} & \textbf{4} & \textbf{84\,MB, $<$1.5\,h} & \textbf{33.0\,GiB} & \textbf{901\,ms} & \textbf{1.0$\times$} \\
\rowcolor{klein9hi}
\textbf{\ours + Revelio (9B)} & \textbf{4} & \textbf{+2$\times$r64 (Rev.)} & \textbf{33.6\,GiB} & \textbf{502\,ms} & \textbf{0.56$\times$} \\
\arrayrulecolor{black!20}\midrule\arrayrulecolor{black}
MT-OPSD (Qwen-2511) & 30 & 901\,MB LoRA & 56.2\,GiB & 17,771\,ms & 13.7$\times$ \\
\rowcolor{qwenhi}
\textbf{\ours (Qwen-2511)} & \textbf{4} & \textbf{91\,MB, $<$1.5\,h} & \textbf{55.0\,GiB} & \textbf{1,299\,ms} & \textbf{1.0$\times$} \\
\arrayrulecolor{black!20}\midrule\arrayrulecolor{black}
TailSteer (SenseNova) & 50 & full (8$\times$H100) & 33.2\,GiB & 5,908\,ms & 5.4$\times$ \\
MT Forcing (SenseNova) & 8 & full (35\,GB) & 33.6\,GiB & 1,331\,ms & 1.2$\times$ \\
\rowcolor{sensehi}
\textbf{\ours (SenseNova)} & \textbf{8} & \textbf{195\,MB, $<$1.5\,h} & \textbf{33.3\,GiB} & \textbf{1,085\,ms} & \textbf{1.0$\times$} \\
\arrayrulecolor{black!20}\midrule\arrayrulecolor{black}
\vincie$^\dagger$ (video) & 50 & full (10M vid.) & 26.8\,GiB & 26,403\,ms & $>$18$\times$ \\
\bottomrule
\end{tabular}%
}
\vspace{-4pt}
\end{table}

\vspace{-4pt}
\section{Conclusion and Future Work}
\label{sec:conclusion}

We introduced \textbf{\ours}, which treats operator-level error accumulation and the state-level transport conflict separately: Debiased Self-Forcing (\textbf{DSF}) removes the per-turn bias, and Progressive Anchor Blending (\textbf{PAB}) anchors unedited content without reverting edits.
Added to 11 editors from four families at nearly unchanged cost, \ours keeps few-step editing stable for 1,000 turns, combines with sparse-token acceleration, and transfers without training to video editing. Applying the same principle to interactive world models is a promising next step.

\clearpage
\bibliography{refs}

@article{xu2026anchoredit,
  title={{AnchorEdit}: Maintaining Temporal Consistency in Multi-turn Image Editing via Causal Memory},
  author={Xu, Hang and Ma, Xiaoxiao and Zhang, Guohui and Hu, Yu and Fu, Siming and Huang, Jie and Song, Lin and Huang, Haoyang and Duan, Nan and Zhao, Feng},
  journal={arXiv preprint arXiv:2606.11751},
  year={2026}
}

@inproceedings{qu2025vincie,
  title={{VINCIE}: Unlocking In-context Image Editing from Video},
  author={Qu, Leigang and Cheng, Feng and Yang, Ziyan and Zhao, Qi and Lin, Shanchuan and Shi, Yichun and Li, Yicong and Wang, Wenjie and Chua, Tat-Seng and Jiang, Lu},
  booktitle={International Conference on Learning Representations (ICLR)},
  year={2026}
}

@inproceedings{huang2025selfforcing,
  title={Self Forcing: Bridging the Train-Test Gap in Autoregressive Video Diffusion},
  author={Huang, Xun and Li, Zhengqi and He, Guande and Zhou, Mingyuan and Shechtman, Eli},
  booktitle={Advances in Neural Information Processing Systems (NeurIPS)},
  year={2025}
}

@inproceedings{yin2024dmd,
  title={One-Step Diffusion with Distribution Matching Distillation},
  author={Yin, Tianwei and Gharbi, Micha{\"e}l and Zhang, Richard and Shechtman, Eli and Durand, Fr{\'e}do and Freeman, William T. and Park, Taesung},
  booktitle={Proceedings of the IEEE/CVF Conference on Computer Vision and Pattern Recognition (CVPR)},
  pages={6613--6623},
  year={2024}
}

@inproceedings{yin2024dmd2,
  title={Improved Distribution Matching Distillation for Fast Image Synthesis},
  author={Yin, Tianwei and Gharbi, Micha{\"e}l and Park, Taesung and Zhang, Richard and Shechtman, Eli and Durand, Fr{\'e}do and Freeman, William T.},
  booktitle={Advances in Neural Information Processing Systems (NeurIPS)},
  pages={47455--47487},
  year={2024}
}

@inproceedings{wang2023vsd,
  title={{ProlificDreamer}: High-Fidelity and Diverse Text-to-3D Generation with Variational Score Distillation},
  author={Wang, Zhengyi and Lu, Cheng and Wang, Yikai and Bao, Fan and Li, Chongxuan and Su, Hang and Zhu, Jun},
  booktitle={Advances in Neural Information Processing Systems (NeurIPS)},
  year={2023}
}

@inproceedings{poole2022dreamfusion,
  title={{DreamFusion}: Text-to-3D using 2D Diffusion},
  author={Poole, Ben and Jain, Ajay and Barron, Jonathan T. and Mildenhall, Ben},
  booktitle={International Conference on Learning Representations (ICLR)},
  year={2023}
}

@misc{bfl2025flux2,
  title={{FLUX.2}: Frontier Visual Intelligence},
  author={{Black Forest Labs}},
  howpublished={\url{https://bfl.ai/blog/flux-2}},
  year={2025}
}

@article{bfl2025kontext,
  title={{FLUX.1 Kontext}: Flow Matching for In-Context Image Generation and Editing in Latent Space},
  author={{Black Forest Labs} and Batifol, Stephen and Blattmann, Andreas and Boesel, Frederic and Consul, Saksham and Diagne, Cyril and Dockhorn, Tim and English, Jack and English, Zion and Esser, Patrick and others},
  journal={arXiv preprint arXiv:2506.15742},
  year={2025}
}

@inproceedings{sheynin2024emu,
  title={{Emu Edit}: Precise Image Editing via Recognition and Generation Tasks},
  author={Sheynin, Shelly and Polyak, Adam and Singer, Uriel and Kirstain, Yuval and Zohar, Amit and Ashual, Oron and Parikh, Devi and Taigman, Yaniv},
  booktitle={Proceedings of the IEEE/CVF Conference on Computer Vision and Pattern Recognition (CVPR)},
  pages={8871--8879},
  year={2024}
}

@article{wang2026vaelfa,
  title={Why Do {DiT} Editors Drift? Plug-and-Play Low Frequency Alignment in {VAE} Latent Space},
  author={Wang, Xiaoce and Zhou, Sifan and Wang, Kaifei and Xu, Leli and Qiu, Xuerui and He, Tao and Li, Ming},
  journal={arXiv preprint arXiv:2605.08250},
  year={2026}
}

@inproceedings{liao2026freqedit,
  title={{FreqEdit}: Preserving High-Frequency Features for Robust Multi-Turn Image Editing},
  author={Liao, Yucheng and Liang, Jiajun and Cui, Kaiqian and Zhao, Baoquan and Xie, Haoran and Liu, Wei and Li, Qing and Mao, Xudong},
  booktitle={Proceedings of the IEEE/CVF Conference on Computer Vision and Pattern Recognition (CVPR)},
  pages={43525--43535},
  year={2026}
}

@article{zhao2026mtopsd,
  title={On-Policy Self-Distillation for Multi-Turn Image Editing},
  author={Zhao, Liangbing and Zhuo, Le and Elhoseiny, Mohamed},
  journal={arXiv preprint arXiv:2609.35611},
  year={2026}
}

@inproceedings{hu2022lora,
  title={{LoRA}: Low-Rank Adaptation of Large Language Models},
  author={Hu, Edward J. and Shen, Yelong and Wallis, Phillip and Allen-Zhu, Zeyuan and Li, Yuanzhi and Wang, Shean and Wang, Lu and Chen, Weizhu},
  booktitle={International Conference on Learning Representations (ICLR)},
  year={2022}
}

@inproceedings{xiao2024streamingllm,
  title={Efficient Streaming Language Models with Attention Sinks},
  author={Xiao, Guangxuan and Tian, Yuandong and Chen, Beidi and Han, Song and Lewis, Mike},
  booktitle={International Conference on Learning Representations (ICLR)},
  year={2024}
}

@inproceedings{chen2024diffusionforcing,
  title={Diffusion Forcing: Next-token Prediction Meets Full-Sequence Diffusion},
  author={Chen, Boyuan and Mart{\'i} Mons{\'o}, Diego and Du, Yilun and Simchowitz, Max and Tedrake, Russ and Sitzmann, Vincent},
  booktitle={Advances in Neural Information Processing Systems (NeurIPS)},
  year={2024}
}

@article{oquab2024dinov2,
  title={{DINOv2}: Learning Robust Visual Features without Supervision},
  author={Oquab, Maxime and Darcet, Timoth{\'e}e and Moutakanni, Th{\'e}o and Vo, Huy and Szafraniec, Marc and Khalidov, Vasil and Fernandez, Pierre and Haziza, Daniel and Massa, Francisco and El-Nouby, Alaaeldin and others},
  journal={Transactions on Machine Learning Research (TMLR)},
  year={2024}
}

@inproceedings{zhang2018lpips,
  title={The Unreasonable Effectiveness of Deep Features as a Perceptual Metric},
  author={Zhang, Richard and Isola, Phillip and Efros, Alexei A. and Shechtman, Eli and Wang, Oliver},
  booktitle={Proceedings of the IEEE/CVF Conference on Computer Vision and Pattern Recognition (CVPR)},
  pages={586--595},
  year={2018}
}

@inproceedings{lipman2023flow,
  title={Flow Matching for Generative Modeling},
  author={Lipman, Yaron and Chen, Ricky T. Q. and Ben-Hamu, Heli and Nickel, Maximilian and Le, Matt},
  booktitle={International Conference on Learning Representations (ICLR)},
  year={2023}
}

@article{bai2025qwen3vl,
  title={{Qwen3-VL} Technical Report},
  author={Bai, Shuai and Cai, Yuxuan and Chen, Ruizhe and Chen, Keqin and others},
  journal={arXiv preprint arXiv:2511.21631},
  year={2025}
}

@article{otsu1979threshold,
  title={A Threshold Selection Method from Gray-Level Histograms},
  author={Otsu, Nobuyuki},
  journal={IEEE Transactions on Systems, Man, and Cybernetics},
  volume={9},
  number={1},
  pages={62--66},
  year={1979}
}

@article{li2026tailsteer,
  title={{TailSteer}: Trajectory-Tail Steering for Drift-Resistant Multi-turn Image Editing},
  author={Li, Ruikang and Chen, Zixuan and Wu, Jiarui and Yao, Mingde and Zhang, Yiyuan and Wang, Yujin and Deng, Hanming and Lu, Lewei and Xue, Tianfan},
  journal={arXiv preprint arXiv:2611.06741},
  year={2026}
}

@article{williams1989teacherforcing,
  title={A Learning Algorithm for Continually Running Fully Recurrent Neural Networks},
  author={Williams, Ronald J. and Zipser, David},
  journal={Neural Computation},
  volume={1},
  number={2},
  pages={270--280},
  year={1989}
}

@inproceedings{bengio2015scheduled,
  title={Scheduled Sampling for Sequence Prediction with Recurrent Neural Networks},
  author={Bengio, Samy and Vinyals, Oriol and Jaitly, Navdeep and Shazeer, Noam},
  booktitle={Advances in Neural Information Processing Systems (NeurIPS)},
  year={2015}
}

@inproceedings{ranzato2016sequence,
  title={Sequence Level Training with Recurrent Neural Networks},
  author={Ranzato, Marc'Aurelio and Chopra, Sumit and Auli, Michael and Zaremba, Wojciech},
  booktitle={International Conference on Learning Representations (ICLR)},
  year={2016}
}

@inproceedings{ning2023input,
  title={Input Perturbation Reduces Exposure Bias in Diffusion Models},
  author={Ning, Mang and Sangineto, Enver and Porrello, Angelo and Calderara, Simone and Cucchiara, Rita},
  booktitle={International Conference on Machine Learning (ICML)},
  year={2023}
}

@inproceedings{yin2025causvid,
  title={From Slow Bidirectional to Fast Autoregressive Video Diffusion Models},
  author={Yin, Tianwei and Zhang, Qiang and Zhang, Richard and Freeman, William T. and Durand, Fr{\'e}do and Shechtman, Eli and Huang, Xun},
  booktitle={Proceedings of the IEEE/CVF Conference on Computer Vision and Pattern Recognition (CVPR)},
  year={2025}
}

@article{ho2022cfg,
  title={Classifier-Free Diffusion Guidance},
  author={Ho, Jonathan and Salimans, Tim},
  journal={arXiv preprint arXiv:2207.12598},
  year={2022}
}

@inproceedings{meng2023distillation,
  title={On Distillation of Guided Diffusion Models},
  author={Meng, Chenlin and Rombach, Robin and Gao, Ruiqi and Kingma, Diederik and Ermon, Stefano and Ho, Jonathan and Salimans, Tim},
  booktitle={Proceedings of the IEEE/CVF Conference on Computer Vision and Pattern Recognition (CVPR)},
  year={2023}
}

@inproceedings{sauer2024add,
  title={Adversarial Diffusion Distillation},
  author={Sauer, Axel and Lorenz, Dominik and Blattmann, Andreas and Rombach, Robin},
  booktitle={Proceedings of the European Conference on Computer Vision (ECCV)},
  year={2024}
}

@inproceedings{liu2023rectified,
  title={Flow Straight and Fast: Learning to Generate and Transfer Data with Rectified Flow},
  author={Liu, Xingchao and Gong, Chengyue and Liu, Qiang},
  booktitle={International Conference on Learning Representations (ICLR)},
  year={2023}
}

@inproceedings{brooks2023instructpix2pix,
  title={{InstructPix2Pix}: Learning to Follow Image Editing Instructions},
  author={Brooks, Tim and Holynski, Aleksander and Efros, Alexei A.},
  booktitle={Proceedings of the IEEE/CVF Conference on Computer Vision and Pattern Recognition (CVPR)},
  year={2023}
}

@inproceedings{zhang2023magicbrush,
  title={{MagicBrush}: A Manually Annotated Dataset for Instruction-Guided Image Editing},
  author={Zhang, Kai and Mo, Lingbo and Chen, Wenhu and Sun, Huan and Su, Yu},
  booktitle={Advances in Neural Information Processing Systems (NeurIPS) Datasets and Benchmarks Track},
  year={2023}
}

@inproceedings{hertz2023p2p,
  title={Prompt-to-Prompt Image Editing with Cross Attention Control},
  author={Hertz, Amir and Mokady, Ron and Tenenbaum, Jay and Aberman, Kfir and Pritch, Yael and Cohen-Or, Daniel},
  booktitle={International Conference on Learning Representations (ICLR)},
  year={2023}
}

@inproceedings{meng2022sdedit,
  title={{SDEdit}: Guided Image Synthesis and Editing with Stochastic Differential Equations},
  author={Meng, Chenlin and He, Yutong and Song, Yang and Song, Jiaming and Wu, Jiajun and Zhu, Jun-Yan and Ermon, Stefano},
  booktitle={International Conference on Learning Representations (ICLR)},
  year={2022}
}

@inproceedings{avrahami2022blended,
  title={Blended Diffusion for Text-driven Editing of Natural Images},
  author={Avrahami, Omri and Lischinski, Dani and Fried, Ohad},
  booktitle={Proceedings of the IEEE/CVF Conference on Computer Vision and Pattern Recognition (CVPR)},
  year={2022}
}

@article{avrahami2023blended,
  title={Blended Latent Diffusion},
  author={Avrahami, Omri and Fried, Ohad and Lischinski, Dani},
  journal={ACM Transactions on Graphics (TOG)},
  volume={42},
  number={4},
  year={2023}
}

@inproceedings{lugmayr2022repaint,
  title={{RePaint}: Inpainting using Denoising Diffusion Probabilistic Models},
  author={Lugmayr, Andreas and Danelljan, Martin and Romero, Andres and Yu, Fisher and Timofte, Radu and Van Gool, Luc},
  booktitle={Proceedings of the IEEE/CVF Conference on Computer Vision and Pattern Recognition (CVPR)},
  year={2022}
}

@article{almog2025reedvae,
  title={{REED-VAE}: {RE}-Encode Decode Training for Iterative Image Editing with Diffusion Models},
  author={Almog, Gal and Shamir, Ariel and Fried, Ohad},
  journal={Computer Graphics Forum (Eurographics)},
  volume={44},
  number={2},
  year={2025}
}

@inproceedings{chen2025edival,
  title={{EdiVal-Agent}: An Object-Centric Framework for Automated, Fine-Grained Evaluation of Multi-Turn Editing},
  author={Chen, Tianyu and Zhang, Yasi and Zhang, Zhi and Yu, Peiyu and Wang, Shu and Wang, Zhendong and Lin, Kevin and Wang, Xiaofei and Yang, Zhengyuan and Li, Linjie and Lin, Chung-Ching and Xie, Jianwen and Leong, Oscar and Wang, Lijuan and Wu, Ying Nian and Zhou, Mingyuan},
  booktitle={International Conference on Learning Representations (ICLR)},
  year={2026}
}

@inproceedings{zhou2025multiturn,
  title={Multi-turn Consistent Image Editing},
  author={Zhou, Zijun and Deng, Yingying and He, Xiangyu and Dong, Weiming and Tang, Fan},
  booktitle={Proceedings of the IEEE/CVF International Conference on Computer Vision (ICCV)},
  pages={15792--15801},
  year={2025}
}

@article{wu2025qwenimage,
  title={{Qwen-Image} Technical Report},
  author={Wu, Chenfei and Li, Jiahao and Zhou, Jingren and Lin, Junyang and others},
  journal={arXiv preprint arXiv:2508.02324},
  year={2025}
}

@inproceedings{couairon2023diffedit,
  title={{DiffEdit}: Diffusion-based Semantic Image Editing with Mask Guidance},
  author={Couairon, Guillaume and Verbeek, Jakob and Schwenk, Holger and Cord, Matthieu},
  booktitle={International Conference on Learning Representations (ICLR)},
  year={2023}
}

@inproceedings{tumanyan2023pnp,
  title={Plug-and-Play Diffusion Features for Text-Driven Image-to-Image Translation},
  author={Tumanyan, Narek and Geyer, Michal and Bagon, Shai and Dekel, Tali},
  booktitle={Proceedings of the IEEE/CVF Conference on Computer Vision and Pattern Recognition (CVPR)},
  year={2023}
}

@inproceedings{cao2023masactrl,
  title={{MasaCtrl}: Tuning-Free Mutual Self-Attention Control for Consistent Image Synthesis and Editing},
  author={Cao, Mingdeng and Wang, Xintao and Qi, Zhongang and Shan, Ying and Qie, Xiaohu and Zheng, Yinqiang},
  booktitle={Proceedings of the IEEE/CVF International Conference on Computer Vision (ICCV)},
  year={2023}
}

@article{chen2026mtedit,
  title={{MTEdit}: Packed Trajectories Beat Rollouts for Multi-Turn Image Editing},
  author={Chen, Houyuan and Wang, Fanzhou and Fan, Xiangyu and Yang, Songlin and Yang, Zhitao and Zhang, Lvmin and Yang, Pei and Zhao, Hao and Lin, Dahua and Yang, Lei and Rao, Anyi},
  journal={arXiv preprint arXiv:2610.23751},
  year={2026}
}

@inproceedings{wu2025visualquality,
  title={{VisualQuality-R1}: Reasoning-Induced Image Quality Assessment via Reinforcement Learning to Rank},
  author={Wu, Tianhe and Zou, Jian and Liang, Jie and Zhang, Lei and Ma, Kede},
  booktitle={Advances in Neural Information Processing Systems (NeurIPS)},
  year={2025}
}

@inproceedings{zhao2026rali,
  title={Reasoning as Representation: Rethinking Visual Reinforcement Learning in Image Quality Assessment},
  author={Zhao, Shijie and Zhang, Xuanyu and Li, Weiqi and Li, Junlin and Zhang, Li and Xue, Tianfan and Zhang, Jian},
  booktitle={International Conference on Learning Representations (ICLR)},
  year={2026}
}

@article{sensenova2026u15,
  title={{SenseNova-U1.5}: Towards Native Unified Visual Intelligence},
  author={Diao, Haiwen and Wang, Jiahao and Ding, Chenjing and Deng, Hanming and Chen, Jiangnan and Zhang, Ruixi and Wang, Ruohui and Tong, Wenwen and Fan, Xiangyu and Wang, Yubo and others},
  journal={arXiv preprint arXiv:2609.11929},
  year={2026}
}

@misc{consist2026lora,
  title={Consistence Edit {LoRA} for {FLUX.2-klein} and {Qwen-Image-Edit}},
  author={{lrzjason}},
  howpublished={Hugging Face Model Hub},
  year={2026}
}

@inproceedings{yin2025consistedit,
  title={{ConsistEdit}: Highly Consistent and Precise Training-Free Visual Editing},
  author={Yin, Zixin and Chen, Ling-Hao and Ni, Lionel and Dai, Xili},
  booktitle={Proceedings of the SIGGRAPH Asia Conference Papers},
  pages={1--11},
  year={2025}
}

@article{chen2026mtforcing,
  title={{MT Forcing}: Towards Stable and Consistent Multi-Turn Image Editing with Autoregressive Diffusion},
  author={Chen, Houyuan and Wang, Fanzhou and Fan, Xiangyu and Qiu, Zesong and Wei, Yukun and Yang, Songlin and Yang, Zhitao and Zhang, Lvmin and Yang, Pei and Zhao, Hao and Lin, Dahua and Yang, Lei and Rao, Anyi},
  journal={arXiv preprint arXiv:2610.25404},
  year={2026}
}

@article{he2025matchanything,
  title={{MatchAnything}: Universal Cross-Modality Image Matching with Large-Scale Pre-Training},
  author={He, Xingyi and Yu, Hao and Peng, Sida and Tan, Dongli and Shen, Zehong and Bao, Hujun and Zhou, Xiaowei},
  journal={IEEE Transactions on Pattern Analysis and Machine Intelligence (TPAMI)},
  year={2026}
}

@article{lee2026irismix,
  title={{IrisMix}: Compositional Makeup Transfer and Editing with Layered Diffusion},
  author={Lee, Chia-Ming and Chang, Ming-Ching and Li, Xin and Shuai, Hong-Han and Liu, Yu-Lun and Hsu, Chih-Chung},
  journal={arXiv preprint arXiv:2611.35956},
  year={2026}
}

@inproceedings{chen2026regione,
  title={{RegionE}: Adaptive Region-Aware Generation for Efficient Image Editing},
  author={Chen, Pengtao and Zeng, Xianfang and Zhao, Maosen and Shen, Mingzhu and Ye, Peng and Xiang, Bangyin and Wang, Zhibo and Cheng, Wei and Yu, Gang and Chen, Tao},
  booktitle={International Conference on Learning Representations (ICLR)},
  year={2026}
}

@inproceedings{qin2026spotedit,
  title={{SpotEdit}: Selective Region Editing in Diffusion Transformers},
  author={Qin, Zhibin and Tan, Zhenxiong and Wang, Zeqing and Liu, Songhua and Wang, Xinchao},
  booktitle={Proceedings of the IEEE/CVF Conference on Computer Vision and Pattern Recognition (CVPR)},
  year={2026}
}

@article{lin2026revelio,
  title={Fantastic Tokens and Where to Edit Them: Fast, Faithful Editing with Sparse Edit Maps},
  author={Lin, Chih-Hao and Huang, Jin and Li, Haoxiang and Wang, Shenlong},
  journal={arXiv preprint arXiv:2612.11698},
  year={2026}
}

@article{decart2025lucyedit,
  title={{Lucy Edit}: Open-Weight Text-Guided Video Editing},
  author={{DecartAI Team}},
  journal={Technical Report},
  year={2025}
}

@misc{editanything2026ltx,
  title={{EditAnything v2}: Instruction-Guided Video Editing on {LTX-2.5}},
  author={{Alissonerdx and Lightricks}},
  howpublished={Hugging Face Model Hub},
  year={2026}
}
\bibliographystyle{icml2026}

\clearpage
\appendix
\onecolumn
\renewcommand{\topfraction}{0.95}
\renewcommand{\bottomfraction}{0.90}
\renewcommand{\textfraction}{0.05}
\renewcommand{\floatpagefraction}{0.75}
\setcounter{topnumber}{4}
\setcounter{bottomnumber}{3}
\setcounter{totalnumber}{6}
\makeatletter\setlength{\@fptop}{0pt}\setlength{\@fpsep}{10pt plus 2pt}\setlength{\@fpbot}{0pt plus 1fil}\makeatother

\begin{tcolorbox}[colback=klein4hdr!65!white,colframe=blue!45!black,arc=4pt,boxrule=0.7pt,left=10pt,right=10pt,top=7pt,bottom=7pt]
\noindent\textbf{\large Appendix Overview}\\[4pt]
{\small
\begin{tabularx}{\linewidth}{@{}lX@{}}
\textbf{Appendix~\ref{app:details}} & Empirical diagnostics, algorithms, hyperparameters, and baseline settings (Tables~\ref{tab:diag}--\ref{tab:paradigm}, Fig.~\ref{fig:app_curves}) \\
\textbf{Appendix~\ref{app:vlm}} & Evaluation metrics (definitions, computation, purpose), blind VLM protocol, and benchmark chains (Tables~\ref{tab:metrics_def}--\ref{tab:examples_app}) \\
\textbf{Appendix~\ref{app:ablations}} & Anchoring, training ablations, sensitivity, latent masks, Otsu, and Add \& Preserve (Tables~\ref{tab:ablation_lat}--\ref{tab:add_preserve_app}, Figs.~\ref{fig:pareto_tradeoff}--\ref{fig:add_preserve_9b}) \\
\textbf{Appendix~\ref{app:stress}} & 30-turn \& ActiveEdit-1000 stress tests, lossy codecs, combined prompts, and single-turn retention (Tables~\ref{tab:activeedit1000}--\ref{tab:single_turn}, Figs.~\ref{fig:long_horizon_30turn}--\ref{fig:activeedit1000}) \\
\textbf{Appendix~\ref{app:gallery}} & Additional qualitative results across backbones, portraits, and Add \& Preserve (Figs.~\ref{fig:cross_backbone}--\ref{fig:app_add_preserve_scenes}) \\
\textbf{Appendix~\ref{app:community}} & Extended generalization across 11 open-weight backbones and four architecture families (Tables~\ref{tab:app_community_adapt}--\ref{tab:app_all11_stress200_nonlatent}, Figs.~\ref{fig:app_community_stress200}--\ref{fig:app_community_lme}) \\
\textbf{Appendix~\ref{app:story1000}} & Eight-method 1,000-active-edit stylized storytelling and practical boundaries (Fig.~\ref{fig:app_witch1000}) \\
\textbf{Appendix~\ref{app:sparse_compare}} & Sparse-token routing vs.\ decoupled debiasing/anchoring and orthogonal sparse acceleration (Tables~\ref{tab:app_sparse_compare}--\ref{tab:app_sparse_ortho}, Fig.~\ref{fig:app_sparse_compare}) \\
\textbf{Appendix~\ref{app:video_pab}} & Zero-shot 3D extension to multi-turn video editing across Wan2.2-5B and LTX-2.5~22B through Turn~100 (Tables~\ref{tab:app_video_pab}--\ref{tab:app_video_ltx25}, Figs.~\ref{fig:app_video_pab}--\ref{fig:app_video_ltx25}) \\
\end{tabularx}
}
\end{tcolorbox}

\section{Diagnostics, Algorithms, and Implementation Details}
\label{app:details}

\subsection{Empirical Diagnostics}
\label{app:diag}

Table~\ref{tab:diag} verifies both error-accumulation mechanisms from Sec.~\ref{sec:diagnosis}: pixel-space re-encoding worsens 12-turn drift by $-2.75$\,dB PSNR over latent passing, and subtracting $\boldsymbol{\mu}_{\text{bias}}$ cancels teacher darkening ($\Delta L^*$) and cooling ($\Delta b^*$). On large edits ($|S|{=}54\text{--}77\%$), 1D Otsu cuts contamination $3.3\times$ over fixed median ($16.21 \to 4.96\,\Delta E$, Table~\ref{tab:tracker_otsu}c).

\begin{table}[!htbp]
\centering
\caption{\textbf{Error-Accumulation Diagnostics on \klein.} (a)~Pixel-space re-encoding amplifies drift over latent passing. (b)~Guidance darkens ($\Delta L^*$) and cools ($\Delta b^*$) the teacher, and unedited-token debiasing cancels both shifts.}
\label{tab:diag}
\setlength{\tabcolsep}{4.5pt}
\footnotesize
\begin{tabular}{@{}lcccc@{}}
\toprule
\multicolumn{5}{@{}l}{\textbf{(a) Error Accumulation under Pixel-Space Re-Encoding (Vanilla, 12-Turn, 6 Chains)}} \\
Protocol & PSNR$\uparrow$ & LPIPS$\downarrow$ & $\Delta E$$\downarrow$ & T12 $\Delta E$$\downarrow$ \\
\midrule
Latent pass ($\mathcal{R}{=}\mathrm{id}$) & 28.89 & 0.0421 & 4.60 & 16.36 \\
Pixel-space re-encoding ($\mathcal{R}_{\text{pix}}$) & 26.14 & 0.0707 & 6.46 & 20.47 \\
\midrule
\multicolumn{5}{@{}l}{\textbf{(b) Compact Teacher Single-Step CFG Bias ($\gamma{=}2.0$, CIE Lab)}} \\
Condition & Raw $\Delta L^*$ & Deb.\ $\Delta L^*$ & Raw $\Delta b^*$ & Deb.\ $\Delta b^*$ \\
\midrule
Keep ($\tau{=}0.5$) & $-1.19$ & $\mathbf{+0.01}$ & $-0.93$ & $\mathbf{+0.01}$ \\
Keep ($\tau{=}0.8$) & $-1.38$ & $\mathbf{-0.01}$ & $-1.03$ & $\mathbf{-0.11}$ \\
Edit ($\tau{=}0.5$) & $-1.68$ & $\mathbf{+0.06}$ & $-1.13$ & $\mathbf{+0.04}$ \\
Edit ($\tau{=}0.8$) & $-1.17$ & $\mathbf{-0.03}$ & $-0.39$ & $\mathbf{-0.06}$ \\
\bottomrule
\end{tabular}
\end{table}

\subsection{Training and Inference Algorithms}
\label{app:algs}

Algorithms~\ref{alg:train} and~\ref{alg:hybrid} summarize one DSF training step and one PAB inference turn, followed by our losses and detectors.

\begin{icmlalgorithm}[ht]{Debiased Self-Forcing (DSF) Training Step}
\label{alg:train}
\noindent\textbf{Input:} Chain $(\mathbf{I}_0, c_{1:E}, \mathbf{h}_{1:E})$; student $G_\theta$; frozen teacher $v_\phi^\gamma$; critic $v_\psi$; step $t$.
\begin{enumerate}[leftmargin=16pt,itemsep=2pt,topsep=2pt]
\item \textbf{Encode \& sample exit:} Set $\mathbf{z}_0 \leftarrow \mathcal{E}(\mathbf{I}_0)$ and sample exit step $s \sim \pi(s)$.
\item \textbf{Pixel-space re-encoded rollout (\texttt{no\_grad}):} For $e{=}1,\dots,E$:
  \begin{enumerate}[label=(\alph*),leftmargin=16pt,itemsep=1pt,topsep=1pt]
  \item Advance $G_\theta$ from $\mathbf{z}_{e-1}$ to step $s$; cache $(\mathbf{z}_{e-1}, \mathbf{x}_s^{(e)}, \hat{\mathbf{x}}_e^s)$.
  \item Finish steps $>s$ to $\hat{\mathbf{z}}_e$; apply $\mathbf{z}_e \leftarrow \mathcal{R}_{\text{pix}}(\hat{\mathbf{z}}_e)$ with prob.\ $p_{\text{re}}$ (else $\mathbf{z}_e \leftarrow \hat{\mathbf{z}}_e$).
  \end{enumerate}
\item \textbf{Debiased asymmetric DMD:} Noise $\hat{\mathbf{x}}_e^s$ to $\mathbf{x}_\tau$ ($\tau \sim \mathcal{U}[\tau_{\min},\tau_{\max}]$); query $\hat{\mathbf{x}}_0^{\text{t}}$ (CFG $\gamma$) and $\hat{\mathbf{x}}_0^{\text{aux}}$ (unguided) on $(\mathbf{z}_0, \mathbf{h}_e)$; subtract $\boldsymbol{\mu}_{\text{bias}}$ (Eq.~\ref{eq:debias}) to obtain $\tilde{\mathbf{g}}_e$.
\item \textbf{Update student $\theta$ (every $R$ iters):} Recompute step $s$ with gradients from cached $(\mathbf{z}_{e-1}, \mathbf{x}_s^{(e)})$ and step AdamW on $\mathcal{L}$ (Eq.~\ref{eq:objective}).
\item \textbf{Update critic $\psi$ (every iter):} Step AdamW on flow-matching MSE toward $\boldsymbol{\epsilon} - \sg(\hat{\mathbf{x}}_e^s)$ conditioned on $(\mathbf{z}_0, \mathbf{h}_e)$.
\end{enumerate}
\end{icmlalgorithm}

\begin{icmlalgorithm}[ht]{One Inference Turn with Progressive Anchor Blending (PAB)}
\label{alg:hybrid}
\noindent\textbf{Init ($e{=}0$):} $\mathbf{z}_{\text{anchor}}^{(0)} \leftarrow \mathcal{E}(\mathbf{I}_0)$ (plus $\mathbf{I}_{\text{anchor}}^{(0)} \leftarrow \mathbf{I}_0$ for dual-vision models).\\
\noindent\textbf{Input (Turn $e \ge 1$):} Anchor $\mathbf{z}_{\text{anchor}}^{(e-1)}$, previous output $(\mathbf{z}_{e-1}, \mathbf{I}_{e-1})$, instruction $c_e$, strength $\lambda_{\text{anchor}}$, flow-anchor weight $\beta$.
\begin{enumerate}[leftmargin=16pt,itemsep=2pt,topsep=2pt]
\item \textbf{Pre-DiT blend (Eq.~\ref{eq:hybrid}):} Set $\tilde{\mathbf{z}}_{\text{cond}} \leftarrow (1 - \lambda_{\text{anchor}})\,\mathbf{z}_{e-1} + \lambda_{\text{anchor}}\,\mathbf{z}_{\text{anchor}}^{(e-1)}$ ($\mathbf{z}_0$ at $e{=}1$; matching RGB blend on dual-vision models).
\item \textbf{Blended-Flow ODE \& re-encode (Eq.~\ref{eq:blended_flow}):} Run fused $K$-step $G_{\theta^\star}(\tilde{\mathbf{z}}_{\text{cond}}, c_e)$ while pulling intermediate velocity predictions toward the geodesic pointing to $\mathbf{z}_{\text{anchor}}^{(e-1)}$ on low-divergence tokens ($\beta{=}0.50$) to produce $\hat{\mathbf{z}}_e$; decode $\mathbf{I}_e = \mathcal{D}(\hat{\mathbf{z}}_e)$ and re-encode $\mathbf{z}_e = \mathcal{E}(\operatorname{quant}_8(\mathbf{I}_e))$.
\item \textbf{Global reset gate (Eq.~\ref{eq:anchor_update}):} If uncentered $\Delta_e$ crosses the reset gate $\mathcal{G}_e$, reset $\mathbf{z}_{\text{anchor}}^{(e)} \leftarrow \mathbf{z}_e$ and return $\mathbf{I}_e$.
\item \textbf{Guarded local anchor update (Eqs.~\ref{eq:mask_reset}--\ref{eq:anchor_update}):} Otherwise compute median-centered soft edit mask $\boldsymbol{\alpha}_e \in [0,1]^N$, filter regions via dual-reference hysteresis and pre-write high-frequency spectral gating, and commit $\mathbf{z}_{\text{anchor}}^{(e)} \leftarrow (1 - \boldsymbol{\alpha}_e)\odot \mathbf{z}_{\text{anchor}}^{(e-1)} + \boldsymbol{\alpha}_e \odot \mathbf{z}_e$.
\end{enumerate}
\end{icmlalgorithm}

\vspace{2pt}\noindent\textbf{Training Objective Equations.}~Equation~\eqref{eq:objective} combines three explicitly defined losses:
\begin{equation*}
\ell_e^{\text{DMD}} = \frac{1}{2}\bigl\|\hat{\mathbf{x}}_e^s - \sg(\hat{\mathbf{x}}_e^s - \tilde{\mathbf{g}}_e)\bigr\|_2^2, \quad
\mathcal{L}_{\text{rec}} = \bigl\|\hat{\mathbf{x}}_{\text{rec}}^{K-1} - \mathbf{z}_0\bigr\|_2^2, \quad
\ell_e^{\text{keep}} = \frac{\bigl\|m_{\text{keep}}^{(e)} \odot (\hat{\mathbf{x}}_e^s - \mathbf{z}_0)\bigr\|_2^2}{\|m_{\text{keep}}^{(e)}\|_1 + \varepsilon}.
\end{equation*}
\begin{itemize}[leftmargin=14pt,itemsep=1.5pt,topsep=2pt]
\item \emph{Debiased DMD ($\ell_e^{\text{DMD}}$):} Uses normalized, clipped gradient $\tilde{\mathbf{g}}_e = \operatorname{clip}_{[-c_{\text{clip}},c_{\text{clip}}]}\bigl((\hat{\mathbf{x}}_0^{\text{aux}} - \tilde{\mathbf{x}}_0^{\text{t}}) / (\operatorname{mean}|\sg(\hat{\mathbf{x}}_e^s) - \tilde{\mathbf{x}}_0^{\text{t}}| + \varepsilon)\bigr)$ with $\mathbf{x}_\tau = (1-\tau)\sg(\hat{\mathbf{x}}_e^s) + \tau\boldsymbol{\epsilon}$; the teacher retains $\mathbf{z}_0$ in its empty-text branch. Late-skewed $\pi(s)$ concentrates supervision on the final two Euler steps ($\Delta\sigma{=}[0.040, 0.070, 0.161, 0.729]$, spanning $89\%$ of the noise range).
\item \emph{Keep-turn recovery ($\mathcal{L}_{\text{rec}}$) \& keep mask ($\ell_e^{\text{keep}}$):} $\mathcal{L}_{\text{rec}}$ recovers $\mathbf{z}_0$ from $r \in \{1,\dots,r_{\max}\}$ pixel-space re-encoding steps under random keep paraphrases; $\ell_e^{\text{keep}}$ activates at $s \ge s_{\min}$ on eroded ground-truth keep masks (zero when absent).
\end{itemize}

\noindent\textbf{Edit-Mask Detectors and Global Reset Gate.}~Step~4 of Algorithm~\ref{alg:hybrid} supports two drop-in edit-mask detectors:
\begin{itemize}[leftmargin=14pt,itemsep=1.5pt,topsep=2pt]
\item \emph{CIE Lab edit-mask detector (default):} Computes $\Delta_e = \operatorname{Lab}(\mathbf{I}_e) - \operatorname{Lab}(\mathbf{I}_{e-1})$, subtracts its channel-wise spatial median $\bar{\Delta}_e$, applies $3{\times}3$ Gaussian smoothing ($\sigma{=}0.8$), thresholds $\|\Delta_e - \bar{\Delta}_e\|_2 > \tau_{\Delta E}$ with a $0.02\%$ area floor (retaining thin straps and jewelry), applies 24\,px dilation and 21\,px feathering, and area-pools to $\boldsymbol{\alpha}_e$ ($\sim$40\,ms/turn, CPU OpenCV).
\item \emph{Zero-decode latent edit-mask detector:} Computes median-centered $\Delta \mathbf{z} = \mathbf{z}_e - \mathbf{z}_{e-1}$, combines token RMS and $0.25\times$ Sobel edge energy ($\tau_{\text{lat}}{=}0.45$, $r{=}0.892$ with Lab $\Delta E$), and matches Lab accuracy with zero extra decodes.
\item \emph{Global reset gate:} Evaluates the \emph{uncentered} difference $\Delta_e$ and resets $\mathbf{z}_{\text{anchor}}^{(e)} \leftarrow \mathbf{z}_e$ when $>\rho_a$ of pixels exceed $\tau_g$ or $\|\bar{\Delta}_e\|_2 > \rho_m$ (latent equivalents: $\tau_{g,\text{lat}}{=}0.45$, $\rho_{m,\text{lat}}{=}0.25$).
\end{itemize}

\subsection{Implementation Details and Hyperparameters}
\label{app:impl}

Table~\ref{tab:hyperparams} lists all default training and inference hyperparameters in a side-by-side lookup format.

\begin{table}[!htbp]
\centering
\caption{\textbf{Default Hyperparameters for \ours.} Inference defaults are shared unchanged across all four core backbones (architecture-specific extensions for the seven additional editors appear in Table~\ref{tab:app_community_adapt}).}
\label{tab:hyperparams}
\setlength{\tabcolsep}{4pt}
\footnotesize
\renewcommand{\arraystretch}{1.04}
\resizebox{\textwidth}{!}{%
\begin{tabular}{@{}ll@{\hspace{10pt}}ll@{}}
\toprule
\multicolumn{2}{@{}l}{\textbf{(a) Training: DSF}} & \multicolumn{2}{@{}l}{\textbf{(b) Inference: PAB}} \\
\cmidrule(r{8pt}){1-2}\cmidrule(l){3-4}
\textbf{Parameter} & \textbf{Default Value} & \textbf{Parameter} & \textbf{Default Value} \\
\midrule
LoRA rank / $\alpha$ & $r{=}16$, $\alpha{=}16$ (46--195\,MB core; 30.7--194.3\,MB ext.) & Anchor strength $\lambda_{\text{anchor}}$ & $0.90$ \\
Sampling steps / rollout & $K{=}4$--$8$ steps, $E{=}8$ turns & Blended-Flow ODE weight $\beta$ & $0.50$ (geodesic pull on low-div.\ tokens) \\
Re-encoding probability $p_{\text{re}}$ & $0.5$ & Merged LoRA scale & $0.75$ ($1.00$ on \sense; 0 extra tokens) \\
Exit schedule $\pi(s)$ & $(0.10, 0.15, 0.30, 0.45)$ & Lab mask / guard & $\tau_{\Delta E}{=}8.5$, dual-ref hysteresis + spectral gate \\
Teacher CFG / noise $\tau$ & $\gamma{=}1.75$, $\tau \in [0.02, 0.98]$ & Latent mask threshold $\tau_{\text{lat}}$ & $0.45$ (RMS $+ 0.25\times$ Sobel) \\
DMD clip / loss weights & $c_{\text{clip}}{=}20$, $\lambda_{\text{rec}}{=}0.25$, $\lambda_{\text{keep}}{=}0.10$ & Lab reset gate & $\tau_g{=}12$, $\rho_a{=}55\%$, $\rho_m{=}14$ \\
Identity / keep bounds & $r_{\max}{=}2$ re-encodings, $s_{\min}{=}2$ & Latent reset gate & $\tau_{g,\text{lat}}{=}0.45$, $\rho_{m,\text{lat}}{=}0.25$ \\
Optimizer (AdamW) & $\beta{=}(0, 0.999)$, wd $0.01$, clip $10$ & RGB detector overhead & $\sim$40\,ms/turn (CPU OpenCV) \\
Learning rates ($\text{stu} / \text{aux}$) & $4{\times}10^{-5}$ / $8{\times}10^{-6}$ & Latent detector overhead & $0$\,ms (zero extra decodes) \\
Budget & $T{=}380$ iters ($R{=}5$, 75 updates; 87.5\,min, 20.8\,GB) & Cross-backbone sharing & Identical defaults on all 4 core models \\
\bottomrule
\end{tabular}%
}
\end{table}

\vspace{2pt}\noindent\textbf{Training Data Construction.}~Following the source-image rollout paradigm of prior on-policy multi-turn editors~\citep{zhao2026mtopsd,li2026tailsteer}, DSF requires only source images $\mathbf{I}_0$ paired with sequential instructions $\{c_e\}$ and cumulative compound prompts $\{\mathbf{h}_e\}$, without paired multi-turn target images for edit supervision:
\begin{itemize}[leftmargin=14pt,itemsep=1.5pt,topsep=2pt]
\item \emph{Portrait/garment set (160 chains, 1,280 turns; \klein):} 80 eight-turn sequential outerwear/accessory removal chains (640 turns, 149 interleaved keep turns; optional reference frames on 359 turns are used solely to derive eroded keep masks for $\ell_e^{\text{keep}}$, never as supervised edit targets) plus 80 eight-turn sequential garment/accessory refinement chains (640 turns, 240 keep turns, zero edit targets).
\item \emph{Mixed open-domain set (240 chains, 1,680 turns; \kleinnine, \qwen, \sense):} Combines the 160 chains above with 80 five-turn open-domain chains from the MagicBrush training split~\citep{zhang2023magicbrush} (400 turns, 160 keep turns), covering additions, replacements, removals, and scene edits.
\item \emph{Zero-shot disjointness:} All 240 training source images and prompts are strictly disjoint from LME-Local-15, MSE-Bench, Add \& Preserve, the 23-chain portrait stress suite, and all test unlayering/refinement validation chains.
\end{itemize}

\begin{figure}[!htbp]
\centering
\includegraphics[width=\textwidth]{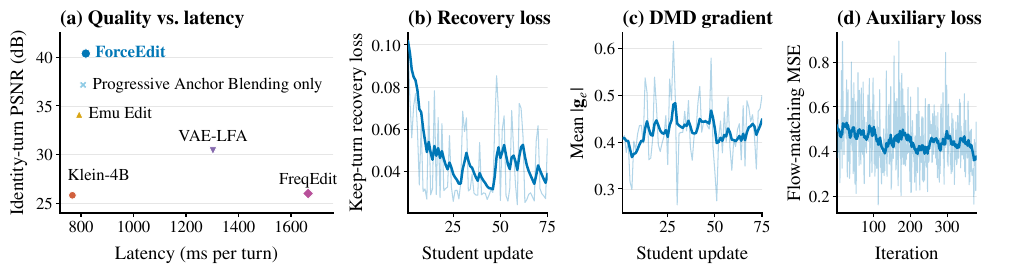}
\caption{\textbf{Efficiency and Training Curves on \klein.} (a)~Identity PSNR vs.\ latency (12-turn portraits). (b--d)~Keep-turn recovery loss declines while DMD gradient norm and auxiliary loss remain bounded (light: raw; dark: moving avg.).}
\label{fig:app_curves}
\end{figure}

\vspace{2pt}\noindent\textbf{Backbone Notes and Training Stability.}
\begin{itemize}[leftmargin=14pt,itemsep=1.5pt,topsep=2pt]
\item \emph{\klein setup:} Student and shared teacher/critic (\kleinbase) share \texttt{AutoencoderKLFlux2} (32 channels, $2{\times}2$ patchified to $C{=}128$) and Qwen3-4B; teacher and critic share one frozen backbone via PEFT adapter toggling ($24.08$\,M LoRA params each), and all 1,266 training prompts are pre-encoded on CPU in \texttt{bfloat16} before offloading the text encoder (microbatch 4, warmup $W{=}5$, 1 RTX PRO 6000).
\item \emph{\qwen setup:} Fuses the official 4-step Lightning LoRA into the 20B MMDiT and maintains synchronized latent and RGB anchors for its two image encoders.
\item \emph{Training convergence (Fig.~\ref{fig:app_curves}):} Over 75 student updates, keep-turn recovery loss drops steadily while DMD gradient magnitude and auxiliary flow-matching MSE stay tightly bounded.
\end{itemize}

\subsection{Baseline Settings and System-Level Comparison}
\label{app:baselines}

Tables~\ref{tab:baselines_app} and~\ref{tab:paradigm} document exact hyperparameters for plug-in baselines and compare \ours at the system level against video-prior, rollout-tuned, and T2I attention-control multi-turn editing frameworks.

\begin{table}[!htbp]
\centering
\caption{\textbf{Baseline and \ours Settings.}}
\label{tab:baselines_app}
\setlength{\tabcolsep}{4.5pt}
\footnotesize
\begin{tabularx}{\textwidth}{@{}lll>{\raggedright\arraybackslash}X@{}}
\toprule
\textbf{Method} & \textbf{Operating Space} & \textbf{Training} & \textbf{Settings} \\
\midrule
Emu Edit~\citep{sheynin2024emu} & Post-hoc RGB & Training-free & Gaussian blur $\sigma{=}3.0$ ($19{\times}19$), revert threshold $\alpha{=}0.03$ on $[0,1]$ L1 diff. \\
VAE-LFA~\citep{wang2026vaelfa} & Post-turn latent & Training-free & Replicate-padded $9{\times}9$ AvgPool low-pass, EMA $\alpha_\mu{=}0.95$, $\alpha_\sigma{=}0.85$ across latent channels. \\
FreqEdit~\citep{liao2026freqedit} & Velocity field & Training-free & 2-level 2D Haar DWT high-freq.\ injection, $v_{\text{ref}}{=}(\mathbf{z}_{\text{prev}}-\mathbf{x}_t)/(-\sigma_t)$, $\alpha_{\text{base}}{=}0.45$, $\gamma{=}1.0$, first 3 steps. \\
ConsLoRA~\citep{consist2026lora} & Adapter weights & Pretrained LoRA & Official consistency LoRA loaded at scale $0.6$ on \klein, \kleinnine, and \qwen (368\,MB on \klein). \\
\ours (Full) & Weights + latent & $<$1.5\,GPU-h & Rank-16 fused DSF LoRA (46--195\,MB core; 30.7--194.3\,MB ext.) + guarded Blended-Flow PAB ($\lambda_{\text{anchor}}{=}0.90$, $\beta{=}0.50$, $\tau_{\Delta E}{=}8.5$, gate $12/55\%/14$). \\
\bottomrule
\end{tabularx}
\end{table}

\begin{table}[!htbp]
\centering
\caption{\textbf{System-Level Comparison of Multi-Turn Editing Frameworks.} \ours supports free-form instructions across four heterogeneous few-step architectures without video pretraining, inversion, or growing token caches.}
\label{tab:paradigm}
\setlength{\tabcolsep}{3.5pt}
\footnotesize
\begin{adjustbox}{max width=\textwidth}
\begin{tabular}{@{}lccccc@{}}
\toprule
\textbf{Dimension} & \textbf{VINCIE}~\citep{qu2025vincie} & \textbf{AnchorEdit}~\citep{xu2026anchoredit} & \textbf{MT-OPSD / TailSteer}~\citep{zhao2026mtopsd,li2026tailsteer} & \textbf{ConsistEdit}~\citep{yin2025consistedit} & \textbf{\ours (Ours)} \\
\midrule
Backbone & 3B / 7B block-causal DiT & Wan2.1-T2V-14B (video) & Klein-9B / Qwen / SenseNova & SD3 / FLUX.1-dev (T2I) & 11 open-weight editors (4 archs) \\
Edit Interface & Free-form instruction & Free-form instruction & Free-form instruction & Paired src/tgt + obj.\ word & Free-form instruction \\
Training Regime & Pretrain on 10M videos & 3-stage full training & 30-step LoRA / full DiT & Training-free & Debiased LoRA / PAB-only \\
Compute Cost & Large video cluster & 8$\times$ A100/H100 & Multi-GPU (8$\times$H100) & 0 train (dual branch) & 1.46\,GPU-h / 0 (PAB-only) \\
Inference Anchoring & Growing full history & Sink + window KV cache & Weight-only (no anchor) & Dual-branch $Q/K/V$ control & PAB (0 extra tokens) \\
Pixel-Space Re-Encoding & Interleaved latent/RGB & Synthetic degradation & Multi-turn rollouts & ODE/RF inversion (SD3 real) & Stochastic re-encoding \\
Public Weights / Code & VINCIE-3B / 7B weights & Code only (no weights) & Official 30--50-step ckpts & T2I + SD3 real code & 30.7--195\,MB LoRAs + wrapper \\
\bottomrule
\end{tabular}
\end{adjustbox}
\end{table}

\vspace{4pt}\noindent\textbf{Comparison with T2I Attention-Control Editors (e.g., ConsistEdit).}~Training-free T2I attention-control frameworks such as ConsistEdit~\citep{yin2025consistedit} (extending PnP~\citep{tumanyan2023pnp} and MasaCtrl~\citep{cao2023masactrl} to MMDiTs) preserve background structure via dual source/target branches and vision-stream attention injection. While effective for T2I attribute replacement, this paradigm differs from single-branch instruction-based multi-turn editing in three ways:
\begin{itemize}[leftmargin=1.2em,topsep=2pt,itemsep=1.5pt,parsep=0pt]
\item \textbf{Paired captions and source keywords.} It requires paired source/target captions and an explicit source-object token per turn, whereas instruction benchmarks provide only free-form edits and object additions refer to entities absent from the source image.
\item \textbf{Inversion and attention hooks.} Real-image editing relies on multi-step ODE/RF inversion and model-specific attention edits rather than single-pass few-step image-conditioned inference.
\item \textbf{Architecture coupling.} Modifying MMDiT attention blocks does not transfer cleanly to heterogeneous instruction editors such as dual-encoder \qwen or VAE-free \sense.
\end{itemize}
By decoupling operator debiasing (DSF) from pre-denoiser progressive anchoring (PAB) without touching internal attention layers, \ours supports additions, removals, and global edits natively across all architectures at near-vanilla latency, while also offering a training-free PAB-only operating point.

\FloatBarrier
\section{Evaluation Metrics, VLM Protocol, and Benchmark Examples}
\label{app:vlm}

\subsection{Evaluation Metrics}
\label{app:metrics}

Multi-turn degradation spans pixel noise, blur, color/exposure shift, identity erosion, photorealism collapse, and edit erasure. No single score captures every mode (e.g., pixel copying inflates keep-turn PSNR while degrading edited regions), so we combine reference fidelity, perceptual and semantic distances, reference-free quality, and VLM ratings (Table~\ref{tab:metrics_def}).

\begin{table}[!htbp]
\centering
\caption{\textbf{Overview of Multi-Turn Evaluation Metrics.} Each metric targets a distinct failure mode across reference fidelity, perceptual and semantic consistency, standalone visual quality, and cumulative instruction adherence.}
\label{tab:metrics_def}
\setlength{\tabcolsep}{4.5pt}
\footnotesize
\renewcommand{\arraystretch}{0.90}
\begin{tabularx}{\textwidth}{@{}lclX@{}}
\toprule
\textbf{Metric} & \textbf{Dir.} & \textbf{Input / Scope} & \textbf{What It Measures} \\
\midrule
PSNR / S-PSNR (dB) & $\uparrow$ & Keep, $M_{\text{out}}$, or step $(\mathbf{I}_{e-1},\mathbf{I}_e)$ & Pixel fidelity, codec residual, and mean turn-to-turn step PSNR \\
$\Delta\text{PSNR}_{5\to10}$ (dB) & $\downarrow$ & $\text{PSNR}_5 - \text{PSNR}_{10}$ ($M_{\text{out}}$) & Late-horizon background decay rate from Turn~5 to Turn~10 \\
SSIM & $\uparrow$ & Outside-box $(\mathbf{I}_0, \tilde{\mathbf{I}}_t^{\text{out}})$ & Edge, texture, and contrast hold outside the box \\
CIE Lab $\Delta E$, $|\Delta L^*|$, $\Delta b^*$ & $\downarrow$ & Keep, $(\mathbf{I}_0, \mathbf{I}_E)$, or $M_{\text{out}}$ & Color cast, over-saturation, luminance darkening, and cooling \\
LPIPS~\citep{zhang2018lpips} & $\downarrow$ & Keep, $(\mathbf{I}_0, \mathbf{I}_E)$, $M_{\text{out}}$, edits & Perceptual blur, boundary halos, and texture decay \\
DINOv2 / Full DINO~\citep{oquab2024dinov2} & $\downarrow$ & $(\mathbf{I}_0, \mathbf{I}_E)$ or $(\mathbf{I}_0, \tilde{\mathbf{I}}_{10}^{\text{out}})$ & Long-horizon semantic layout and full-image identity stability \\
RoMa Shift (\texttt{Pix.})~\citep{he2025matchanything} & $\downarrow$ & Dense warp $(\mathbf{I}_0, \mathbf{I}_E)$ (px) & Mean geometric pixel displacement across multi-turn processes \\
MTEdit DRS~\citep{chen2026mtedit} & $\uparrow$ & Final $\mathbf{I}_E$ (reference-free) & Standalone photorealism (immune to pixel copying) \\
COA@10~\citep{li2026tailsteer} & $\uparrow$ & Turn-10 interior edit box & Cumulative retention of all 10 added objects \\
Blind VLM~\citep{bai2025qwen3vl} & $\uparrow$ & $(\mathbf{I}_0, \mathbf{I}_E, c_{1:M})$ & Content Consistency (\texttt{CC}, 0--10), \texttt{Edit}/\texttt{Qual.}/\texttt{Pres.} (1--5) \\
\bottomrule
\end{tabularx}
\end{table}

\vspace{2pt}\noindent\textbf{Pixel, Structural, and Chromatic Fidelity.}~For 8-bit decoded RGB images $\mathbf{A}, \mathbf{B} \in [0,255]^{H\times W\times 3}$ over a full frame or binary region mask $M$, we compute masked PSNR and CIE $L^*a^*b^*$ color distance $\Delta E$ as
\begin{equation*}
\operatorname{PSNR}_M(\mathbf{A},\mathbf{B}) = 10\log_{10}\!\frac{255^2}{\frac{1}{3|M|}\sum_{p\in M}\|\mathbf{A}_p - \mathbf{B}_p\|_2^2},
\qquad
\Delta E_M(\mathbf{A},\mathbf{B}) = \frac{1}{|M|}\sum_{p\in M}\|\operatorname{Lab}(\mathbf{A})_p - \operatorname{Lab}(\mathbf{B})_p\|_2,
\end{equation*}
where $\operatorname{Lab}(\cdot)$ maps sRGB to CIE $L^*a^*b^*$ ($L^*\!\in\![0,100]$, $a^*,b^*\!\in\![-128,127]$), PSNR is capped for near-identical pairs ($60$\,dB on keep intervals, $120$\,dB on Add \& Preserve), and absolute luminance drift is $|\Delta L^*| = \bigl|\overline{L^*(\mathbf{B}) - L^*(\mathbf{A})}\bigr|$. In single-step teacher diagnostics (Table~\ref{tab:diag}b), signed $\Delta L^*$ and $\Delta b^*$ separate systematic darkening ($-\Delta L^*$) and blue cooling ($-\Delta b^*$). Structural similarity (SSIM) uses the standard $11{\times}11$ Gaussian window ($\sigma{=}1.5$) over $M_{\text{out}}$.

\vspace{3pt}\noindent\textbf{Perceptual and Semantic Consistency.}~Perceptual fidelity is measured with AlexNet LPIPS~\citep{zhang2018lpips} on $[-1,1]$-normalized RGB images (using spatial feature maps averaged over $M_{\text{out}}$ on Add \& Preserve); on 8-Turn Refine, \texttt{Ed.\ LPIPS} averages $\operatorname{LPIPS}(\mathbf{I}_{t-1}, \mathbf{I}_t)$ over active edit turns to confirm that edits remain responsive. Semantic and subject-identity drift is quantified via cosine distance between $\ell_2$-normalized \texttt{[CLS]} embeddings of DINOv2-Base~\citep{oquab2024dinov2}, $d_{\text{DINO}}(\mathbf{A},\mathbf{B}) = 1 - \langle \hat{f}(\mathbf{A}), \hat{f}(\mathbf{B}) \rangle \in [0,2]$.

\vspace{3pt}\noindent\textbf{Reference-Free Quality and Instruction Adherence.}~Because reference fidelity can be gamed by copying pixels verbatim, we evaluate final outputs $\mathbf{I}_E$ using the reference-free MTEdit Drift Robustness Score~\citep{chen2026mtedit},
\begin{equation*}
\operatorname{DRS}(\mathbf{I}_E) = \tfrac{1}{2}\bigl(\operatorname{VisualQuality\text{-}R1}(\mathbf{I}_E) + \operatorname{RALI}(\mathbf{I}_E)\bigr) \in [0,5],
\end{equation*}
which averages greedy VisualQuality-R1-7B~\citep{wu2025visualquality} (1--5) and CLIP-based prototype scorer RALI~\citep{zhao2026rali} (0--5). To verify that preservation never suppresses edits, Add \& Preserve measures Cumulative Object Accuracy (\texttt{COA@10})~\citep{li2026tailsteer} by cropping the Turn-10 interior editing box (inset by $12$\,px) and querying Qwen3-VL-8B-Instruct~\citep{bai2025qwen3vl} on all 10 requested additions; LME-Local-15, MSE-Bench, and single-turn retention further report blind 1--5 Qwen3-VL-8B ratings for Quality, Preservation, and Editing (Sec.~\ref{app:vlm_protocol}).

\vspace{3pt}\noindent\textbf{Benchmark Pairing and Masking Conventions.}~To isolate background drift without penalizing intended edits, evaluation pairs and masks follow three conventions:
\begin{itemize}[leftmargin=1.2em,topsep=2pt,itemsep=1.5pt,parsep=0pt]
\item \textbf{Interleaved edit-and-keep chains (LME-Local-15, Portrait Stress, 30-Turn, Codec).} Keep-turn metrics compare each post-edit output against the frame following its keep turns (pure keep chains compare against $\mathbf{I}_0$), while final-turn metrics compare $\mathbf{I}_E$ against $\mathbf{I}_0$.
\item \textbf{Add \& Preserve~\citep{li2026tailsteer}.} Outside-box pixel and color metrics average directly over the unedited mask $M_{\text{out}}$, while spatial perceptual and semantic metrics evaluate the inside-box-neutralized prediction $\tilde{\mathbf{I}}_t^{\text{out}} = M_{\text{out}}\odot\mathbf{I}_t + (1{-}M_{\text{out}})\odot\mathbf{I}_0$ so valid additions do not confound preservation.
\item \textbf{Pose-locked Real Unlayering (Tables~\ref{tab:main} and~\ref{tab:op_ablations}).} Keep and edit masks ($M_{\text{keep}}$, $M_{\text{edit}}$) come from CIELAB differences to ground truth, with boundaries removed by morphological filtering; full-frame PSNR uses the whole image.
\end{itemize}

\subsection{Blind VLM Judge Protocol}
\label{app:vlm_protocol}

To complement reference and feature metrics with perceptual judgments, we score every open-domain chain on LME-Local-15 and MSE-Bench using a local \texttt{Qwen3-VL-8B-Instruct}~\citep{bai2025qwen3vl} judge in \texttt{bfloat16} with greedy decoding. Method identities are completely hidden: for each process, the judge receives the source image $\mathbf{I}_0$ (Image~1), final output $\mathbf{I}_E$ (Image~2), and ordered instruction list, returning 1--5 integer scores for \textbf{Quality}, \textbf{Preservation}, and \textbf{Editing}.

\begin{tcolorbox}[colback=gray!6!white,colframe=gray!55!black,arc=4pt,boxrule=0.6pt,left=10pt,right=10pt,top=6pt,bottom=6pt,title={\textbf{Verbatim Qwen3-VL-8B-Instruct Multi-Turn Evaluation Prompt}},coltitle=black,colbacktitle=gray!16!white]
\small\ttfamily\raggedright
You are an expert evaluator of multi-turn image editing.\\
Image 1 is the original source image. Image 2 is the final image after applying the following sequential edits:\\
1. <edit instruction 1>\\
...\\
M. <edit instruction M>\\[4pt]
Score Image 2 on three axes from 1 (worst) to 5 (best):\\
- Quality: photorealism, sharpness, natural lighting/colors, freedom from over-saturation, color cast, contrast explosion, blur, or artifacts.\\
- Preservation: how faithfully all unedited subjects, identity, details, and background regions match Image 1.\\
- Editing: how accurately and completely the requested edits were carried out and retained in Image 2.\\[4pt]
Respond ONLY with a valid JSON object: \{"quality": <1-5>, "preservation": <1-5>, "editing": <1-5>\}
\end{tcolorbox}

\subsection{MTEdit-Bench and MT-Forcing Metrics (IF, CC, DRS, and Pixel)}
\label{app:mtedit_4metrics}

To align directly with the evaluation protocol introduced in MTEdit-Bench~\citep{chen2026mtedit} and MT Forcing~\citep{chen2026mtforcing}, we additionally measure all four complementary metrics across all 37 Table~\ref{tab:public} configurations on both LME-Local-15 and MSE-Bench (Table~\ref{tab:mtedit_4metrics}):
\begin{itemize}[leftmargin=*,topsep=2pt,itemsep=1pt,parsep=0pt]
\item \textbf{Instruction Following (\texttt{IF}$\uparrow$, 0--10):} evaluates fulfillment of each turn's edit instruction and preservation of non-targeted content via the verbatim MTEdit-Bench Appendix~A.8.6 rubric scored with open-weights \texttt{Qwen3-VL-8B-Instruct}~\citep{bai2025qwen3vl} (greedy decoding across all 5 edit cycles on LME-Local-15 and all 5 turns on MSE-Bench).
\item \textbf{Content Consistency (\texttt{CC}$\uparrow$, 0--10):} evaluates cumulative preservation of non-targeted scene content against the initial source image $\mathbf{I}_0$ given the full prompt history via the verbatim MTEdit-Bench Appendix~A.8.7 rubric.
\item \textbf{Drift Robustness Score (\texttt{DRS}$\uparrow$, 0--5):} exact mean of \texttt{VisualQuality-R1-7B} and \texttt{RALI}~\citep{chen2026mtedit,wu2025visualquality,zhao2026rali}.
\item \textbf{Pixel Displacement (\texttt{Pixel}$\downarrow$, px):} geometric alignment between successive outputs computed with official MatchAnything-RoMa~\citep{he2025matchanything} as $\mathrm{Pixel}_i = |\mathcal{M}_i|^{-1}\sum_{(u,v)\in \mathcal{M}_i} \|u - v\|_2$, where $\mathcal{M}_i$ denotes valid dense matches between $\mathbf{I}_{i-1}$ and $\mathbf{I}_i$ ($\mathbf{I}_0 = \mathbf{I}_{\text{src}}$), averaged over edit cycles on LME-Local-15 and all five MSE-Bench transitions.
\end{itemize}
Table~\ref{tab:mtedit_4metrics} confirms that \ours consistently ranks first or top-two across architectures on these external metrics:
\begin{itemize}[leftmargin=1.2em,topsep=2pt,itemsep=1.5pt,parsep=0pt]
\item \textbf{VAE-free \sense.} \ours leads Content Consistency on both LME-Local-15 and MSE-Bench and outperforms MT Forcing across all eight external metrics (IF, CC, DRS, and geometric pixel displacement).
\item \textbf{Latent \klein and dual-encoder \qwen.} Unified Blended-Flow PAB sharply reduces geometric pixel displacement relative to both vanilla and 30-step rollout-tuned baselines while achieving top LME Content Consistency and MSE geometric alignment on \qwen.
\end{itemize}

\begin{table}[!htbp]
\centering
\caption{\textbf{MTEdit-Bench and MT-Forcing four-metric evaluation across all four core backbones and \vincie.} \texttt{IF} and \texttt{CC} (0--10$\uparrow$) use verbatim MTEdit-Bench rubrics with \texttt{Qwen3-VL-8B-Instruct}; \texttt{DRS} (0--5$\uparrow$) averages VisualQuality-R1 and RALI; \texttt{Pixel} (px$\downarrow$) measures MatchAnything-RoMa mean matched-point displacement between successive outputs ($^*$pixel-space LFA; $^\dagger$native $256{\times}256$ evaluated at $512{\times}512$). \textbf{Bold}: best; \underline{underline}: second best.}
\label{tab:mtedit_4metrics}
\setlength{\tabcolsep}{3.8pt}
\footnotesize
\renewcommand{\arraystretch}{0.88}
\resizebox{\textwidth}{!}{%
\begin{tabular}{@{}clcccc|cccc@{}}
\toprule
& & \multicolumn{4}{c|}{\textbf{LME-Local-15 (5 Edit Cycles, 15 Turns)}} & \multicolumn{4}{c}{\textbf{MSE-Bench (Mixed Local+Global, 5 Turns)}} \\
\cmidrule(lr){3-6}\cmidrule(lr){7-10}
\textbf{Model} & \textbf{Method} & IF$\uparrow$ & CC$\uparrow$ & DRS$\uparrow$ & Pixel$\downarrow$ & IF$\uparrow$ & CC$\uparrow$ & DRS$\uparrow$ & Pixel$\downarrow$ \\
\midrule
 & Vanilla & 9.06 & 7.11 & 3.93 & 3.59 & 8.84 & 7.00 & 4.11 & 4.92 \\
 & Emu Edit~\citep{sheynin2024emu} & 9.12 & 7.76 & 4.36 & \underline{1.76} & 8.88 & 7.12 & 4.11 & 4.16 \\
 & VAE-LFA~\citep{wang2026vaelfa} & \textbf{9.14} & 7.78 & 4.11 & 2.39 & 8.79 & 6.93 & 3.87 & 4.45 \\
 & FreqEdit~\citep{liao2026freqedit} & \underline{9.13} & 7.55 & 3.91 & 3.52 & 8.84 & 7.38 & 4.08 & 5.40 \\
 & ConsLoRA~\citep{consist2026lora} & 9.02 & 7.52 & 4.17 & 2.33 & \textbf{9.13} & \underline{7.57} & \textbf{4.26} & \textbf{2.85} \\
\cmidrule(l){2-10}
 & DSF only (few-shot) & 9.09 & 7.80 & 4.28 & 2.79 & 8.88 & 7.38 & 4.16 & 4.02 \\
 & PAB only (training-free) & \underline{9.13} & \textbf{7.91} & \textbf{4.47} & 1.93 & \underline{8.98} & \textbf{7.60} & 4.22 & 3.72 \\
\rowcolor{klein4hi}
\cellcolor{white}\multirow{-8.4}{*}{\shortstack[c]{\textbf{FLUX.2-}\\\textbf{klein-4B}}} & \textbf{\ours (Ours)} & 8.59 & \underline{7.90} & \textbf{4.47} & \textbf{1.17} & 8.88 & \textbf{7.60} & \underline{4.24} & \underline{2.90} \\
\midrule
 & Vanilla & 9.26 & 7.37 & 4.11 & 2.82 & \textbf{9.15} & 7.62 & 4.15 & 7.52 \\
 & Emu Edit~\citep{sheynin2024emu} & 9.16 & 7.76 & 4.43 & 1.55 & 9.06 & 7.73 & \textbf{4.20} & 7.75 \\
 & VAE-LFA~\citep{wang2026vaelfa} & 9.14 & 7.40 & 4.11 & 1.97 & 9.03 & 7.44 & 3.81 & 7.74 \\
 & FreqEdit~\citep{liao2026freqedit} & 9.25 & 7.38 & 4.02 & 2.52 & 9.06 & 7.76 & 4.14 & 6.87 \\
 & ConsLoRA~\citep{consist2026lora} & 9.23 & 7.12 & 4.19 & 2.40 & 9.07 & 7.70 & \textbf{4.20} & 6.99 \\
 & SpotEdit~\citep{qin2026spotedit} & 9.09 & 7.42 & 4.20 & \textbf{1.40} & 8.91 & 7.62 & 4.02 & 7.07 \\
 & Revelio~\citep{lin2026revelio} & 9.14 & 7.47 & 4.28 & \underline{1.53} & 8.92 & \textbf{7.90} & 4.09 & 7.24 \\
 & MT-OPSD~\citep{zhao2026mtopsd} & 9.07 & 6.91 & 3.65 & 3.44 & 8.87 & 7.11 & 3.84 & \textbf{6.27} \\
 & TailSteer~\citep{li2026tailsteer} & 9.21 & \textbf{7.93} & 4.35 & 4.48 & 9.07 & 7.67 & 4.10 & 7.27 \\
\cmidrule(l){2-10}
 & DSF only (few-shot) & \textbf{9.30} & 7.41 & 4.23 & 2.21 & \textbf{9.15} & 7.68 & \underline{4.17} & 7.52 \\
 & PAB only (training-free) & \underline{9.28} & 7.71 & \underline{4.45} & 2.27 & \underline{9.13} & \underline{7.88} & \textbf{4.20} & 7.83 \\
\rowcolor{klein9hi}
\cellcolor{white}\multirow{-12.4}{*}{\shortstack[c]{\textbf{FLUX.2-}\\\textbf{klein-9B}}} & \textbf{\ours (Ours)} & 8.77 & \underline{7.77} & \textbf{4.47} & 1.56 & 8.80 & 7.47 & 4.14 & \underline{6.48} \\
\midrule
 & Vanilla & 8.35 & 5.39 & 4.31 & 6.50 & \underline{9.14} & 7.59 & 4.24 & 7.04 \\
 & Emu Edit~\citep{sheynin2024emu} & 8.29 & 5.77 & \textbf{4.45} & 5.62 & \textbf{9.17} & \underline{7.70} & 4.26 & 5.70 \\
 & VAE-LFA~\citep{wang2026vaelfa} & 8.11 & 4.72 & 4.17 & 7.43 & 8.87 & 7.34 & 3.68 & 6.92 \\
 & FreqEdit~\citep{liao2026freqedit} & 8.19 & 5.25 & 4.30 & 6.82 & 9.10 & 7.60 & 4.23 & \underline{5.67} \\
 & ConsLoRA~\citep{consist2026lora} & 8.02 & 5.43 & 4.33 & 7.75 & 9.10 & \underline{7.70} & 4.27 & 5.85 \\
 & MT-OPSD~\citep{zhao2026mtopsd} & \textbf{9.11} & \underline{6.80} & 4.35 & 9.65 & 8.99 & 7.26 & \textbf{4.38} & 9.72 \\
\cmidrule(l){2-10}
 & DSF only (few-shot) & 8.65 & 5.76 & 4.28 & \underline{4.54} & 9.05 & \textbf{7.75} & 4.22 & 6.17 \\
 & PAB only (training-free) & 8.11 & 5.41 & 4.41 & 7.05 & 9.10 & 7.54 & \underline{4.28} & 6.03 \\
\rowcolor{qwenhi}
\cellcolor{white}\multirow{-9.4}{*}{\shortstack[c]{\textbf{Qwen-Image-}\\\textbf{Edit-2511}}} & \textbf{\ours (Ours)} & \underline{8.75} & \textbf{7.37} & \underline{4.44} & \textbf{1.65} & 8.95 & 7.59 & 4.25 & \textbf{5.29} \\
\midrule
 & Vanilla & \underline{9.26} & 6.57 & 4.14 & 0.90 & \underline{9.05} & 7.58 & 4.28 & 1.55 \\
 & Emu Edit~\citep{sheynin2024emu} & 9.19 & 7.80 & \underline{4.44} & \textbf{0.49} & 9.02 & \underline{7.84} & \underline{4.29} & \textbf{1.00} \\
 & VAE-LFA$^*$~\citep{wang2026vaelfa} & 9.01 & 6.10 & 4.08 & 0.75 & 8.97 & 7.33 & 3.98 & 1.41 \\
 & FreqEdit~\citep{liao2026freqedit} & 9.13 & 6.97 & 4.09 & 0.90 & 8.90 & 7.62 & 4.26 & 1.50 \\
 & TailSteer~\citep{li2026tailsteer} & 9.19 & 6.38 & 2.97 & 1.14 & \textbf{9.08} & 7.57 & 4.01 & \underline{1.15} \\
 & MT Forcing~\citep{chen2026mtforcing} & 8.81 & 7.70 & 4.34 & 0.88 & 8.23 & 7.45 & 4.15 & 4.75 \\
\cmidrule(l){2-10}
 & DSF only (few-shot) & \textbf{9.27} & 7.25 & 3.93 & 1.06 & 9.02 & 7.73 & 4.06 & 1.31 \\
 & PAB only (training-free) & 9.14 & \underline{7.85} & \textbf{4.49} & \underline{0.70} & 8.90 & 7.61 & \textbf{4.33} & 1.48 \\
\rowcolor{sensehi}
\cellcolor{white}\multirow{-9.4}{*}{\shortstack[c]{\textbf{SenseNova-}\\\textbf{U1.5-8B}}} & \textbf{\ours (Ours)} & 9.24 & \textbf{7.92} & 4.40 & 0.77 & 8.98 & \textbf{7.92} & 4.17 & 2.59 \\
\midrule
\textbf{VINCIE-3B}$^\dagger$ & Video-prior~\citep{qu2025vincie} & 8.79 & 6.01 & 2.56 & 1.10 & 8.59 & 6.77 & 3.89 & 7.78 \\
\bottomrule
\end{tabular}%
}
\end{table}

\subsection{Representative Benchmark Instruction Chains}
\label{app:examples}

Table~\ref{tab:examples_app} lists representative multi-turn instruction sequences from LME-Local-15 and MSE-Bench, illustrating how local edits interleave with keep turns and global background replacements.

\begin{table}[!htbp]
\centering
\caption{\textbf{Example Benchmark Instruction Chains.} LME-Local-15 appends two keep turns after each edit; MSE-Bench mixes local edits with global background replacements (underlined).}
\label{tab:examples_app}
\setlength{\tabcolsep}{4pt}
\footnotesize
\begin{adjustbox}{max width=\textwidth}
\begin{tabular}{@{}lp{14.2cm}@{}}
\toprule
\textbf{Process (Suite)} & \textbf{Sequential Editing Instructions} \\
\midrule
\texttt{lme\_0001\_pet} (LME-Local-15) & (1) Change the wall behind the dog to a warm sage-green color. (2) Add a rubber ball on the floor beside the dog. (3) Make the dog lie down on the floor instead of sitting. (4) Change the wooden floor into pale marble tiles. (5) Add a small potted plant in the corner behind the dog. \\
\texttt{lme\_0016\_food} (LME-Local-15) & (1) Change the white plate to a pastel blue one. (2) Add a fourth pancake to the top of the stack. (3) Add a drizzle of maple syrup running down the stack. (4) Add a small pat of butter on top of the pancakes. (5) Remove the top pancake from the stack. \\
\texttt{lme\_0041\_plant} (LME-Local-15) & (1) Change the white pot to a terracotta orange one. (2) Add a second, smaller succulent on the windowsill beside the pot. (3) Add a small watering can beside the pot. (4) Replace the round pot with a square concrete planter. (5) Add a small ceramic figurine beside the planter. \\
\midrule
\texttt{mse\_0000} (MSE-Bench) & (1) Replace the snowman's top hat with a red Santa hat. (2) Change the color of the snowman's scarf to red and white stripes. (3) Remove the snowman's left mitten to reveal a twig hand holding a candy cane. (4) \underline{Replace the background with a snowy forest scene.} (5) Adjust the snowman's orientation to face slightly towards the right. \\
\texttt{mse\_0005} (MSE-Bench) & (1) Replace the plaid pattern with a floral print on the dress while keeping the 1950s silhouette. (2) Add a vintage hat and gloves to complement the dress. (3) Remove the mannequin to make the dress appear suspended in mid-air. (4) \underline{Replace the background with an elegant art deco room.} (5) Replace the hat boxes with vintage suitcases. \\
\bottomrule
\end{tabular}
\end{adjustbox}
\end{table}

\FloatBarrier
\section{Additional Ablations and Sensitivity Analysis}
\label{app:ablations}

The extended ablations have five parts: anchoring and portraits (Sec.~\ref{app:c1}), training ablations (Sec.~\ref{app:c2}), inference sensitivity (Sec.~\ref{app:c3}), progressive-anchor, latent-mask, and Otsu refinements (Sec.~\ref{app:c4}), and cross-backbone Add \& Preserve (Sec.~\ref{app:c5}).

\subsection{Anchoring Modes and Portrait Suite}
\label{app:c1}

Tables~\ref{tab:ablation_lat} and~\ref{tab:main} compare anchoring designs and portrait stress behavior on \klein (turn latency is in Table~\ref{tab:efficiency}):
\begin{itemize}[leftmargin=14pt,itemsep=2pt,topsep=2pt]
\item \emph{Anchoring modes (Table~\ref{tab:ablation_lat}):} PAB holds a decisive edge over static source conditioning ($[\mathbf{z}_{e-1}, \mathbf{z}_0]$) on both identity retention and edit preservation, because updating a progressive anchor keeps unedited regions clean without resurrecting deleted objects or incurring dual-reference attention overhead.
\item \emph{Portrait suite \& adapter scale (Table~\ref{tab:main}):} Pairing DSF with PAB outperforms every baseline and standalone component across identity stability, pose-locked unlayering, and refinement, because operator debiasing removes per-turn color shift while anchoring prevents residual accumulation. Under static masking, raising the LoRA scale trades slight edit fidelity for stronger background hold, whereas PAB achieves stronger preservation at the default scale.
\end{itemize}

\begin{table}[!htbp]
\centering
\caption{\textbf{Anchoring Modes on Vanilla \klein.} Three identity and three unlayering chains (red: undone edit).}
\label{tab:ablation_lat}
\setlength{\tabcolsep}{4.5pt}
\footnotesize
\renewcommand{\arraystretch}{0.95}
\begin{tabular}{@{}lccccc@{}}
\toprule
\textbf{Anchoring Mode} & Keep-Turn$\uparrow$ & LPIPS$\downarrow$ & Uned.\ PSNR$\uparrow$ & Edit$\uparrow$ & Speed \\
\midrule
Vanilla ($[\mathbf{z}_{e-1}]$) & 23.55 & 0.0979 & 26.02 & 16.02 & \textbf{1.00$\times$} \\
Source as reference ($[\mathbf{z}_{e-1}, \mathbf{z}_0]$) & 25.32 & 0.0459 & 28.00 & \textcolor{markbad}{\textbf{12.77}} & 1.17$\times$ \\
\oursrule{6}
\rowcolor{klein9hi}
\textbf{PAB (Ours)} & \textbf{35.63} & \textbf{0.0066} & \textbf{31.75} & \textbf{16.36} & 1.05$\times$ \\
\bottomrule
\end{tabular}
\end{table}

\begin{table}[!htbp]
\centering
\caption{\textbf{Portrait Stress and Garment Unlayering on \klein.} 23 portrait chains at $576{\times}768$ with pixel-space re-encoding; unlayering uses pose-locked ground truth. \textbf{Bold}: best; \underline{underline}: second best.}
\label{tab:main}
\setlength{\tabcolsep}{3.0pt}
\footnotesize
\renewcommand{\arraystretch}{0.95}
\begin{adjustbox}{max width=\textwidth}
\begin{tabular}{@{}lcccccccccccc@{}}
\toprule
& \multicolumn{6}{c}{\textbf{12-Turn Portrait Keep-Turn Stress (Pixel-Space Re-Encoding)}} & \multicolumn{4}{c}{\textbf{Real Unlayering (Pose-Locked GT)}} & \multicolumn{2}{c}{\textbf{8-Turn Refine}} \\
\cmidrule(lr){2-7}\cmidrule(lr){8-11}\cmidrule(lr){12-13}
\textbf{Method} & PSNR$\uparrow$ & LPIPS$\downarrow$ & $\Delta E$$\downarrow$ & T12 DINO$\downarrow$ & T12 $\Delta E$$\downarrow$ & $|\Delta L^*|$$\downarrow$ & GT$\uparrow$ & Keep$\uparrow$ & Keep $\Delta E$$\downarrow$ & Edit$\uparrow$ & T8 DINO$\downarrow$ & Ed.\ LPIPS \\
\midrule
\multicolumn{13}{@{}l}{\textit{Training-free and pretrained baselines}} \\
Vanilla \klein & 25.82 & 0.0741 & 6.52 & 0.1548 & 20.08 & 8.54 & 19.48 & 25.45 & 6.49 & 12.86 & 0.1568 & 0.0418 \\
Emu Edit~\citep{sheynin2024emu} & 34.13 & 0.0192 & \textbf{1.43} & 0.0636 & 8.35 & 4.59 & 20.51 & \underline{31.76} & \underline{2.63} & 13.04 & 0.1398 & 0.0345 \\
VAE-LFA~\citep{wang2026vaelfa} & 30.40 & 0.0597 & 3.29 & 0.1626 & 11.45 & \textbf{0.85} & 20.45 & 27.72 & 4.27 & 12.99 & 0.1540 & 0.0400 \\
FreqEdit~\citep{liao2026freqedit} & 26.00 & 0.0739 & 6.49 & 0.1530 & 19.80 & 8.37 & 19.72 & 25.74 & 6.29 & 12.98 & 0.1569 & 0.0391 \\
\midrule
\multicolumn{13}{@{}l}{\textit{Components of \ours}} \\
w/o Color-Bias Removal & 27.60 & 0.0688 & 5.30 & 0.1502 & 16.96 & 6.02 & 20.48 & 28.24 & 4.68 & 13.00 & 0.1541 & 0.0415 \\
DSF only & 29.19 & 0.0617 & 4.03 & 0.1380 & 13.61 & 2.47 & 20.77 & 29.51 & 4.06 & 13.03 & 0.1444 & 0.0376 \\
PAB only & \underline{37.16} & \underline{0.0066} & 2.11 & \underline{0.0467} & \underline{6.40} & 2.63 & \underline{21.06} & 30.37 & 3.56 & \underline{13.12} & \underline{0.1325} & 0.0364 \\
\oursrule{13}
\rowcolor{klein4hi}
\textbf{\ours (Full)} & \textbf{40.39} & \textbf{0.0030} & \underline{1.44} & \textbf{0.0447} & \textbf{5.29} & \underline{2.30} & \textbf{21.69} & \textbf{33.07} & \textbf{2.57} & \textbf{13.16} & \textbf{0.1178} & 0.0323 \\
\bottomrule
\end{tabular}
\end{adjustbox}
\end{table}

\subsection{Training Component Ablations}
\label{app:c2}

Table~\ref{tab:op_ablations} ablates each training ingredient under matched update budgets. Color-bias removal contributes the largest stability gain over an uncalibrated teacher, because subtracting $\boldsymbol{\mu}_{\text{bias}}$ eliminates the systematic darkening cast that otherwise compounds across turns. Pixel-space re-encoded rollouts give a clear advantage over latent-only rollouts on unedited-region preservation and luminance stability, because the student explicitly adapts to decode-quantize-encode residuals. Adding the identity anchor and late-skewed exits further improves preservation by focusing supervision on the final Euler steps.

\begin{table}[!htbp]
\centering
\caption{\textbf{Training Ablations on \klein.} Top: components ablated at 25 updates. Middle: 75-update models. Bottom: full method. \textbf{Bold}: best overall; \underline{underline}: best in top block.}
\label{tab:op_ablations}
\setlength{\tabcolsep}{5pt}
\footnotesize
\resizebox{\textwidth}{!}{%
\begin{tabular}{@{}lcccccccc@{}}
\toprule
& & \multicolumn{4}{c}{\textbf{12-Turn Portrait Stress (Pixel-Space Re-Encoding)}} & \multicolumn{3}{c}{\textbf{Real Unlayering (GT)}} \\
\cmidrule(lr){3-6}\cmidrule(lr){7-9}
\textbf{Training Variant} & \textbf{Updates} & Keep-Turn$\uparrow$ & LPIPS$\downarrow$ & T12 $\Delta E$$\downarrow$ & $|\Delta L^*|$$\downarrow$ & Final GT$\uparrow$ & Uned.\ PSNR$\uparrow$ & Edit$\uparrow$ \\
\midrule
\multicolumn{9}{@{}l}{\emph{25 student updates}} \\
Debiased LoRA & 25 & \underline{29.51} & \underline{0.0588} & 14.27 & \underline{3.26} & 20.90 & \underline{29.31} & 13.21 \\
w/o Color-Bias Removal & 25 & 26.82 & 0.0866 & 16.15 & 5.83 & 21.34 & 27.67 & 13.88 \\
w/o Pixel-Space Re-Encoding ($p_{\text{re}}{=}0$) & 25 & 29.06 & 0.0598 & 14.79 & 5.28 & \underline{\textbf{21.69}} & 28.47 & \underline{\textbf{14.39}} \\
w/o Keep-Turn Recovery ($\lambda_{\text{rec}}{=}0$) & 25 & 29.03 & 0.0614 & 14.75 & 4.66 & 20.78 & 28.92 & 13.19 \\
Uniform Exit Distribution ($\pi{=}\text{unif.}$) & 25 & 29.22 & 0.0610 & \underline{14.03} & 3.91 & 20.92 & 28.93 & 13.37 \\
\midrule
\multicolumn{9}{@{}l}{\emph{75 student updates}} \\
Vanilla \klein & 0 & 25.82 & 0.0741 & 20.08 & 8.54 & 19.48 & 25.45 & 12.86 \\
w/o Color-Bias Removal & 75 & 27.60 & 0.0688 & 16.96 & 6.02 & 20.48 & 28.24 & 13.00 \\
Debiased LoRA & 75 & 29.19 & 0.0617 & 13.61 & 2.47 & 20.77 & 29.51 & 13.03 \\
\midrule
\multicolumn{9}{@{}l}{\emph{Full method}} \\
\rowcolor{klein4hi}
\textbf{\ours (Full)} & 75 & \textbf{40.39} & \textbf{0.0030} & \textbf{5.29} & \textbf{2.30} & \textbf{21.69} & \textbf{33.07} & 13.16 \\
\bottomrule
\end{tabular}%
}
\end{table}

\subsection{Hyperparameter Sensitivity, Reset Gate, and Quantile Validation}
\label{app:c3}

\begin{figure}[!htbp]
\centering
\includegraphics[width=\textwidth]{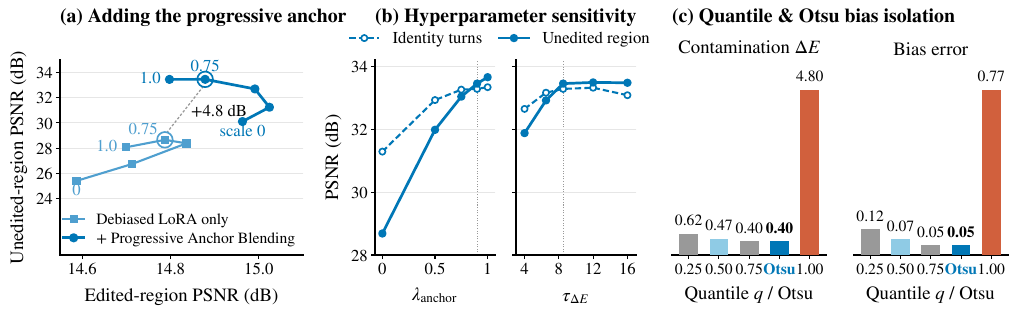}
\caption{\textbf{Trade-Off and Sensitivity on \klein.} (a)~PAB raises unedited-region PSNR without lowering edited-region PSNR. (b)~Results stay flat across anchor strength and mask threshold (dotted: defaults). (c)~The median of unedited tokens isolates teacher bias, whereas the global mean ($q{=}1$) fails.}
\label{fig:pareto_tradeoff}
\end{figure}

\begin{figure}[!htbp]
\centering
\includegraphics[width=\textwidth]{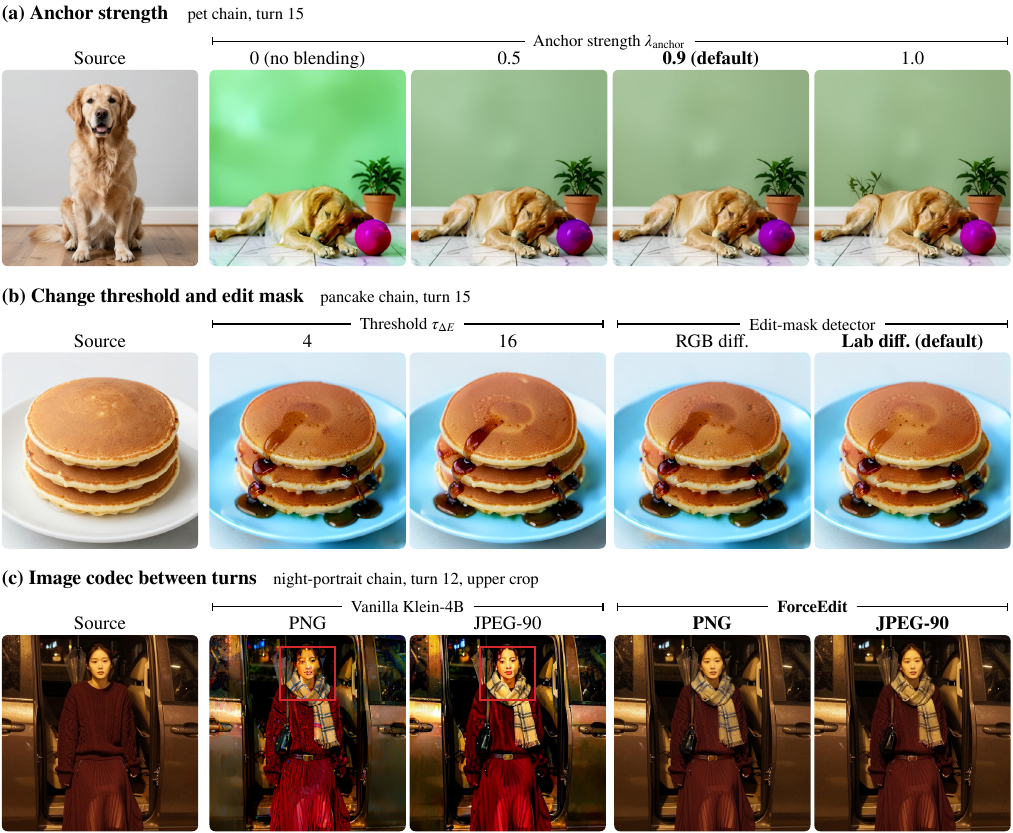}
\caption{\textbf{Qualitative Sensitivity on \klein.} (a)~$\lambda_{\text{anchor}} \ge 0.5$ keeps the wall color. (b)~Tight thresholds or raw RGB leak background jitter into the mask. (c)~Stable under PNG and JPEG-90 re-encoding (red boxes: artifacts).}
\label{fig:sensitivity_grid}
\end{figure}

Figure~\ref{fig:pareto_tradeoff}, Table~\ref{tab:state_sensitivity}, and Figure~\ref{fig:sensitivity_grid} examine sensitivity across inference parameters and unedited-token bias quantiles:
\begin{itemize}[leftmargin=14pt,itemsep=2pt,topsep=2pt]
\item \emph{Anchor strength, threshold, and detector design (Table~\ref{tab:state_sensitivity}a, Figs.~\ref{fig:pareto_tradeoff}a--b, \ref{fig:sensitivity_grid}a--b):} Preservation and edit quality stay stable across a wide plateau of anchor strengths and mask thresholds, showing that \ours needs no delicate per-scene tuning. Soft blending beats hard latching on perceptual smoothness because leaving a small current-state weight lets self-attention harmonize local lighting, while median-centered feathered Lab masks outperform raw RGB and hard binary masks because centering rejects global jitter and feathering prevents boundary seams.
\item \emph{Global reset gate on MSE-Bench (Table~\ref{tab:state_sensitivity}b):} The default reset gate outperforms no reset and strict thresholds, refreshing the anchor on global background changes while avoiding false resets during local edits.
\item \emph{Bias-estimation quantile validation (Table~\ref{tab:state_sensitivity}c, Fig.~\ref{fig:pareto_tradeoff}c):} Restricting bias estimation to lower-change quantiles cleanly removes the teacher's luminance shift without contaminating edited tokens, whereas naive global averaging fails sharply because large semantic edits skew the estimated shift.
\end{itemize}

\begin{table}[!htbp]
\centering
\caption{\textbf{Sensitivity on \klein.} (a)~Anchor strength, mask threshold, and edit-mask variants. (b)~Anchor reset on MSE-Bench. (c)~Teacher-bias quantile ($\boldsymbol{\mu}^*$: ground-truth background shift). \textbf{Bold}: best per column; red: global-mean failure.}
\label{tab:state_sensitivity}
\setlength{\tabcolsep}{4.5pt}
\footnotesize
\renewcommand{\arraystretch}{0.95}
\begin{adjustbox}{max width=\textwidth}
\begin{tabular}{@{}lccccccc@{}}
\toprule
\multicolumn{8}{@{}l}{\textbf{(a) State-Anchor Sensitivity \& Edit-Mask Detector Variants (10 LME-Local-15 + 4 Unlayering Chains)}} \\
\cmidrule(lr){1-8}
\textbf{Configuration} & LME PSNR$\uparrow$ & LME LPIPS$\downarrow$ & T15 DINO$\downarrow$ & T15 $\Delta E$$\downarrow$ & Unl.\ GT$\uparrow$ & Keep$\uparrow$ & Edit$\uparrow$ \\
\midrule
$\lambda_{\text{anchor}}{=}0$ (no blending) & 31.29 & 0.0167 & 0.4002 & 32.41 & 22.15 & 28.68 & 14.77 \\
$\lambda_{\text{anchor}}{=}0.50$ & 32.93 & 0.0113 & 0.3903 & 27.89 & 23.10 & 31.98 & 14.86 \\
$\lambda_{\text{anchor}}{=}0.75$ & 33.26 & 0.0112 & 0.3664 & 27.41 & 23.38 & 33.04 & 14.88 \\
\rowcolor{klein4hi}
$\lambda_{\text{anchor}}{=}0.90$ (Default) & 33.28 & 0.0115 & 0.3556 & 27.16 & 23.51 & 33.45 & 14.89 \\
$\lambda_{\text{anchor}}{=}1.00$ & \textbf{33.34} & 0.0119 & 0.3505 & 26.95 & \textbf{23.58} & \textbf{33.65} & 14.89 \\
\midrule
$\tau_{\Delta E}{=}4.0$ & 32.65 & 0.0126 & 0.3896 & 28.48 & 22.84 & 31.88 & 14.89 \\
$\tau_{\Delta E}{=}6.5$ & 33.16 & 0.0119 & 0.3377 & 27.63 & 23.16 & 32.92 & 14.88 \\
\rowcolor{klein4hi}
$\tau_{\Delta E}{=}8.5$ (Default) & 33.28 & 0.0115 & 0.3556 & 27.16 & 23.51 & 33.45 & 14.89 \\
$\tau_{\Delta E}{=}12.0$ & 33.32 & 0.0121 & 0.3474 & \textbf{26.79} & 23.52 & 33.49 & 14.87 \\
$\tau_{\Delta E}{=}16.0$ & 33.08 & 0.0136 & \textbf{0.3327} & 26.88 & 23.52 & 33.48 & \textbf{14.97} \\
\midrule
Mask: Raw RGB & 32.70 & 0.0121 & 0.3894 & 28.52 & 22.95 & 31.95 & 14.89 \\
Mask: Uncentered Lab & 33.29 & 0.0116 & 0.3494 & 27.34 & 23.52 & 33.48 & 14.87 \\
Mask: Hard Binary & 33.18 & \textbf{0.0111} & 0.3883 & 27.61 & 23.48 & 33.33 & 14.91 \\
\rowcolor{klein4hi}
Mask: Median-Centered Lab (Ours) & 33.28 & 0.0115 & 0.3556 & 27.16 & 23.51 & 33.45 & 14.89 \\
\midrule
\multicolumn{8}{@{}l}{\textbf{(b) Anchor Reset on MSE-Bench (20 Processes)}} \\
\cmidrule(lr){1-8}
\textbf{Gate Setting ($\rho_a / \rho_m$)} & T5 DINO$\downarrow$ & T5 LPIPS$\downarrow$ & $|\Delta L^*|$$\downarrow$ & \# Re-anc.\ (Sess.) & VLM Q$\uparrow$ & VLM P$\uparrow$ & VLM E$\uparrow$ \\
\midrule
Gate OFF (disabled) & 0.4337 & 0.6921 & 18.06 & 0 (0/20) & 3.95 & \textbf{2.55} & \textbf{4.50} \\
Strict ($0.40 / 11.0$) & 0.4327 & 0.6905 & 17.92 & 28 (17/20) & \textbf{4.00} & 2.50 & 4.40 \\
\rowcolor{klein4hi}
Default ($0.55 / 14.0$) & \textbf{0.4320} & \textbf{0.6898} & \textbf{17.87} & 19 (14/20) & \textbf{4.00} & 2.50 & 4.45 \\
Loose ($0.75 / 18.0$) & 0.4324 & 0.6904 & 17.93 & 13 (10/20) & \textbf{4.00} & 2.50 & 4.45 \\
\midrule
\multicolumn{8}{@{}l}{\textbf{(c) Bias-Estimation Quantile Validation on Undistilled Teacher ($\gamma{=}2.0$, Mean over $\tau \in \{0.5, 0.8\}$)}} \\
\cmidrule(lr){1-8}
\textbf{Unedited-Token Quantile $q$} & Keep $\Delta L^*$$\to 0$ & Keep $\Delta E$$\downarrow$ & Edit Contam.\ $\Delta E$$\downarrow$ & $\|\boldsymbol{\mu}_{\text{bias}} - \boldsymbol{\mu}^*\|_2$$\downarrow$ & Edit vs.\ GT PSNR$\uparrow$ & \multicolumn{2}{c}{Edit Area Frac.} \\
\midrule
Raw Teacher (No Debiasing) & $-0.73$ & 2.23 & 2.48 & 0.516 & 21.98 & \multicolumn{2}{c}{11.9\%} \\
$q{=}0.25$ & $\mathbf{+0.03}$ & 1.96 & 0.62 & 0.121 & 22.06 & \multicolumn{2}{c}{11.9\%} \\
\rowcolor{klein4hi}
$q{=}0.50$ (Ours, Median) & $+0.07$ & 1.93 & 0.47 & 0.072 & 22.08 & \multicolumn{2}{c}{11.9\%} \\
$q{=}0.75$ & $+0.07$ & \textbf{1.92} & \textbf{0.40} & \textbf{0.046} & \textbf{22.11} & \multicolumn{2}{c}{11.9\%} \\
$q{=}1.00$ (Global Mean) & $+0.07$ & \textbf{1.92} & \textcolor{markbad}{\textbf{4.80}} & \textcolor{markbad}{\textbf{0.771}} & 20.94 & \multicolumn{2}{c}{11.9\%} \\
\bottomrule
\end{tabular}
\end{adjustbox}
\end{table}

\subsection{Progressive Anchor, Zero-Decode Latent Masks, and Otsu Debiasing}
\label{app:c4}

Table~\ref{tab:tracker_otsu} validates three refinements over simpler variants:
\begin{itemize}[leftmargin=14pt,itemsep=2pt,topsep=2pt]
\item \emph{Progressive anchor vs.\ static cumulative mask (Table~\ref{tab:tracker_otsu}a):} Progressive anchoring clearly outperforms static cumulative masking on long-horizon stability because it also protects previously edited regions from subsequent drift, while matching dual-strength schedules with a single uniform blending weight.
\item \emph{Zero-decode latent edit mask (Table~\ref{tab:tracker_otsu}b):} Combining median-centered latent RMS with latent edge energy (\texttt{Latent RMS+Edge}) matches decoded CIE Lab masking across all suites while matching vanilla latency, because operating directly on latent tokens removes every intermediate VAE decode.
\item \emph{Adaptive 1D Otsu vs.\ fixed median debiasing (Table~\ref{tab:tracker_otsu}c):} On localized edits, both median and Otsu selection match the ground-truth background bound; on large background replacements exceeding half the image, 1D Otsu outperforms fixed median by adaptively shrinking the background subset.
\end{itemize}

\begin{table}[!htbp]
\centering
\caption{\textbf{Anchor, Latent Masks, and Otsu on \klein.} (a)~Static mask vs.\ progressive anchor. (b)~Latent vs.\ Lab masks and latency (decodes). (c)~Median vs.\ Otsu debiasing ($\boldsymbol{\mu}^*$: ground-truth background shift). \textbf{Bold}: best estimated; red: global-mean failure.}
\label{tab:tracker_otsu}
\setlength{\tabcolsep}{4pt}
\footnotesize
\renewcommand{\arraystretch}{0.95}
\begin{adjustbox}{max width=\textwidth}
\begin{tabular}{@{}lcccccccc@{}}
\toprule
\multicolumn{9}{@{}l}{\textbf{(a) Static Cumulative Mask vs.\ Progressive Anchor (\klein, Pixel-Space Re-Encoding)}} \\
\cmidrule(lr){1-9}
\textbf{Anchor Strategy} & 30T DINO$\downarrow$ & 30T LPIPS$\downarrow$ & 30T $\Delta E$$\downarrow$ & 30T Keep$\uparrow$ & LME Keep$\uparrow$ & LME LPIPS$\downarrow$ & LME DINO$\downarrow$ & Unl.\ GT$\uparrow$ \\
\midrule
Static Cumulative Mask & 0.2029 & 0.3819 & 19.82 & 30.08 & 33.52 & 0.0114 & 0.3578 & 24.43 \\
\rowcolor{klein4hi}
\textbf{Progressive Anchor (Uniform $\lambda{=}0.90$, Ours)} & 0.1271 & \textbf{0.3299} & \textbf{16.38} & \textbf{37.84} & \textbf{36.59} & \textbf{0.0056} & \textbf{0.3064} & \textbf{24.44} \\
Progressive Anchor (Dual $\lambda{=}0.90/0.75$) & \textbf{0.1269} & 0.3310 & 16.47 & 37.60 & 36.43 & 0.0059 & 0.3075 & 24.43 \\
\midrule
\multicolumn{9}{@{}l}{\textbf{(b) Zero-Decode Latent-Space Edit-Mask Detection \& 12-Turn Latency (\klein, Pearson $r{=}0.892$ with Lab $\Delta E$)}} \\
\cmidrule(lr){1-9}
\textbf{Edit-Mask Detector} & 30T DINO$\downarrow$ & 30T Keep$\uparrow$ & LME Keep$\uparrow$ & LME LPIPS$\downarrow$ & Unl.\ GT$\uparrow$ & \multicolumn{2}{c}{Latent-Pass ms (Rel., Dec.)} & Pixel Re-Encoding ms (Rel.) \\
\midrule
Vanilla (Reference) & -- & -- & -- & -- & -- & \multicolumn{2}{c}{604.1 (1.00$\times$, 0)} & 668.1 (1.00$\times$) \\
RGB Lab (Decoded) & \textbf{0.1261} & \textbf{37.80} & 36.61 & 0.0056 & \textbf{24.44} & \multicolumn{2}{c}{681.8 (1.13$\times$, 11)} & 708.1 (1.06$\times$) \\
Latent RMS (Zero-Decode) & 0.1284 & 37.67 & 36.60 & 0.0056 & 24.37 & \multicolumn{2}{c}{603.5 (1.00$\times$, 0)} & \textbf{667.4 (1.00$\times$)} \\
\rowcolor{klein4hi}
\textbf{Latent RMS+Edge (Zero-Decode, Ours)} & 0.1270 & \textbf{37.80} & \textbf{36.68} & \textbf{0.0053} & 24.37 & \multicolumn{2}{c}{\textbf{603.4 (1.00$\times$, 0)}} & 667.7 (1.00$\times$) \\
\midrule
\multicolumn{9}{@{}l}{\textbf{(c) Adaptive Bimodal 1D Otsu Color-Bias Removal ($\gamma{=}2.0$, Mean over $\tau \in \{0.5, 0.8\}$)}} \\
\cmidrule(lr){1-9}
\textbf{Color-Bias Estimator} & \multicolumn{2}{c}{Loc.\ Contam.\ $\Delta E$$\downarrow$} & Loc.\ $\|\boldsymbol{\mu}_{\text{bias}}{-}\boldsymbol{\mu}^*\|_2$$\downarrow$ & Loc.\ Edit PSNR$\uparrow$ & Large Sel.\ $q$ & \multicolumn{2}{c}{Large Contam.\ $\Delta E$$\downarrow$} & Large $\|\boldsymbol{\mu}_{\text{bias}}{-}\boldsymbol{\mu}^*\|_2$$\downarrow$ \\
\midrule
Raw Teacher (No Debiasing) & \multicolumn{2}{c}{2.48} & 0.516 & 21.98 & -- & \multicolumn{2}{c}{13.06} & 2.207 \\
Global Mean ($q{=}1.00$) & \multicolumn{2}{c}{\textcolor{markbad}{\textbf{4.80}}} & \textcolor{markbad}{\textbf{0.771}} & 20.94 & 1.00 & \multicolumn{2}{c}{\textcolor{markbad}{\textbf{44.38}}} & \textcolor{markbad}{\textbf{4.449}} \\
Fixed Median ($q{=}0.50$) & \multicolumn{2}{c}{0.47} & 0.072 & 22.08 & 0.50 & \multicolumn{2}{c}{16.21} & 1.530 \\
\rowcolor{klein4hi}
\textbf{Adaptive 1D Otsu (Ours)} & \multicolumn{2}{c}{\textbf{0.40}} & \textbf{0.045} & \textbf{22.11} & 0.35 & \multicolumn{2}{c}{\textbf{4.96}} & \textbf{0.856} \\
\midrule
\emph{Ground-Truth Background (Upper Bound)} & \multicolumn{2}{c}{0.00} & 0.000 & 22.11 & 0.12 & \multicolumn{2}{c}{0.00} & 0.000 \\
\bottomrule
\end{tabular}
\end{adjustbox}
\end{table}

\subsection{Additional Add \& Preserve Backbones (\klein and \sense)}
\label{app:c5}

\begin{figure}[!htbp]
\centering
\includegraphics[width=\textwidth]{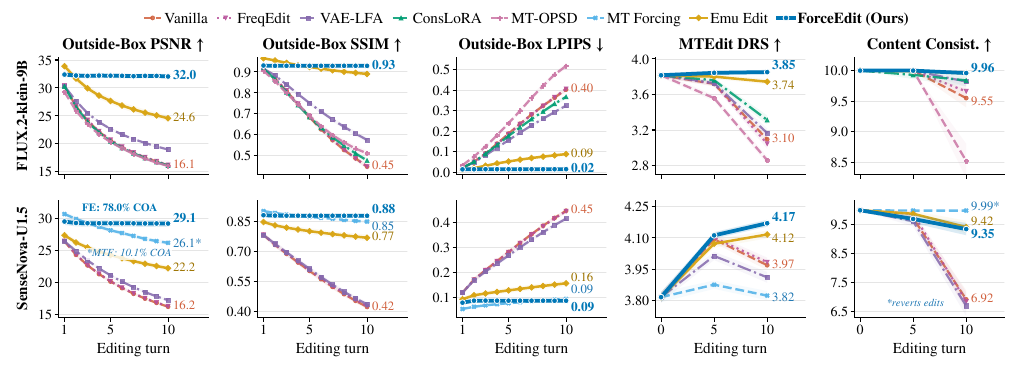}
\caption{\textbf{Progressive anchoring turns cumulative background decay into a flat preservation plateau on Add \& Preserve.} Across 100 Add \& Preserve scenes $\times$ 10 edits on \kleinnine and \sense (PSNR/SSIM/LPIPS, MTEdit DRS, and Content Consistency), open-loop editors erode unedited regions while KV memory ($^*$MT Forcing) reverts earlier edits ($10.1\%$ COA); \ours holds top preservation and perceptual fidelity ($\pm 1$\,SE).}
\label{fig:add_preserve_9b}
\end{figure}

Table~\ref{tab:add_preserve_app} complements Table~\ref{tab:add_preserve} and Fig.~\ref{fig:add_preserve_9b} with complete 100-image $\times$ 10-edit Add \& Preserve breakdowns on \klein and VAE-free \sense:
\begin{itemize}[leftmargin=1.2em,topsep=2pt,itemsep=1.5pt,parsep=0pt]
\item \textbf{Latent \klein.} \ours holds a flat outside-box preservation plateau across all ten edits, sharply improving Turn-10 pixel and perceptual fidelity while cutting semantic drift by two orders of magnitude over Vanilla.
\item \textbf{VAE-free \sense.} \ours ranks first across every Turn-10 outside-box metric while maintaining strong cumulative multi-object retention (COA@10).
\item \textbf{KV-memory transport conflict.} By contrast, 8-image KV MT Forcing decays between Turns~5 and~10 and erases earlier additions inside the edit box (retaining mainly the final object due to its persistent Turn-0 KV anchor), directly confirming the state-level transport conflict of Sec.~\ref{sec:diagnosis}.
\end{itemize}

\begin{table}[!htbp]
\centering
\caption{\textbf{Add \& Preserve (100 images $\times$ 10 edits) on \klein and \sense.} Outside-box fidelity at Turns~5 and~10 and inside-box COA@10 under pixel-space re-encoding ($^*$pixel-space LFA on VAE-free \sense; $^\ddagger$MT Forcing keeps only the Turn-10 object at $10.10\%$ COA@10 due to persistent Turn-0 KV anchoring). \textbf{Bold}: best; \underline{underline}: second best.}
\label{tab:add_preserve_app}
\setlength{\tabcolsep}{3.8pt}
\footnotesize
\renewcommand{\arraystretch}{0.92}
\resizebox{\textwidth}{!}{%
\begin{tabular}{@{}clcccccccccc@{}}
\toprule
& & & \multicolumn{3}{c}{\textbf{Turn 5 (Outside Box)}} & \multicolumn{5}{c}{\textbf{Turn 10 (Outside Box)}} & \textbf{Inside Box} \\
\cmidrule(lr){4-6}\cmidrule(lr){7-11}\cmidrule(lr){12-12}
\textbf{Model} & \textbf{Method} & \textbf{Steps} & PSNR$\uparrow$ & SSIM$\uparrow$ & LPIPS$\downarrow$ & PSNR$\uparrow$ & SSIM$\uparrow$ & LPIPS$\downarrow$ & $\Delta E$$\downarrow$ & DINO$\downarrow$ & COA@10$\uparrow$ \\
\midrule
 & Vanilla & 4 & 17.33 & 0.644 & 0.220 & 12.66 & 0.430 & 0.434 & 32.57 & 0.2569 & 12.50\% \\
 & Emu Edit~\citep{sheynin2024emu} & 4 & 21.15 & 0.820 & 0.129 & 17.29 & 0.718 & 0.230 & 15.35 & 0.1147 & \textbf{13.90\%} \\
 & PAB only (training-free) & 4 & \underline{25.28} & \underline{0.860} & \underline{0.060} & \underline{24.85} & \underline{0.852} & \underline{0.067} & \underline{8.63} & \underline{0.0210} & \underline{12.80\%} \\
\rowcolor{klein4hi}
\cellcolor{white}\multirow{-4.4}{*}{\shortstack[c]{\textbf{FLUX.2-}\\\textbf{klein-4B}}} & \textbf{\ours (Full)} & \textbf{4} & \textbf{31.64} & \textbf{0.929} & \textbf{0.016} & \textbf{31.30} & \textbf{0.926} & \textbf{0.017} & \textbf{3.67} & \textbf{0.0023} & 11.00\% \\
\midrule
 & Vanilla & 8 & 20.09 & 0.602 & 0.282 & 16.16 & 0.422 & 0.448 & 20.24 & 0.3018 & \underline{83.90\%} \\
 & FreqEdit~\citep{liao2026freqedit} & 8 & 20.15 & 0.605 & 0.281 & 16.22 & 0.426 & 0.445 & 20.17 & 0.3007 & \textbf{84.40\%} \\
 & VAE-LFA$^*$~\citep{wang2026vaelfa} & 8 & 21.05 & 0.612 & 0.268 & 17.18 & 0.435 & 0.416 & 16.23 & 0.2870 & 83.50\% \\
 & Emu Edit~\citep{sheynin2024emu} & 8 & 24.23 & 0.800 & 0.128 & 22.17 & 0.767 & 0.157 & \underline{6.71} & 0.0699 & 83.60\% \\
 & MT Forcing$^\ddagger$~\citep{chen2026mtforcing} & 8 & \underline{28.09} & \underline{0.871} & \textbf{0.077} & \underline{26.13} & \underline{0.848} & \underline{0.094} & 6.87 & \underline{0.0283} & 10.10\% \\
\rowcolor{sensehi}
\cellcolor{white}\multirow{-6.4}{*}{\shortstack[c]{\textbf{SenseNova-}\\\textbf{U1.5-8B}}} & \textbf{\ours (Full)} & \textbf{8} & \textbf{29.19} & \textbf{0.877} & \underline{0.087} & \textbf{29.15} & \textbf{0.877} & \textbf{0.087} & \textbf{4.46} & \textbf{0.0124} & 78.00\% \\
\bottomrule
\end{tabular}%
}
\end{table}

\FloatBarrier
\section{Long-Horizon Processes and Robustness}
\label{app:stress}

We evaluate \ours under five extended deployment regimes: 30-turn rollouts (Sec.~\ref{app:d1}), 1,000 consecutive active edits (ActiveEdit-1000, Sec.~\ref{app:ae1000}), lossy inter-turn codecs (Sec.~\ref{app:d2}), single-pass combined prompts (Sec.~\ref{app:d3}), and single-turn capability retention (Sec.~\ref{app:d4}).

\subsection{30-Turn Stress Test}
\label{app:d1}

\begin{figure}[!htbp]
\centering
\includegraphics[width=\textwidth]{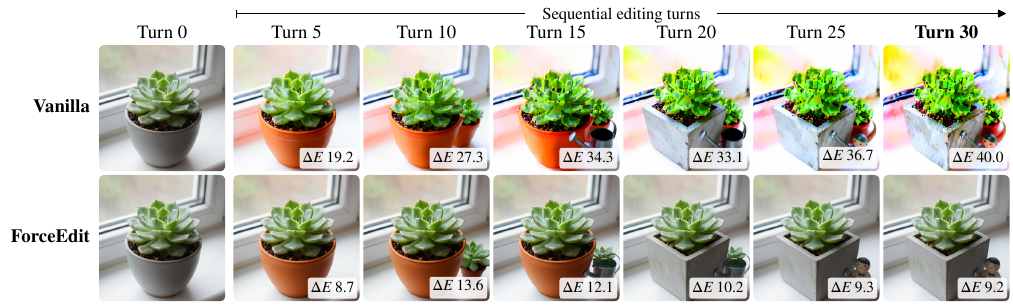}
\caption{\textbf{30-Turn Succulent Chain on \klein.} Vanilla turns the scene neon by turn~20, while \ours stays natural through turn~30 ($\Delta E$ to source in each corner).}
\label{fig:long_horizon_30turn}
\end{figure}

\begin{figure}[!htbp]
\centering
\includegraphics[width=\textwidth]{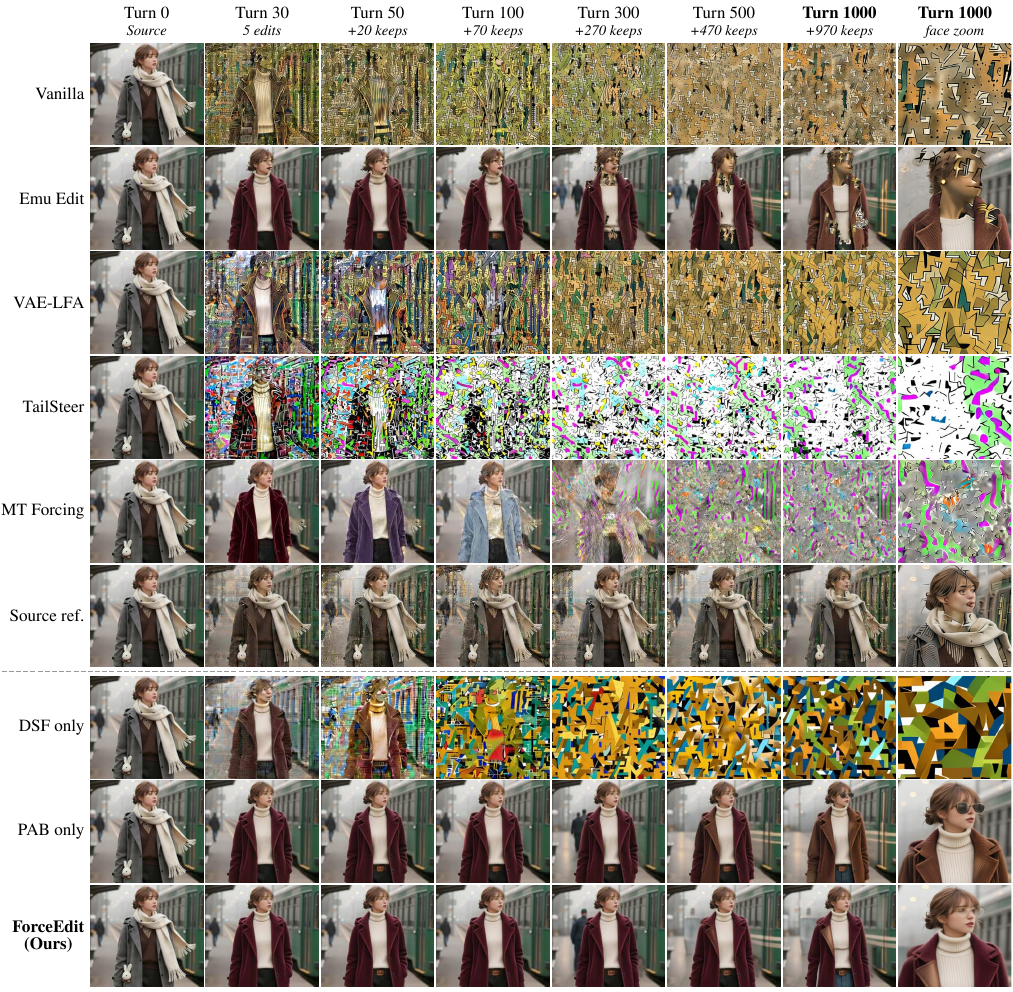}
\caption{\textbf{1,000-Turn Ultra-Long Stress Test on \sense.} Extending Fig.~\ref{fig:teaser} with intermediate milestones (Turns~300 and~500) and a native Turn-1000 face zoom. Open-loop editors (Vanilla, VAE-LFA, TailSteer, DSF-only) collapse into noise early; Emu Edit fractures facial details past Turn~300; 8-frame KV MT Forcing drifts the coat color and drops the glasses before collapsing into neon static; and static source referencing resurrects removed items. Full \ours preserves every cumulative edit, rich burgundy coat tone, and crisp gold eyeglasses cleanly through Turn~1,000, while training-free PAB-only stays artifact-free with only gradual coat-tone drift.}
\label{fig:sensenova_100turn}
\end{figure}

Doubling the horizon to 30 sequential pixel-space re-encoded turns across 6 chains (4 LME + 2 portrait; Fig.~\ref{fig:long_horizon_30turn}, Table~\ref{tab:stress30}) drives vanilla \klein and FreqEdit past $\Delta E > 49$ and LPIPS $> 0.71$. VAE-LFA limits luminance shift ($|\Delta L^*|{=}2.28$) via color washout (T30 DINOv2 $0.5416$), while Emu Edit over-saturates edited regions ($\Delta E\,26.04$). \ours ranks \#1 on 5 of 6 metrics: lowest DINOv2 ($0.1271$, $-31\%$ vs.\ Emu Edit), LPIPS ($0.3299$), and $\Delta E$ ($16.38$; $7.66$ on portraits, $6.9\times$ below vanilla), plus top interval PSNR ($37.84$\,dB, $+8.48$\,dB over Emu Edit). Figure~\ref{fig:sensenova_100turn} further expands our 1,000-turn \sense portrait stress test from Fig.~\ref{fig:teaser} with intermediate Turn-300/500 milestones and native Turn-1,000 face crops.

\subsection{ActiveEdit-1000: 1,000 Consecutive Active Edits}
\label{app:ae1000}

\begin{figure}[!htbp]
\centering
\includegraphics[width=\textwidth]{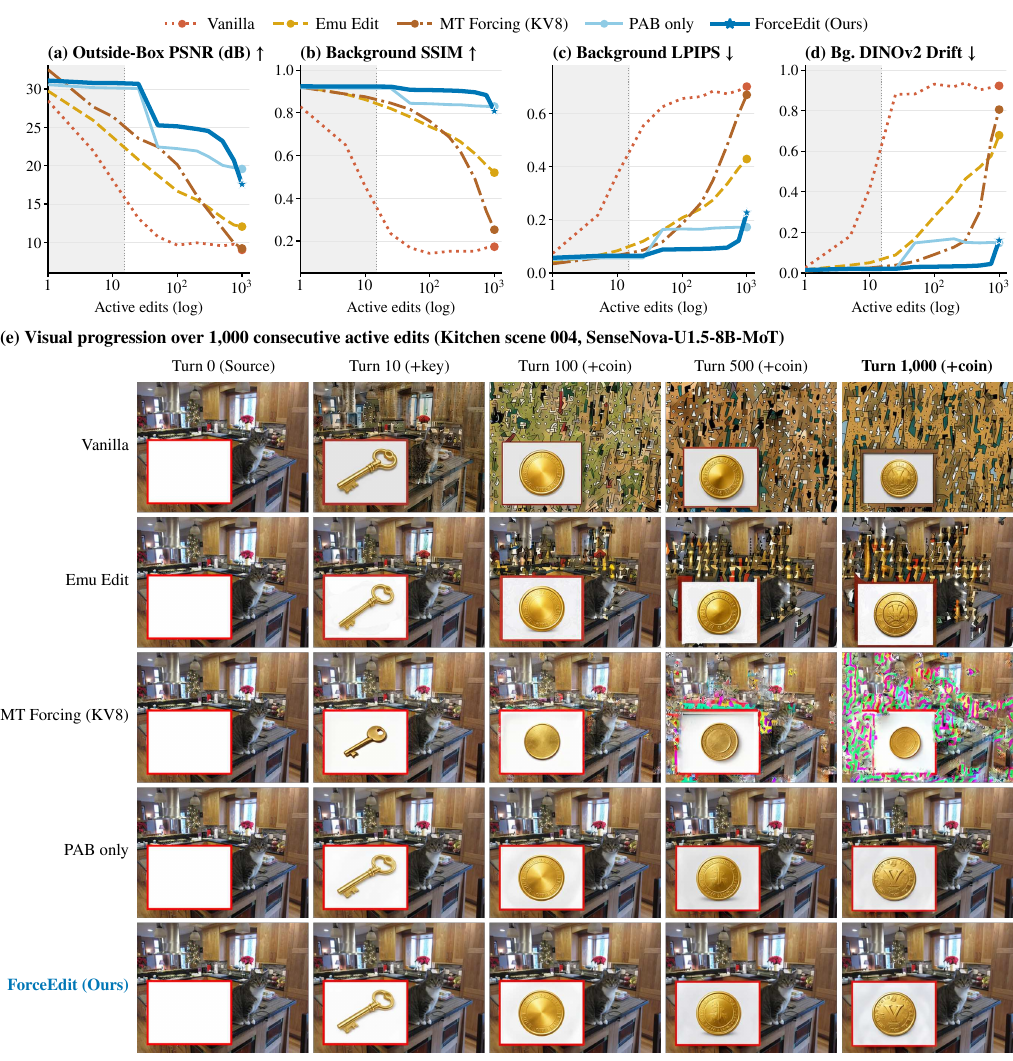}
\caption{\textbf{ActiveEdit-1000 Quantitative Trajectories and 1,000-Edit Visual Progression (\sense).} Top (a--d): 3-scene mean outside-box PSNR, SSIM, LPIPS, and DINOv2 drift across three orders of magnitude ($1 \to 10^3$ active edits, log scale). Bottom (e): Kitchen scene across 1,000 consecutive object insertions; Vanilla shatters by Turn~100, Emu Edit fractures the cabinets by Turn~500, and MT Forcing explodes into neon static, whereas \ours keeps the cat and background textures through Turn~1,000.}
\label{fig:activeedit1000}
\end{figure}

To test ultra-long horizons where \emph{every single turn} executes a real semantic edit rather than a keep instruction, we build \textbf{ActiveEdit-1000} on \sense (enabling a direct same-backbone comparison against official 8-frame KV MT Forcing) across three Add \& Preserve scenes (teacup, kitchen cat, and cartoon gnome), cycling 50 distinct object-replacement instructions across 20 cycles for 1,000 consecutive pixel-re-encoded turns per method (Table~\ref{tab:activeedit1000}, Fig.~\ref{fig:activeedit1000}; ablations of guarded Blended-Flow PAB across all four core backbones are summarized in Table~\ref{tab:pab_upgrades_app}):
\begin{itemize}[leftmargin=1.2em,topsep=2pt,itemsep=1.5pt,parsep=0pt]
\item \textbf{Open-loop and pixel-copying collapse.} Vanilla editing disintegrates into abstract cubist shards well before Turn~100, while Emu Edit steadily erodes outside-box structure across hundreds of active edits.
\item \textbf{KV-cache saturation.} Eight-frame FIFO KV anchoring (MT Forcing) briefly helps early turns at higher latency, yet saturates past its cache window and collapses into neon static by Turns~500--1,000.
\item \textbf{Constant-cost active-edit stability.} \ours sustains full inside-box edit accuracy through Turns~996--1,000 (zero edit suppression) and preserves crisp photographic backgrounds through Turn~1,000 at strictly constant latency and VRAM, with only slight late margin expansion past Turn~500 on the high-contrast cartoon scene.
\end{itemize}

\begin{table}[!htbp]
\centering
\caption{\textbf{Progressive anchoring scales to 1,000 consecutive active edits at flat cost without suppressing semantics.} Editing every turn removes keep-turn buffers: pixel copying (Emu Edit) steadily erodes backgrounds, while 8-frame KV memory (MT Forcing) collapses past Turn~100 once saturated at $2.4\times$ latency. Progressive anchoring holds $100\%$ edit adherence through Turn~1,000; DSF+PAB cuts mid-horizon drift (Turns~100--500) and leads photorealism ($4.13$ DRS), while PAB alone stays tighter at Turn~1,000 under late mask widening (\sense, 3-scene mean; \textbf{bold}: best, \underline{underline}: 2nd; $^*$mosaic artifacts inflate Vanilla's DRS).}
\label{tab:activeedit1000}
\setlength{\tabcolsep}{3.0pt}
\footnotesize
\begin{adjustbox}{max width=\textwidth}
\begin{tabular}{@{}lcccccccccccccc@{}}
\toprule
& \multicolumn{3}{c}{\textbf{Turn 100 (Outside Box)}} & \multicolumn{3}{c}{\textbf{Turn 500 (Outside Box)}} & \multicolumn{5}{c}{\textbf{Turn 1,000 (Outside Box / Edit)}} & \multicolumn{2}{c}{\textbf{Cost}} \\
\cmidrule(lr){2-4}\cmidrule(lr){5-7}\cmidrule(lr){8-12}\cmidrule(lr){13-14}
\textbf{Method} & PSNR$\uparrow$ & SSIM$\uparrow$ & DINO$\downarrow$ & PSNR$\uparrow$ & SSIM$\uparrow$ & DINO$\downarrow$ & PSNR$\uparrow$ & SSIM$\uparrow$ & LPIPS$\downarrow$ & DINO$\downarrow$ & Edit / DRS$\uparrow$ & ms/t & VRAM \\
\midrule
Vanilla & 9.63 & 0.142 & 0.9309 & 9.54 & 0.152 & 0.9020 & 9.02 & 0.173 & 0.702 & 0.9226 & 100\% / 4.14$^*$ & 564 & 33.4\,GiB \\
Emu Edit~\citep{sheynin2024emu} & 16.67 & 0.736 & 0.2791 & 13.20 & 0.609 & 0.5215 & 12.05 & 0.520 & 0.430 & 0.6790 & 100\% / 3.64 & 573 & 33.4\,GiB \\
MT Forcing~\citep{chen2026mtforcing} (KV8) & 20.13 & 0.762 & \underline{0.0912} & 11.81 & 0.492 & 0.3030 & 9.20 & 0.253 & 0.671 & 0.8053 & 100\% / 1.92 & 1,328 & 34.3\,GiB \\
PAB only (training-free) & \underline{22.23} & \underline{0.843} & 0.1584 & \underline{20.04} & \underline{0.833} & \underline{0.1483} & \textbf{19.57} & \textbf{0.830} & \textbf{0.172} & \textbf{0.1480} & 100\% / \underline{4.08} & 760 & 33.5\,GiB \\
\rowcolor{klein9hi}
\textbf{\ours (Full)} & \textbf{25.13} & \textbf{0.907} & \textbf{0.0311} & \textbf{23.21} & \textbf{0.897} & \textbf{0.0367} & \underline{17.57} & \underline{0.809} & \underline{0.227} & \underline{0.1607} & \textbf{100\% / 4.13} & 1,065 & 33.7\,GiB \\
\bottomrule
\end{tabular}
\end{adjustbox}
\end{table}

\begin{table}[!htbp]
\centering
\caption{\textbf{Trajectory-level Blended-Flow anchoring and guarded masking curb re-synthesis jitter across all four core backbones.} Endpoint-only blending (Base PAB) still permits drift along each denoising path before snapping back at $t{=}0$, leaving step jitter and long-horizon leakage that hit VAE-free \sense hardest. Guiding intermediate rectified-flow states ($\beta{=}0.5$) with guarded mask updates closes this gap across architectures, lifting LME PSNR by $+3.92$ to $+10.26$\,dB, cutting Add \& Preserve LPIPS nearly in half, and reducing 1,000-turn \sense DINOv2 drift by $2.4\times$ ($0.331 \to 0.138$; \textbf{bold}: best per backbone).}
\label{tab:pab_upgrades_app}
\setlength{\tabcolsep}{4.0pt}
\footnotesize
\begin{adjustbox}{max width=\textwidth}
\begin{tabular}{@{}llcccccc@{}}
\toprule
\textbf{Backbone} & \textbf{PAB Variant} & \textbf{LME PSNR}$\uparrow$ & \textbf{LME T15 DINO}$\downarrow$ & \textbf{MSE DINO}$\downarrow$ & \textbf{AP PSNR@10}$\uparrow$ & \textbf{AP LPIPS@10}$\downarrow$ & \textbf{T1000 DINO}$\downarrow$ \\
\midrule
\klein & Base PAB & 36.48 & \textbf{0.2749} & 0.4340 & 27.88 & 0.033 & -- \\
\rowcolor{klein4hi}
\klein & \textbf{+ Guarded Blended-Flow ($\beta{=}0.5$)} & \textbf{41.31} & 0.2805 & \textbf{0.4327} & \textbf{31.30} & \textbf{0.017} & -- \\
\midrule
\kleinnine & Base PAB & 35.79 & 0.3316 & 0.4773 & 28.83 & 0.029 & -- \\
\rowcolor{klein9hi}
\kleinnine & \textbf{+ Guarded Blended-Flow ($\beta{=}0.5$)} & \textbf{41.76} & \textbf{0.3143} & \textbf{0.4623} & \textbf{32.04} & \textbf{0.016} & -- \\
\midrule
\qwen & Base PAB & 28.95 & 0.3762 & \textbf{0.4431} & -- & -- & -- \\
\rowcolor{qwenhi}
\qwen & \textbf{+ Guarded Blended-Flow ($\beta{=}0.5$)} & \textbf{32.87} & \textbf{0.3711} & 0.4598 & -- & -- & -- \\
\midrule
\sense & Base PAB & 33.56 & 0.3213 & 0.4486 & 23.54 & 0.158 & 0.331 \\
\rowcolor{sensehi}
\sense & \textbf{+ Guarded Blended-Flow ($\beta{=}0.5$)} & \textbf{43.82} & \textbf{0.3206} & \textbf{0.4145} & \textbf{29.15} & \textbf{0.087} & \textbf{0.138} \\
\bottomrule
\end{tabular}
\end{adjustbox}
\end{table}

\begin{table}[!htbp]
\centering
\caption{\textbf{30-Turn Stress Test on \klein.} 6 chains (4 LME, 2 portrait), pixel re-encoding (\textbf{bold}: best, \underline{underline}: second).}
\label{tab:stress30}
\setlength{\tabcolsep}{6pt}
\footnotesize
\resizebox{\textwidth}{!}{%
\begin{tabular}{@{}lcccccc@{}}
\toprule
\textbf{Method} & T30 DINO$\downarrow$ & T30 LPIPS$\downarrow$ & T30 $\Delta E$$\downarrow$ & T30 $|\Delta L^*|$$\downarrow$ & Keep-Turn PSNR$\uparrow$ & Portrait-2 T30 $\Delta E$$\downarrow$ \\
\midrule
Vanilla \klein & 0.6227 & 0.7124 & 50.81 & 15.97 & 19.68 & 52.91 \\
FreqEdit~\citep{liao2026freqedit} & 0.6547 & 0.7104 & 49.21 & 16.08 & 20.07 & 57.54 \\
VAE-LFA~\citep{wang2026vaelfa} & 0.5416 & 0.6312 & \underline{24.16} & \textbf{2.28} & 25.03 & \underline{21.58} \\
Emu Edit~\citep{sheynin2024emu} & \underline{0.1854} & \underline{0.4780} & 26.04 & 10.22 & \underline{29.36} & 23.94 \\
\rowcolor{klein4hi}
\textbf{\ours (Ours)} & \textbf{0.1271} & \textbf{0.3299} & \textbf{16.38} & \underline{4.56} & \textbf{37.84} & \textbf{7.66} \\
\bottomrule
\end{tabular}%
}
\end{table}

\subsection{Inter-Turn Codec Robustness}
\label{app:d2}

Production APIs often serialize intermediate turns as lossy JPEG rather than latent tensors or PNG. Across six 12-turn portrait chains (Table~\ref{tab:codec}; visual comparison in Fig.~\ref{fig:sensitivity_grid}c), \ours under repeated JPEG-90 re-encoding maintains $38.39$\,dB keep-turn PSNR, $0.0088$ LPIPS, and $5.98$ Turn-12 $\Delta E$, outperforming even latent-only vanilla \klein by $+9.50$\,dB PSNR and $2.7\times$ lower color drift.

\begin{table}[!htbp]
\centering
\caption{\textbf{Codec Robustness on \klein.} Six 12-turn portrait chains under PNG or JPEG-90 (\textbf{bold}: best).}
\label{tab:codec}
\setlength{\tabcolsep}{6pt}
\footnotesize
\begin{tabular}{@{}llccccc@{}}
\toprule
\textbf{Method} & \textbf{Inter-Turn Serialization} & Keep PSNR$\uparrow$ & Keep LPIPS$\downarrow$ & T12 $\Delta E$$\downarrow$ & T12 DINO$\downarrow$ & T12 $|\Delta L^*|$$\downarrow$ \\
\midrule
Vanilla \klein & Latent Pass ($\mathcal{R}{=}\mathrm{id}$) & 28.89 & 0.0421 & 16.36 & 0.1200 & 5.97 \\
Vanilla \klein & PNG (lossless RGB) & 26.14 & 0.0707 & 20.47 & 0.1532 & 8.50 \\
Vanilla \klein & JPEG-90 (lossy RGB) & 26.67 & 0.0626 & 18.44 & 0.1351 & 8.33 \\
\midrule
\rowcolor{klein4hi}
\textbf{\ours (Ours)} & Latent Pass ($\mathcal{R}{=}\mathrm{id}$) & \textbf{40.13} & \textbf{0.0030} & \textbf{5.68} & 0.0498 & \textbf{2.71} \\
\rowcolor{klein4hi}
\textbf{\ours (Ours)} & PNG (lossless RGB) & 40.00 & 0.0033 & 5.84 & \textbf{0.0488} & 2.86 \\
\rowcolor{klein4hi}
\textbf{\ours (Ours)} & JPEG-90 (lossy RGB) & 38.39 & 0.0088 & 5.98 & 0.0503 & 2.85 \\
\bottomrule
\end{tabular}
\end{table}

\subsection{Sequential Rollouts vs.\ Single-Pass Combined Prompts}
\label{app:d3}

Table~\ref{tab:combined} compares 15-turn sequential execution against a single-pass reference combining all 5 prompts on 10 LME scenes. DSF LoRA improves single-pass LPIPS ($0.4570 \to 0.4410$) and $\Delta E$ ($25.26 \to 24.17$) at matched VLM Editing ($4.20$), while 15-turn \ours closes most of the single-turn gap ($\Delta E\,37.65 \to 27.34$ vs.\ $25.26$; VLM Quality/Editing $4.00$/$4.20$).

\begin{table}[!htbp]
\centering
\caption{\textbf{Sequential vs.\ Combined Prompt on \klein.} Ten LME scenes; VLM 1--5 (\textbf{bold}: best sequential).}
\label{tab:combined}
\setlength{\tabcolsep}{5.5pt}
\footnotesize
\begin{adjustbox}{max width=\textwidth}
\begin{tabular}{@{}lccccccc@{}}
\toprule
\textbf{Execution Mode} & Final DINO$\downarrow$ & Final LPIPS$\downarrow$ & Final $\Delta E$$\downarrow$ & Final $|\Delta L^*|$$\downarrow$ & VLM Qual.$\uparrow$ & VLM Pres.$\uparrow$ & VLM Edit$\uparrow$ \\
\midrule
Combined Prompt (Vanilla, 1 turn) & 0.1744 & 0.4570 & 25.26 & 4.98 & 4.20 & 2.50 & 4.20 \\
Combined Prompt (DSF LoRA, 1 turn) & 0.1715 & 0.4410 & 24.17 & 5.47 & 4.10 & 2.40 & 4.20 \\
\midrule
15-Turn Sequential (Vanilla, 15 turns) & 0.4357 & 0.6061 & 37.65 & 10.39 & -- & -- & -- \\
\rowcolor{klein4hi}
\textbf{15-Turn Sequential (\ours, 15 turns)} & \textbf{0.3064} & \textbf{0.4929} & \textbf{27.34} & \textbf{5.74} & 4.00 & 2.20 & 4.20 \\
\bottomrule
\end{tabular}
\end{adjustbox}
\end{table}

\subsection{Single-Turn Capability Retention}
\label{app:d4}

Across $n{=}60$ diverse Turn-1 edits (30 LME + 30 MSE-Bench; Table~\ref{tab:single_turn}), DSF LoRA stays close to vanilla ($30.24$\,dB PSNR, $0.0225$ LPIPS), lowers unnecessary source shift ($\Delta E\,17.61 \to 16.35$), and matches vanilla on blind VLM Quality ($4.60$ vs.\ $4.58$) and Editing ($5.00$ vs.\ $5.00$), confirming zero single-turn regression.

\begin{table}[!htbp]
\centering
\caption{\textbf{Single-Turn Retention on \klein.} 60 Turn-1 edits (30 LME + 30 MSE; mean $\pm$ SE; no regression).}
\label{tab:single_turn}
\setlength{\tabcolsep}{4.5pt}
\footnotesize
\begin{adjustbox}{max width=\textwidth}
\begin{tabular}{@{}lccccccccc@{}}
\toprule
& \multicolumn{4}{c}{\textbf{Distance vs.\ Source $\mathbf{I}_0$}} & \multicolumn{2}{c}{\textbf{vs.\ Vanilla Output}} & \multicolumn{3}{c}{\textbf{Blind Qwen3-VL-8B ($n{=}60$)}} \\
\cmidrule(lr){2-5}\cmidrule(lr){6-7}\cmidrule(lr){8-10}
\textbf{Model (\klein, 4 steps)} & PSNR$\uparrow$ & LPIPS$\downarrow$ & $\Delta E$$\downarrow$ & DINO$\downarrow$ & PSNR$\uparrow$ & LPIPS$\downarrow$ & Qual.$\uparrow$ & Pres.$\uparrow$ & Edit$\uparrow$ \\
\midrule
Vanilla \klein & 16.65 & 0.2199 & 17.61 & 0.0984 & $\infty$ & 0.0000 & $4.58{\pm}0.09$ & $\mathbf{4.42{\pm}0.10}$ & $\mathbf{5.00{\pm}0.00}$ \\
\rowcolor{klein4hi}
\textbf{\ours DSF LoRA (scale $0.75$)} & \textbf{17.27} & \textbf{0.2040} & \textbf{16.35} & \textbf{0.0940} & 30.24 & 0.0225 & $\mathbf{4.60{\pm}0.09}$ & $4.40{\pm}0.10$ & $\mathbf{5.00{\pm}0.00}$ \\
\bottomrule
\end{tabular}
\end{adjustbox}
\end{table}

\FloatBarrier
\section{Additional Qualitative Results}
\label{app:gallery}

\subsection{Cross-Backbone Multi-Turn Comparisons}
\label{app:f1}

\begin{figure}[!htbp]
\centering
\includegraphics[width=\textwidth]{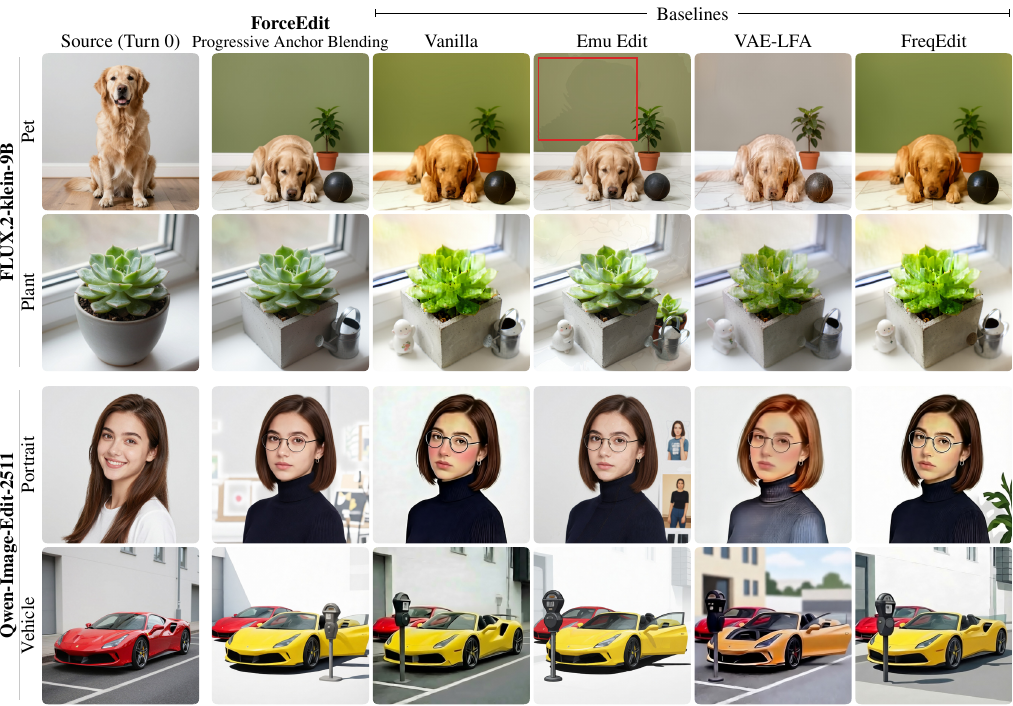}
\caption{\textbf{PAB on \kleinnine and \qwen.} Preserves color balance and clean backgrounds without Emu Edit's boundary seams or VAE-LFA's color washout.}
\label{fig:cross_backbone}
\end{figure}

Figure~\ref{fig:cross_backbone} shows that PAB transfers directly to \kleinnine and \qwen without Emu Edit's boundary ghosts or VAE-LFA's color washout.

\subsection{Night-Portrait and Sequential Unlayering Chains}
\label{app:f2}

\begin{figure}[!htbp]
\centering
\includegraphics[width=\textwidth]{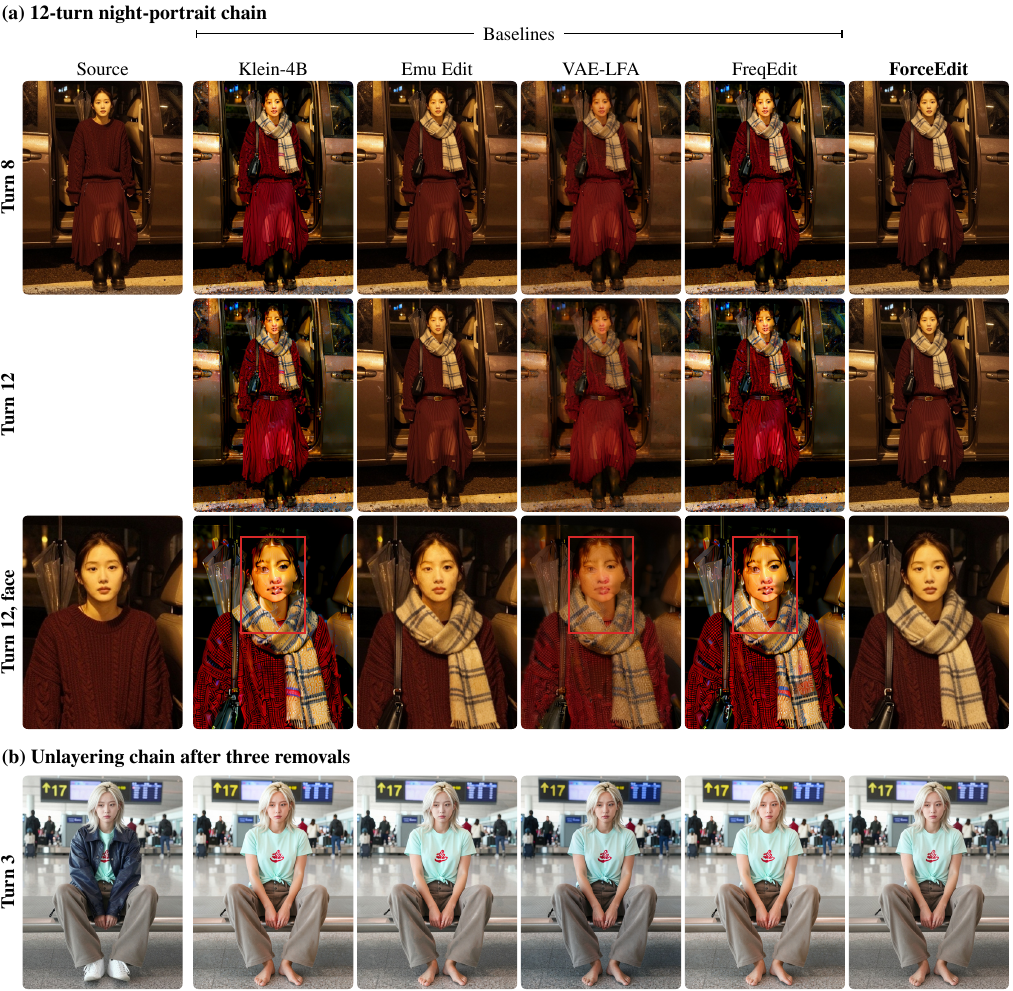}
\caption{\textbf{Portrait Chains on \klein.} Top: 12-turn night portrait (``Add a scarf'', ``Add a belt'', three keep turns each) at turns~8 and~12 with face crops. Bottom: unlayering after three removals (red boxes: facial artifacts).}
\label{fig:app_portraits}
\end{figure}

Figure~\ref{fig:app_portraits} shows 12-turn night-portrait and sequential garment-unlayering comparisons on \klein, where full \ours avoids the facial over-saturation and blur seen across baselines.

\subsection{Add \& Preserve Multi-Turn Comparisons}
\label{app:f3}

\begin{figure}[!htbp]
\centering
\includegraphics[width=\textwidth]{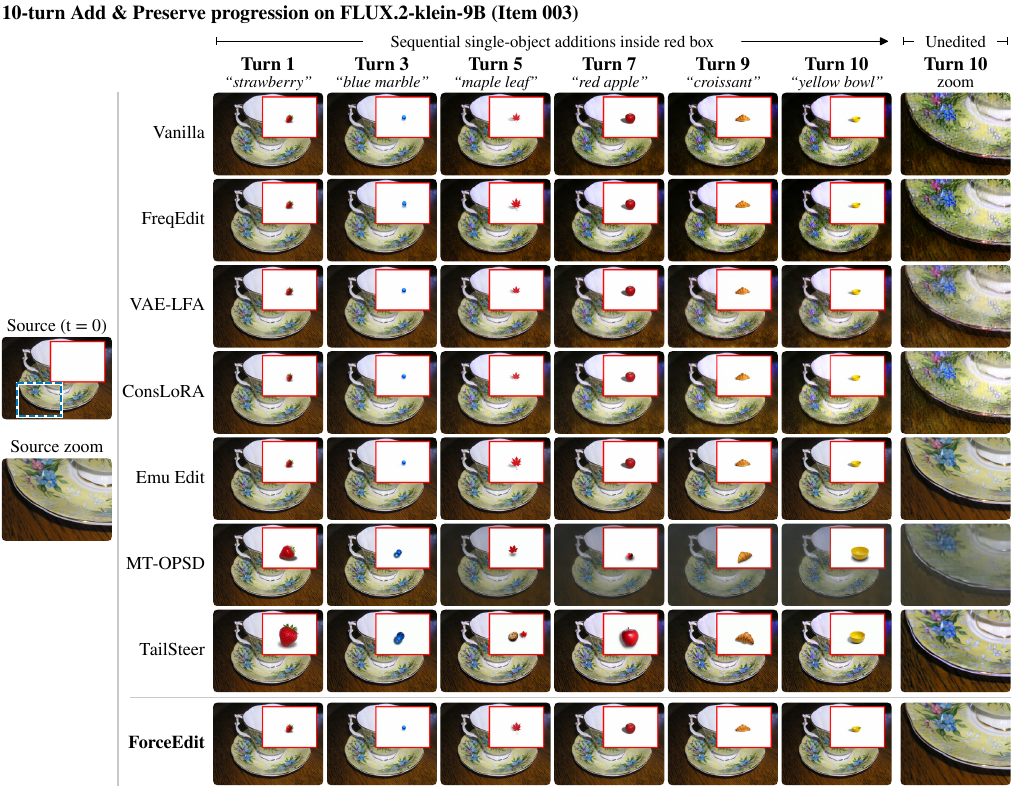}
\caption{\textbf{Ten-Turn Add \& Preserve Progression on \kleinnine (Item~003).} Six turns ($t \in \{1, 3, 5, 7, 9, 10\}$) and a turn-10 unedited floral-saucer crop (dashed box on Source) across all eight methods. \ours executes each single-object addition cleanly inside the red box while preserving the porcelain and wood grain without drift.}
\label{fig:app_add_preserve_turns}
\end{figure}

\begin{figure}[!htbp]
\centering
\includegraphics[width=\textwidth]{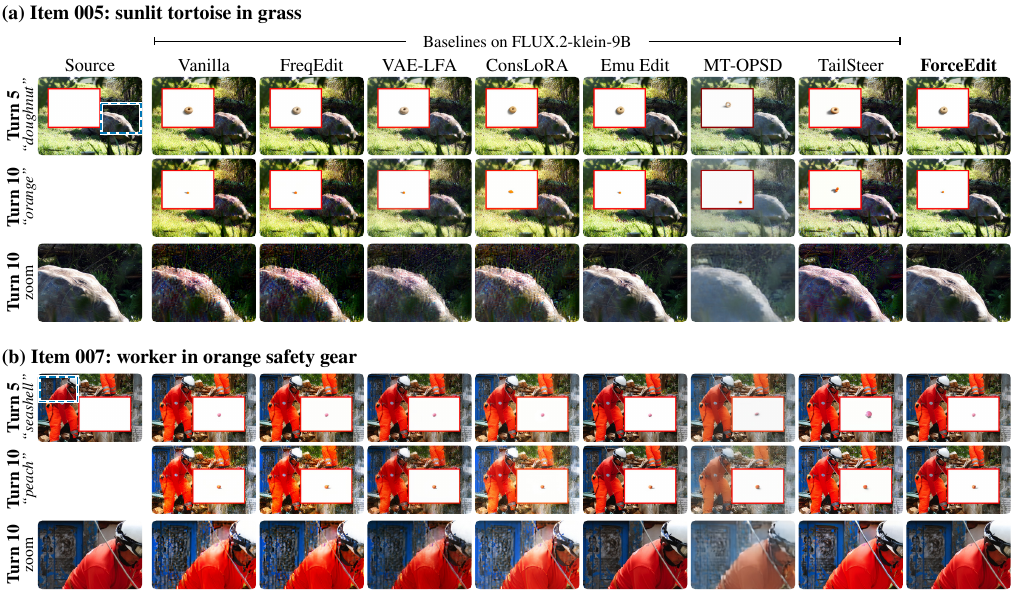}
\caption{\textbf{Additional Add \& Preserve Scenes on \kleinnine.} Turns~5 and~10 with turn-10 unedited crops (dashed boxes on Source) across all eight methods on (a)~sunlit tortoise in grass (Item~005) and (b)~worker in orange safety gear (Item~007). \ours preserves natural texture and color balance without chromatic speckles, blowout, or haze.}
\label{fig:app_add_preserve_scenes}
\end{figure}

Figures~\ref{fig:app_add_preserve_turns} and~\ref{fig:app_add_preserve_scenes} compare all eight methods qualitatively on the 10-turn Add \& Preserve benchmark (\kleinnine):
\begin{itemize}[leftmargin=1.2em,topsep=2pt,itemsep=1.5pt,parsep=0pt]
\item \textbf{Ten-turn progression (Fig.~\ref{fig:app_add_preserve_turns}).} On the floral-saucer scene, Vanilla, FreqEdit, VAE-LFA, and ConsLoRA accumulate mottled mosaic noise and purple highlight clipping, MT-OPSD washes into heavy grey haze after Turn~7, and TailSteer introduces faint chromatic speckles and object leakage, whereas \ours preserves porcelain and wood grain intact across all ten turns.
\item \textbf{Sunlit and high-saturation scenes (Fig.~\ref{fig:app_add_preserve_scenes}).} On sunlit wildlife and high-saturation outdoor scenes at Turns~5 and~10, \ours avoids the magenta-green shell artifacts and fluorescent color blowout seen across baselines.
\end{itemize}

\section{Extended Open-Weight Backbone Generalization}
\label{app:community}

To validate architecture-agnostic generalization beyond the four core backbones in the main text (\klein, \kleinnine, \qwen, and \sense), we extend our benchmark to seven additional open-weight editors across \textbf{four architecture families} (11 backbones total): Latent DiT/MMDiT, Dual-Encoder VLM+DiT, VAE-Free Unified MoT, and Hybrid AR+DiT. Each backbone is evaluated across seven methods (Vanilla, training-free baselines Emu Edit~\citep{sheynin2024emu}, VAE-LFA~\citep{wang2026vaelfa}, and FreqEdit~\citep{liao2026freqedit}, ablations DSF only and PAB only, and full \ours) under shared per-turn seeds and pixel-space re-encoding.

\subsection{Cross-Architecture Adaptation Principles}
\label{app:comm_adapt}

While the core DSF + Blended-Flow PAB decoupling transfers unchanged, deploying \ours across heterogeneous model families highlights four practical principles (summarized in Table~\ref{tab:app_community_adapt}):

\begin{itemize}[leftmargin=1.2em,itemsep=2pt,topsep=2pt]
\item \textbf{Schedule-aware probing and dual-encoder anchor sync.} Shifted noise schedules remain noisy at fixed late step indices; probing only once the noise level drops into the clean regime avoids false-positive edit masks, while maintaining a synchronized RGB anchor prevents decode blur from corrupting the vision-language stream of dual-encoder editors.
\item \textbf{Joint stream debiasing for double-stream DiTs.} In 3D-RoPE double-stream editors paired with a 3D VAE (JoyAI-Image-Edit), adapting both image and text attention projections jointly alongside synchronized VLM anchor conditioning prevents rapid vector-cartoon collapse.
\item \textbf{Discrete prior anchoring for hybrid AR+DiT.} Autoregressive visual-token generators (GLM-Image) suffer from iterative quantization collapse when unanchored; anchoring unedited discrete prior tokens to the progressive anchor alongside flow-level PAB and perturbation-aware DSF eliminates codebook artifacts.
\item \textbf{Native inference alignment.} Following each editor's native precision, noise layout, timestep parameterization, and state space (e.g., direct pixel-space anchoring for VAE-free editors) preserves generation fidelity at negligible extra latency.
\end{itemize}

\begin{table*}[!htbp]
\centering
\caption{\textbf{Architecture-Specific Adaptations and Native Multi-Turn Failure Modes Across Seven Extended Open-Weight Editors.} Together with the four core backbones in the main text, \ours spans 11 editors across four distinct architecture families.}
\label{tab:app_community_adapt}
\begin{adjustbox}{max width=\textwidth}
\begin{tabular}{@{}lllll@{}}
\toprule
\textbf{Backbone} & \textbf{Family (Params / Steps)} & \textbf{DSF LoRA Targets (Size)} & \textbf{Key Adaptation} & \textbf{Native Vanilla Failure Mode} \\
\midrule
Fibo-2.0-edit-turbo & Latent DiT (4 steps) & Attention projections (49.9\,MB) & Direct normalized-latent PAB & Neon magenta/blue silhouette blowout \\
flux-3-image-klein & Latent MMDiT (5.6B / 16 steps) & Attention projections (32.3\,MB) & Native dual-timestep schedule + clean probe & High-frequency color static cloud \\
FLUX.1-Kontext-dev & Latent MMDiT (12B / 16 steps) & Attention projections (49.9\,MB) & Guidance-embedded Blended-Flow PAB & Stark high-contrast ink burnout \\
\midrule
Qwen-Image-2.1-Turbo & Dual-Enc DiT (7B / 8 steps) & Attention projections (32.0\,MB) & Native precision \& noise layout; schedule-aware probe & Coral color shift; purple stylization \\
JoyAI-Image-Edit & Dual-Enc 3D-RoPE (40L / 16 st) & Double-stream attn + output (60.2\,MB) & Stratified flow matching + synchronized VLM anchor & Vector-cartoon collapse; black void \\
\midrule
SenseNova-U1.6-8B-MoT & VAE-Free Unified MoT (8B / 8 steps) & MoT gen.\ attention + MLP (194.3\,MB) & Direct pixel-space PAB; reversible LoRA merge & Yellow-black cubist maze collapse \\
\midrule
GLM-Image & Hybrid 9B AR + 7B DiT (16 steps) & DiT self-attn + prior/out proj.\ (30.7\,MB) & Discrete AR-token anchoring + KV-cache/flow PAB & Discrete VQ-codebook checkerboard \\
\bottomrule
\end{tabular}
\end{adjustbox}
\end{table*}

\subsection{Benchmark Protocol and Quantitative Takeaways}
\label{app:comm_quant}

Table~\ref{tab:app_community_lme} reports zero-shot LME-Local-15 and exclusive-GPU efficiency across the seven extended editors, while Tables~\ref{tab:app_all11_stress200} and~\ref{tab:app_all11_stress200_nonlatent} cover the unified 200-turn stress test across all 11 backbones. Three findings stand out:

\begin{itemize}[leftmargin=1.2em,itemsep=2pt,topsep=2pt]
\item \textbf{Perceptual and VLM metrics complement pixel-aligned PSNR.} Over 200 pixel-re-encoded turns, benign sub-pixel framing shifts or harmless texture resampling heavily penalize pixel-wise PSNR even on visually indistinguishable frames, whereas mild blur inflates PSNR. We therefore prioritize perceptual (LPIPS), chromatic (CIELAB), semantic (CLIP-I vs.\ Turn~5, DINOv2 vs.\ Turn~0), and local Qwen3-VL judge scores (Quality, Preservation, and 5-Edit Adherence averaged across T50--T200; Appendix~\ref{app:metrics}) alongside PSNR.
\item \textbf{Training-free filters cannot arrest 200-turn drift.} Across every backbone family, latent and wavelet filtering (VAE-LFA and FreqEdit) leave directional operator bias intact and collapse alongside Vanilla, while pixel-copying (Emu Edit) slows early decay yet still degrades into over-saturated, washed-out, or stylized portraits over long horizons.
\item \textbf{Architecture-agnostic gains at near-vanilla speed.} Combining DSF with Blended-Flow PAB outperforms every baseline and ablation across all four families at near-vanilla single-GPU latency and constant memory.
\end{itemize}

\begin{table*}[!t]
\centering
\caption{\textbf{Zero-Shot LME-Local-15 (15 Turns, 10 Categories) and Single-GPU Efficiency Across Seven Extended Backbones.} Methods are grouped per backbone (\textbf{bold}: best per backbone); GLM-Image runs at its native $1024{\times}1024$ resolution.}
\label{tab:app_community_lme}
\renewcommand{\arraystretch}{0.77}
\begin{adjustbox}{max width=\textwidth}
\begin{tabular}{@{}llcccccrrr@{}}
\toprule
& & \multicolumn{5}{c}{\textbf{LME-Local-15 (Zero-Shot, 15 Turns)}} & \multicolumn{3}{c}{\textbf{Exclusive-GPU Efficiency}} \\
\cmidrule(lr){3-7}\cmidrule(lr){8-10}
\textbf{Backbone} & \textbf{Method} & LPIPS$\downarrow$ & $\Delta E\downarrow$ & $|\Delta L^*|\downarrow$ & T15 DINO$\downarrow$ & PSNR$\uparrow$ & ms/turn & Rel. & VRAM \\
\midrule
\multirow{7}{*}{\shortstack[l]{\textbf{Fibo-2.0-edit-turbo}\\{\scriptsize Latent DiT (4 st, 49.9\,MB)}}}
 & Vanilla & 0.0332 & 4.13 & 0.68 & 0.2571 & 28.83 & 1138.8 & 1.00$\times$ & 24.2\,G \\
 & Emu Edit & 0.0167 & 1.24 & 0.30 & 0.2669 & 32.70 & 987.2 & 0.87$\times$ & 24.7\,G \\
 & VAE-LFA & 0.0401 & 4.64 & 0.96 & \textbf{0.2439} & 30.11 & 985.0 & 0.86$\times$ & 24.7\,G \\
 & FreqEdit & 0.0305 & 3.92 & 0.70 & 0.2543 & 29.40 & 984.8 & 0.86$\times$ & 24.7\,G \\
 & DSF only & 0.0109 & 2.39 & 0.76 & 0.2820 & 34.37 & 1162.8 & 1.02$\times$ & 24.2\,G \\
 & PAB only & 0.0068 & 1.55 & 0.23 & 0.2929 & 38.28 & 1286.9 & 1.13$\times$ & 24.4\,G \\
 & \cellcolor{klein4hi}\textbf{\ours (Ours)} & \cellcolor{klein4hi}\textbf{0.0020} & \cellcolor{klein4hi}\textbf{0.98} & \cellcolor{klein4hi}\textbf{0.14} & \cellcolor{klein4hi}0.2770 & \cellcolor{klein4hi}\textbf{43.49} & \cellcolor{klein4hi}1298.8 & \cellcolor{klein4hi}1.14$\times$ & \cellcolor{klein4hi}24.5\,G \\
\midrule
\multirow{7}{*}{\shortstack[l]{\textbf{flux-3-image-klein}\\{\scriptsize Latent MMDiT (16 st, 32.3\,MB)}}}
 & Vanilla & 0.0496 & 4.70 & 1.27 & 0.5196 & 26.94 & 1951.4 & 1.00$\times$ & 19.9\,G \\
 & Emu Edit & 0.0337 & 1.78 & 0.48 & 0.2960 & 30.22 & 1982.3 & 1.02$\times$ & 20.5\,G \\
 & VAE-LFA & 0.0489 & 4.63 & 0.83 & 0.4259 & 29.33 & 1961.9 & 1.01$\times$ & 20.5\,G \\
 & FreqEdit & 0.0511 & 4.55 & 1.31 & 0.5347 & 27.50 & 1963.2 & 1.01$\times$ & 20.5\,G \\
 & DSF only & 0.0341 & 4.48 & 2.12 & 0.4617 & 28.63 & 2075.4 & 1.06$\times$ & 19.9\,G \\
 & PAB only & 0.0131 & 2.03 & \textbf{0.28} & 0.2492 & 36.25 & 2241.5 & 1.15$\times$ & 19.9\,G \\
 & \cellcolor{klein4hi}\textbf{\ours (Ours)} & \cellcolor{klein4hi}\textbf{0.0055} & \cellcolor{klein4hi}\textbf{1.38} & \cellcolor{klein4hi}\textbf{0.28} & \cellcolor{klein4hi}\textbf{0.2457} & \cellcolor{klein4hi}\textbf{40.02} & \cellcolor{klein4hi}2352.8 & \cellcolor{klein4hi}1.21$\times$ & \cellcolor{klein4hi}19.9\,G \\
\midrule
\multirow{7}{*}{\shortstack[l]{\textbf{FLUX.1-Kontext-dev}\\{\scriptsize Latent MMDiT 12B (16 st, 49.9\,MB)}}}
 & Vanilla & 0.1834 & 10.47 & 0.87 & 0.4244 & 20.69 & 3837.0 & 1.00$\times$ & 32.0\,G \\
 & Emu Edit & 0.1700 & 8.56 & 0.74 & 0.4483 & 24.48 & 3417.5 & 0.89$\times$ & 32.5\,G \\
 & VAE-LFA & 0.1766 & 9.31 & 1.11 & \textbf{0.3735} & 24.43 & 3398.5 & 0.89$\times$ & 32.5\,G \\
 & FreqEdit & 0.1708 & 8.98 & 0.91 & 0.4588 & 21.61 & 3403.4 & 0.89$\times$ & 32.5\,G \\
 & DSF only & 0.1934 & 10.55 & 0.88 & 0.4187 & 21.25 & 4024.6 & 1.05$\times$ & 32.1\,G \\
 & PAB only & 0.1662 & 8.51 & 0.64 & 0.3912 & 24.10 & 4160.5 & 1.08$\times$ & 32.3\,G \\
 & \cellcolor{klein4hi}\textbf{\ours (Ours)} & \cellcolor{klein4hi}\textbf{0.1570} & \cellcolor{klein4hi}\textbf{7.76} & \cellcolor{klein4hi}\textbf{0.58} & \cellcolor{klein4hi}0.3988 & \cellcolor{klein4hi}\textbf{26.91} & \cellcolor{klein4hi}4166.6 & \cellcolor{klein4hi}1.09$\times$ & \cellcolor{klein4hi}32.4\,G \\
\midrule
\multirow{7}{*}{\shortstack[l]{\textbf{Qwen-Image-2.1-Turbo}\\{\scriptsize Dual-Enc DiT 7B (8 st, 32.0\,MB)}}}
 & Vanilla & 0.0988 & 9.61 & 1.59 & 0.4044 & 25.27 & 1800.5 & 1.00$\times$ & 32.2\,G \\
 & Emu Edit & 0.1031 & 6.80 & 1.31 & 0.3341 & 26.07 & 1515.2 & 0.84$\times$ & 32.2\,G \\
 & VAE-LFA & 0.1449 & 10.74 & 1.43 & 0.5246 & 23.90 & 1630.1 & 0.91$\times$ & 32.2\,G \\
 & FreqEdit & 0.0994 & 9.59 & 1.73 & 0.4143 & 25.19 & 1740.5 & 0.97$\times$ & 32.2\,G \\
 & DSF only & 0.0214 & 1.87 & 0.27 & 0.2312 & 36.31 & 1794.4 & 1.00$\times$ & 32.2\,G \\
 & PAB only & 0.1020 & 7.24 & 1.10 & 0.3082 & 26.46 & 1922.1 & 1.07$\times$ & 32.2\,G \\
 & \cellcolor{qwenhi}\textbf{\ours (Ours)} & \cellcolor{qwenhi}\textbf{0.0186} & \cellcolor{qwenhi}\textbf{1.17} & \cellcolor{qwenhi}\textbf{0.17} & \cellcolor{qwenhi}\textbf{0.2008} & \cellcolor{qwenhi}\textbf{39.17} & \cellcolor{qwenhi}1920.4 & \cellcolor{qwenhi}1.07$\times$ & \cellcolor{qwenhi}32.2\,G \\
\midrule
\multirow{7}{*}{\shortstack[l]{\textbf{JoyAI-Image-Edit}\\{\scriptsize Dual-Enc 3D-RoPE (16 st, 60.2\,MB)}}}
 & Vanilla & 0.0446 & 5.21 & 1.94 & 0.5141 & 26.04 & 8209.6 & 1.00$\times$ & 48.4\,G \\
 & Emu Edit & 0.0493 & 2.75 & 1.23 & 0.4095 & 27.49 & 8209.6 & 1.00$\times$ & 48.4\,G \\
 & VAE-LFA & 0.0677 & 6.35 & 1.11 & 0.4638 & 25.06 & 8209.6 & 1.00$\times$ & 48.4\,G \\
 & FreqEdit & 0.0484 & 5.37 & 2.13 & 0.4625 & 26.27 & 8209.6 & 1.00$\times$ & 48.4\,G \\
 & DSF only & 0.0145 & 2.26 & 0.53 & 0.3175 & 34.69 & 8510.0 & 1.04$\times$ & 48.4\,G \\
 & PAB only & 0.0127 & 1.51 & 0.21 & 0.3864 & 33.30 & 8248.5 & 1.00$\times$ & 48.4\,G \\
 & \cellcolor{qwenhi}\textbf{\ours (Ours)} & \cellcolor{qwenhi}\textbf{0.0016} & \cellcolor{qwenhi}\textbf{0.55} & \cellcolor{qwenhi}\textbf{0.02} & \cellcolor{qwenhi}\textbf{0.2869} & \cellcolor{qwenhi}\textbf{46.62} & \cellcolor{qwenhi}8595.2 & \cellcolor{qwenhi}1.05$\times$ & \cellcolor{qwenhi}48.5\,G \\
\midrule
\multirow{7}{*}{\shortstack[l]{\textbf{SenseNova-U1.6-8B-MoT}\\{\scriptsize VAE-Free MoT 8B (8 st, 194.3\,MB)}}}
 & Vanilla & 0.1118 & 8.15 & 1.55 & 0.7411 & 21.92 & 626.1 & 1.00$\times$ & 33.5\,G \\
 & Emu Edit & 0.0570 & 3.42 & 0.71 & 0.5165 & 25.29 & 620.5 & 0.99$\times$ & 33.5\,G \\
 & VAE-LFA$^*$ & 0.1266 & 9.92 & 0.91 & 0.7261 & 20.81 & 606.6 & 0.97$\times$ & 33.5\,G \\
 & FreqEdit & 0.1078 & 7.68 & 1.61 & 0.7434 & 22.49 & 621.5 & 0.99$\times$ & 33.5\,G \\
 & DSF only & 0.0343 & 2.94 & 0.52 & 0.4291 & 31.86 & 620.2 & 0.99$\times$ & 33.5\,G \\
 & PAB only & 0.0215 & 2.19 & 0.25 & \textbf{0.3121} & 31.12 & 684.5 & 1.09$\times$ & 33.5\,G \\
 & \cellcolor{sensehi}\textbf{\ours (Ours)} & \cellcolor{sensehi}\textbf{0.0079} & \cellcolor{sensehi}\textbf{1.10} & \cellcolor{sensehi}\textbf{0.08} & \cellcolor{sensehi}0.3161 & \cellcolor{sensehi}\textbf{39.62} & \cellcolor{sensehi}681.0 & \cellcolor{sensehi}1.09$\times$ & \cellcolor{sensehi}33.5\,G \\
\midrule
\multirow{7}{*}{\shortstack[l]{\textbf{GLM-Image}\\{\scriptsize Hybrid 9B AR+7B DiT (16 st, 30.7\,MB)}}}
 & Vanilla & 0.2045 & 9.35 & 2.41 & 0.3972 & 21.94 & 57935.8 & 1.00$\times$ & 38.1\,G \\
 & Emu Edit & 0.1336 & \textbf{6.32} & 2.41 & 0.2454 & 26.89 & 57935.8 & 1.00$\times$ & 38.1\,G \\
 & VAE-LFA & 0.2441 & 12.12 & \textbf{1.26} & 0.3634 & 21.18 & 57935.8 & 1.00$\times$ & 38.1\,G \\
 & FreqEdit & 0.1713 & 8.63 & 2.48 & 0.3865 & 23.16 & 57935.8 & 1.00$\times$ & 38.1\,G \\
 & DSF only & 0.1964 & 8.79 & 1.82 & 0.3812 & 22.25 & 58489.4 & 1.01$\times$ & 38.1\,G \\
 & PAB only & 0.1221 & 7.46 & 2.70 & 0.2004 & \textbf{36.19} & 58296.4 & 1.01$\times$ & 40.0\,G \\
 & \cellcolor{klein9hi}\textbf{\ours (Ours)} & \cellcolor{klein9hi}\textbf{0.1085} & \cellcolor{klein9hi}7.00 & \cellcolor{klein9hi}2.26 & \cellcolor{klein9hi}\textbf{0.1633} & \cellcolor{klein9hi}34.17 & \cellcolor{klein9hi}55604.8 & \cellcolor{klein9hi}0.96$\times$ & \cellcolor{klein9hi}40.0\,G \\
\bottomrule
\end{tabular}
\end{adjustbox}
\end{table*}

\begin{table*}[!p]
\centering
\caption{\textbf{Unified 200-Turn Stress Test: Latent DiT / MMDiT Family (5 Backbones).} Five cumulative local edits plus 195 keep turns under pixel re-encoding (\textbf{bold}: best per backbone). CLIP-I is measured against Turn~5, DINOv2 against Turn~0, and Qwen3-VL Quality/Preservation/Edit averaged across T50--T200.}
\label{tab:app_all11_stress200}
\renewcommand{\arraystretch}{0.88}
\begin{adjustbox}{max width=\textwidth}
\begin{tabular}{@{}llcccccccc@{}}
\toprule
\textbf{Backbone (Family)} & \textbf{Method} & \textbf{T200 LPIPS$\downarrow$} & \textbf{CLIP-I$\uparrow$} & \textbf{T200 DINO$\downarrow$} & \textbf{VLM Qual$\uparrow$} & \textbf{VLM Pres$\uparrow$} & \textbf{VLM Edit$\uparrow$} & \textbf{T200 $\Delta E\downarrow$} & \textbf{T200 PSNR$\uparrow$} \\
\midrule
\multirow{6}{*}{\klein (Latent)}
 & Vanilla & 0.5124 & 0.4464 & 0.9672 & 1.00 & 1.00 & 1.00 & 51.95 & 8.56 \\
 & Emu Edit & 0.2798 & 0.6621 & 0.4118 & 3.75 & 3.50 & 4.25 & 18.17 & 15.46 \\
 & VAE-LFA & 0.8211 & 0.4352 & 0.9395 & 1.25 & 1.00 & 1.00 & 49.70 & 8.96 \\
 & FreqEdit & 0.5201 & 0.4294 & 0.9812 & 1.00 & 1.00 & 1.00 & 51.22 & 8.48 \\
 & PAB only & \textbf{0.0004} & 0.9957 & 0.2439 & \textbf{5.00} & \textbf{5.00} & \textbf{5.00} & \textbf{0.76} & \textbf{46.08} \\
 & \cellcolor{klein4hi}\textbf{\ours (Ours)} & \cellcolor{klein4hi}0.0008 & \cellcolor{klein4hi}\textbf{0.9958} & \cellcolor{klein4hi}\textbf{0.2202} & \cellcolor{klein4hi}\textbf{5.00} & \cellcolor{klein4hi}\textbf{5.00} & \cellcolor{klein4hi}\textbf{5.00} & \cellcolor{klein4hi}0.79 & \cellcolor{klein4hi}43.07 \\
\midrule
\multirow{6}{*}{\kleinnine (Latent)}
 & Vanilla & 0.4958 & 0.4270 & 0.9042 & 1.25 & 1.00 & 1.00 & 41.81 & 9.57 \\
 & Emu Edit & 0.1283 & 0.8611 & 0.2740 & 4.50 & 4.00 & \textbf{5.00} & 8.21 & 19.74 \\
 & VAE-LFA & 0.5905 & 0.4760 & 0.9651 & 1.25 & 1.00 & 1.00 & 35.92 & 11.31 \\
 & FreqEdit & 0.5102 & 0.4492 & 0.9218 & 1.00 & 1.00 & 1.00 & 40.62 & 9.74 \\
 & PAB only & \textbf{0.0004} & 0.9935 & \textbf{0.2133} & \textbf{5.00} & \textbf{5.00} & \textbf{5.00} & 0.75 & 45.83 \\
 & \cellcolor{klein9hi}\textbf{\ours (Ours)} & \cellcolor{klein9hi}\textbf{0.0004} & \cellcolor{klein9hi}\textbf{0.9985} & \cellcolor{klein9hi}0.2155 & \cellcolor{klein9hi}\textbf{5.00} & \cellcolor{klein9hi}\textbf{5.00} & \cellcolor{klein9hi}\textbf{5.00} & \cellcolor{klein9hi}\textbf{0.67} & \cellcolor{klein9hi}\textbf{48.16} \\
\midrule
\multirow{6}{*}{Fibo-2.0-edit-turbo (Latent)}
 & Vanilla & 0.6870 & 0.4353 & 0.9209 & 1.50 & 1.00 & 1.00 & 121.64 & 4.15 \\
 & Emu Edit & 0.3679 & 0.6141 & 0.4956 & 3.75 & 2.50 & 2.75 & 31.18 & 11.77 \\
 & VAE-LFA & 0.7216 & 0.4411 & 0.9098 & 2.00 & 1.50 & 1.50 & 105.62 & 5.02 \\
 & FreqEdit & 0.7586 & 0.4121 & 0.9575 & 1.75 & 1.50 & 1.50 & 127.15 & 3.90 \\
 & PAB only & 0.0034 & 0.9883 & 0.2561 & \textbf{5.00} & \textbf{5.00} & \textbf{5.00} & 1.06 & 37.99 \\
 & \cellcolor{klein4hi}\textbf{\ours (Ours)} & \cellcolor{klein4hi}\textbf{0.0005} & \cellcolor{klein4hi}\textbf{0.9976} & \cellcolor{klein4hi}\textbf{0.2045} & \cellcolor{klein4hi}\textbf{5.00} & \cellcolor{klein4hi}4.00 & \cellcolor{klein4hi}\textbf{5.00} & \cellcolor{klein4hi}\textbf{0.68} & \cellcolor{klein4hi}\textbf{45.67} \\
\midrule
\multirow{6}{*}{flux-3-image-klein (Latent)}
 & Vanilla & 1.0610 & 0.3948 & 1.0041 & 1.25 & 1.00 & 1.00 & 54.03 & 8.22 \\
 & Emu Edit & 0.4618 & 0.5478 & 0.8157 & 2.00 & 1.50 & 1.50 & 20.95 & 10.67 \\
 & VAE-LFA & 1.0814 & 0.4297 & 1.0105 & 2.50 & 1.50 & 1.50 & 28.01 & 11.23 \\
 & FreqEdit & 0.9982 & 0.3776 & 0.9877 & 1.00 & 1.00 & 1.00 & 49.14 & 8.50 \\
 & PAB only & 0.2301 & 0.7994 & 0.2395 & \textbf{5.00} & 4.25 & \textbf{5.00} & 11.02 & 15.50 \\
 & \cellcolor{klein4hi}\textbf{\ours (Ours)} & \cellcolor{klein4hi}\textbf{0.1082} & \cellcolor{klein4hi}\textbf{0.8962} & \cellcolor{klein4hi}\textbf{0.1782} & \cellcolor{klein4hi}\textbf{5.00} & \cellcolor{klein4hi}\textbf{4.75} & \cellcolor{klein4hi}\textbf{5.00} & \cellcolor{klein4hi}\textbf{6.01} & \cellcolor{klein4hi}\textbf{19.96} \\
\midrule
\multirow{6}{*}{FLUX.1-Kontext-dev (Latent)}
 & Vanilla & 0.6769 & 0.3974 & 0.9986 & 1.25 & 1.25 & 1.25 & 25.96 & 9.33 \\
 & Emu Edit & 0.3513 & 0.8352 & 0.4482 & 3.00 & \textbf{4.00} & 4.00 & 16.41 & 13.00 \\
 & VAE-LFA & 0.8074 & 0.4750 & 0.9800 & 1.00 & 1.00 & 1.00 & 38.75 & 8.54 \\
 & FreqEdit & 0.6456 & 0.3667 & 1.0114 & 1.25 & 1.00 & 1.00 & 26.05 & 9.08 \\
 & PAB only & 0.4413 & 0.7039 & 0.4226 & 3.75 & \textbf{4.00} & 4.75 & 17.02 & 12.16 \\
 & \cellcolor{klein4hi}\textbf{\ours (Ours)} & \cellcolor{klein4hi}\textbf{0.3415} & \cellcolor{klein4hi}\textbf{0.8676} & \cellcolor{klein4hi}\textbf{0.3382} & \cellcolor{klein4hi}\textbf{5.00} & \cellcolor{klein4hi}\textbf{4.00} & \cellcolor{klein4hi}\textbf{5.00} & \cellcolor{klein4hi}\textbf{10.79} & \cellcolor{klein4hi}\textbf{14.62} \\
\bottomrule
\end{tabular}
\end{adjustbox}
\end{table*}

\begin{table*}[!p]
\centering
\caption{\textbf{Unified 200-Turn Stress Test: Dual-Encoder, VAE-Free MoT, and Hybrid AR+DiT Families (6 Backbones).} Same protocol and metrics as Table~\ref{tab:app_all11_stress200} (\texttt{VAE-LFA}$^*$: pixel-space EMA on VAE-free SenseNova; \textbf{bold}: best per backbone).}
\label{tab:app_all11_stress200_nonlatent}
\renewcommand{\arraystretch}{0.88}
\begin{adjustbox}{max width=\textwidth}
\begin{tabular}{@{}llcccccccc@{}}
\toprule
\textbf{Backbone (Family)} & \textbf{Method} & \textbf{T200 LPIPS$\downarrow$} & \textbf{CLIP-I$\uparrow$} & \textbf{T200 DINO$\downarrow$} & \textbf{VLM Qual$\uparrow$} & \textbf{VLM Pres$\uparrow$} & \textbf{VLM Edit$\uparrow$} & \textbf{T200 $\Delta E\downarrow$} & \textbf{T200 PSNR$\uparrow$} \\
\midrule
\multirow{6}{*}{\qwen (Dual-Enc)}
 & Vanilla & 0.5234 & 0.5581 & 0.7124 & 2.25 & 2.25 & 2.75 & 25.54 & 11.05 \\
 & Emu Edit & 0.5483 & 0.5914 & 0.4570 & 4.00 & 3.25 & 4.50 & 15.45 & 13.86 \\
 & VAE-LFA & 0.6081 & 0.6134 & 0.6758 & 3.00 & 2.25 & 3.00 & 23.45 & 12.30 \\
 & FreqEdit & 0.6099 & 0.5699 & 0.7679 & 2.50 & 2.00 & 2.50 & 21.36 & 11.48 \\
 & PAB only & \textbf{0.2633} & 0.6926 & 0.4142 & \textbf{4.50} & 3.50 & 4.75 & 16.67 & 14.93 \\
 & \cellcolor{qwenhi}\textbf{\ours (Ours)} & \cellcolor{qwenhi}0.4079 & \cellcolor{qwenhi}\textbf{0.8047} & \cellcolor{qwenhi}\textbf{0.2559} & \cellcolor{qwenhi}\textbf{4.50} & \cellcolor{qwenhi}\textbf{4.00} & \cellcolor{qwenhi}\textbf{5.00} & \cellcolor{qwenhi}\textbf{10.09} & \cellcolor{qwenhi}\textbf{16.91} \\
\midrule
\multirow{6}{*}{Qwen-Image-2.1-Turbo (Dual-Enc)}
 & Vanilla & 0.7428 & 0.4428 & 0.9965 & 2.25 & 1.50 & 1.50 & 78.22 & 8.03 \\
 & Emu Edit & 0.3914 & 0.4624 & 0.5475 & 3.00 & 2.00 & 2.00 & 21.48 & 12.09 \\
 & VAE-LFA & 0.7654 & 0.4830 & 0.9652 & 1.75 & 1.00 & 1.00 & 58.72 & 7.02 \\
 & FreqEdit & 0.7802 & 0.4188 & 0.9783 & 1.75 & 1.00 & 1.00 & 69.41 & 7.89 \\
 & PAB only & 0.4892 & 0.5494 & 0.5915 & 3.75 & 2.75 & 2.75 & 24.03 & 12.00 \\
 & \cellcolor{qwenhi}\textbf{\ours (Ours)} & \cellcolor{qwenhi}\textbf{0.0956} & \cellcolor{qwenhi}\textbf{0.8854} & \cellcolor{qwenhi}\textbf{0.1875} & \cellcolor{qwenhi}\textbf{4.75} & \cellcolor{qwenhi}\textbf{3.75} & \cellcolor{qwenhi}\textbf{4.25} & \cellcolor{qwenhi}\textbf{6.32} & \cellcolor{qwenhi}\textbf{17.06} \\
\midrule
\multirow{6}{*}{JoyAI-Image-Edit (Dual-Enc 3D-RoPE)}
 & Vanilla & 0.7287 & 0.3257 & 0.9660 & 2.75 & 1.75 & 2.25 & 65.90 & 2.87 \\
 & Emu Edit & 0.3062 & 0.6051 & 0.6557 & 3.00 & 2.75 & 3.75 & 16.65 & 12.60 \\
 & VAE-LFA & 0.6811 & 0.2975 & 0.9269 & 2.25 & 1.25 & 1.25 & 64.12 & 6.01 \\
 & FreqEdit & 0.6213 & 0.3387 & 0.9423 & 2.25 & 1.25 & 1.50 & 58.43 & 3.69 \\
 & PAB only & 0.1707 & 0.7274 & 0.3803 & 3.50 & 3.75 & 4.50 & 7.23 & 18.04 \\
 & \cellcolor{qwenhi}\textbf{\ours (Ours)} & \cellcolor{qwenhi}\textbf{0.0003} & \cellcolor{qwenhi}\textbf{0.9956} & \cellcolor{qwenhi}\textbf{0.2164} & \cellcolor{qwenhi}\textbf{5.00} & \cellcolor{qwenhi}\textbf{5.00} & \cellcolor{qwenhi}\textbf{5.00} & \cellcolor{qwenhi}\textbf{0.34} & \cellcolor{qwenhi}\textbf{49.18} \\
\midrule
\multirow{6}{*}{\sense (VAE-Free)}
 & Vanilla & 0.8037 & 0.2435 & 0.9304 & 3.00 & 2.00 & 1.50 & 45.02 & 7.75 \\
 & Emu Edit & 0.2249 & 0.5717 & 0.4956 & 3.00 & 3.25 & 3.00 & 6.37 & 18.54 \\
 & VAE-LFA$^*$ & 0.8121 & 0.2774 & 0.9323 & 1.50 & 1.00 & 1.00 & 41.66 & 7.80 \\
 & FreqEdit & 0.8318 & 0.2685 & 0.9290 & 2.00 & 1.50 & 1.25 & 45.48 & 8.13 \\
 & PAB only & 0.0499 & 0.9727 & 0.1865 & \textbf{5.00} & \textbf{4.00} & \textbf{5.00} & 2.49 & 24.00 \\
 & \cellcolor{sensehi}\textbf{\ours (Ours)} & \cellcolor{sensehi}\textbf{0.0235} & \cellcolor{sensehi}\textbf{0.9804} & \cellcolor{sensehi}\textbf{0.1793} & \cellcolor{sensehi}\textbf{5.00} & \cellcolor{sensehi}\textbf{4.00} & \cellcolor{sensehi}\textbf{5.00} & \cellcolor{sensehi}\textbf{1.26} & \cellcolor{sensehi}\textbf{26.44} \\
\midrule
\multirow{6}{*}{SenseNova-U1.6-8B-MoT (VAE-Free)}
 & Vanilla & 0.7615 & 0.4457 & 0.9555 & 2.50 & 1.75 & 1.25 & 60.97 & 5.34 \\
 & Emu Edit & 0.4547 & 0.3563 & 0.9408 & 1.75 & 1.00 & 1.00 & 27.76 & 9.52 \\
 & VAE-LFA$^*$ & 0.7552 & 0.4440 & 0.9353 & 1.75 & 1.25 & 1.00 & 52.20 & 6.45 \\
 & FreqEdit & 0.7736 & 0.4476 & 0.9631 & 1.75 & 1.25 & 1.00 & 60.98 & 5.54 \\
 & PAB only & 0.1621 & 0.7120 & 0.3234 & 4.00 & \textbf{4.00} & 4.75 & 5.32 & 17.86 \\
 & \cellcolor{sensehi}\textbf{\ours (Ours)} & \cellcolor{sensehi}\textbf{0.0634} & \cellcolor{sensehi}\textbf{0.9618} & \cellcolor{sensehi}\textbf{0.1907} & \cellcolor{sensehi}\textbf{5.00} & \cellcolor{sensehi}\textbf{4.00} & \cellcolor{sensehi}\textbf{5.00} & \cellcolor{sensehi}\textbf{2.02} & \cellcolor{sensehi}\textbf{24.66} \\
\midrule
\multirow{6}{*}{GLM-Image (Hybrid AR+DiT)}
 & Vanilla & 0.7024 & 0.3932 & 0.9909 & 2.25 & 1.50 & 1.50 & 48.54 & 6.23 \\
 & Emu Edit & 0.5687 & 0.6672 & 0.5987 & 3.25 & 2.50 & 3.75 & 27.82 & 9.38 \\
 & VAE-LFA & 0.8916 & 0.3870 & 0.9832 & 1.75 & 1.25 & 1.25 & 57.66 & 5.56 \\
 & FreqEdit & 0.8950 & 0.4682 & 1.0311 & 2.75 & 1.50 & 1.50 & 47.76 & 6.21 \\
 & PAB only & \textbf{0.0020} & \textbf{0.9979} & 0.2170 & \textbf{5.00} & 4.75 & \textbf{5.00} & \textbf{0.67} & \textbf{46.39} \\
 & \cellcolor{klein9hi}\textbf{\ours (Ours)} & \cellcolor{klein9hi}0.0024 & \cellcolor{klein9hi}0.9969 & \cellcolor{klein9hi}\textbf{0.0875} & \cellcolor{klein9hi}\textbf{5.00} & \cellcolor{klein9hi}\textbf{5.00} & \cellcolor{klein9hi}\textbf{5.00} & \cellcolor{klein9hi}0.85 & \cellcolor{klein9hi}44.15 \\
\bottomrule
\end{tabular}
\end{adjustbox}
\end{table*}

\subsection{Cross-Backbone Visual Failure Modes and Qualitative Comparisons}
\label{app:comm_visual}

\begin{figure}[!htbp]
\centering
\vspace{-4pt}
\includegraphics[width=\textwidth]{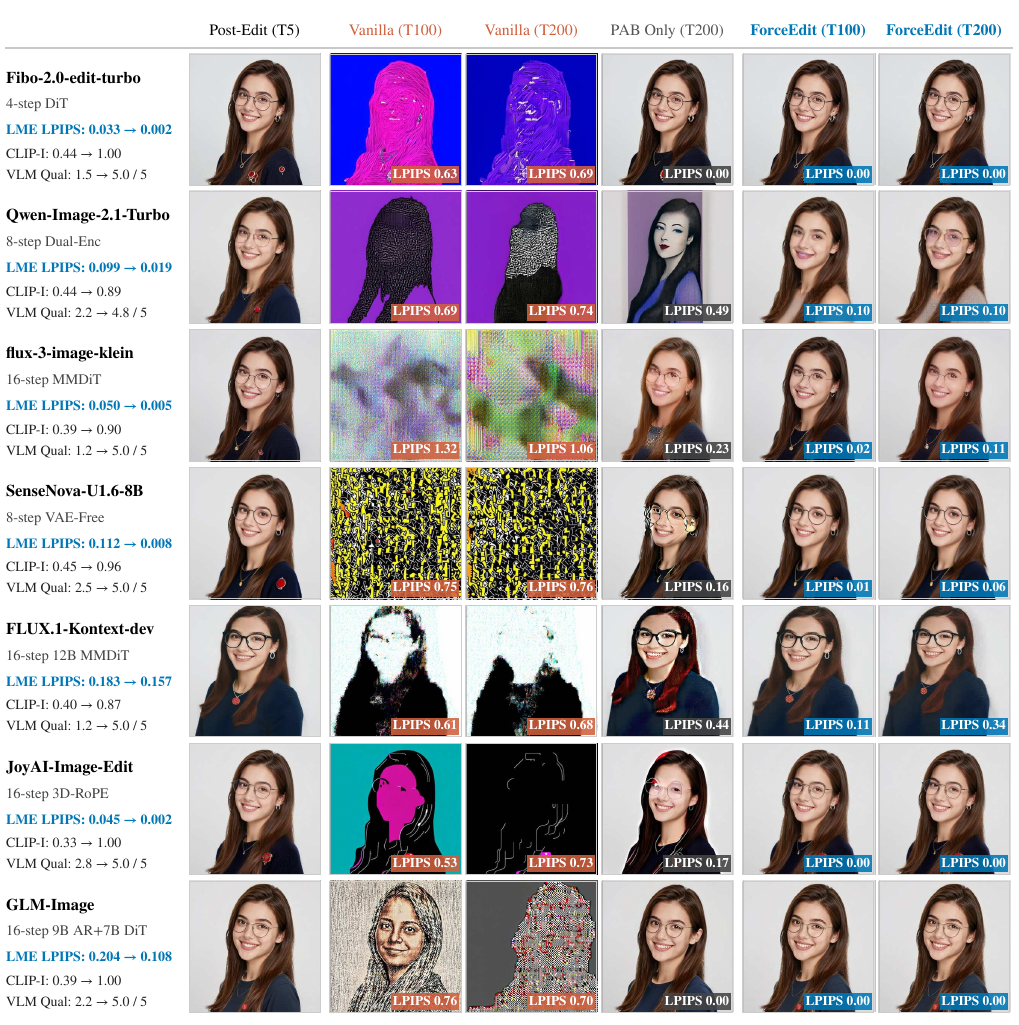}
\vspace{-6pt}
\caption{\textbf{200-Turn Stress Test Across Seven Extended Open-Weight Backbones.} Post-edit Turn~5, Vanilla (T100/T200), PAB only (T200), and full \ours (T100/T200), with LPIPS$\downarrow$ badges and metrics on the left. \ours fixes every architecture's collapse.}
\label{fig:app_community_stress200}
\end{figure}

\begin{figure*}[!htbp]
\centering
\includegraphics[width=0.88\textwidth]{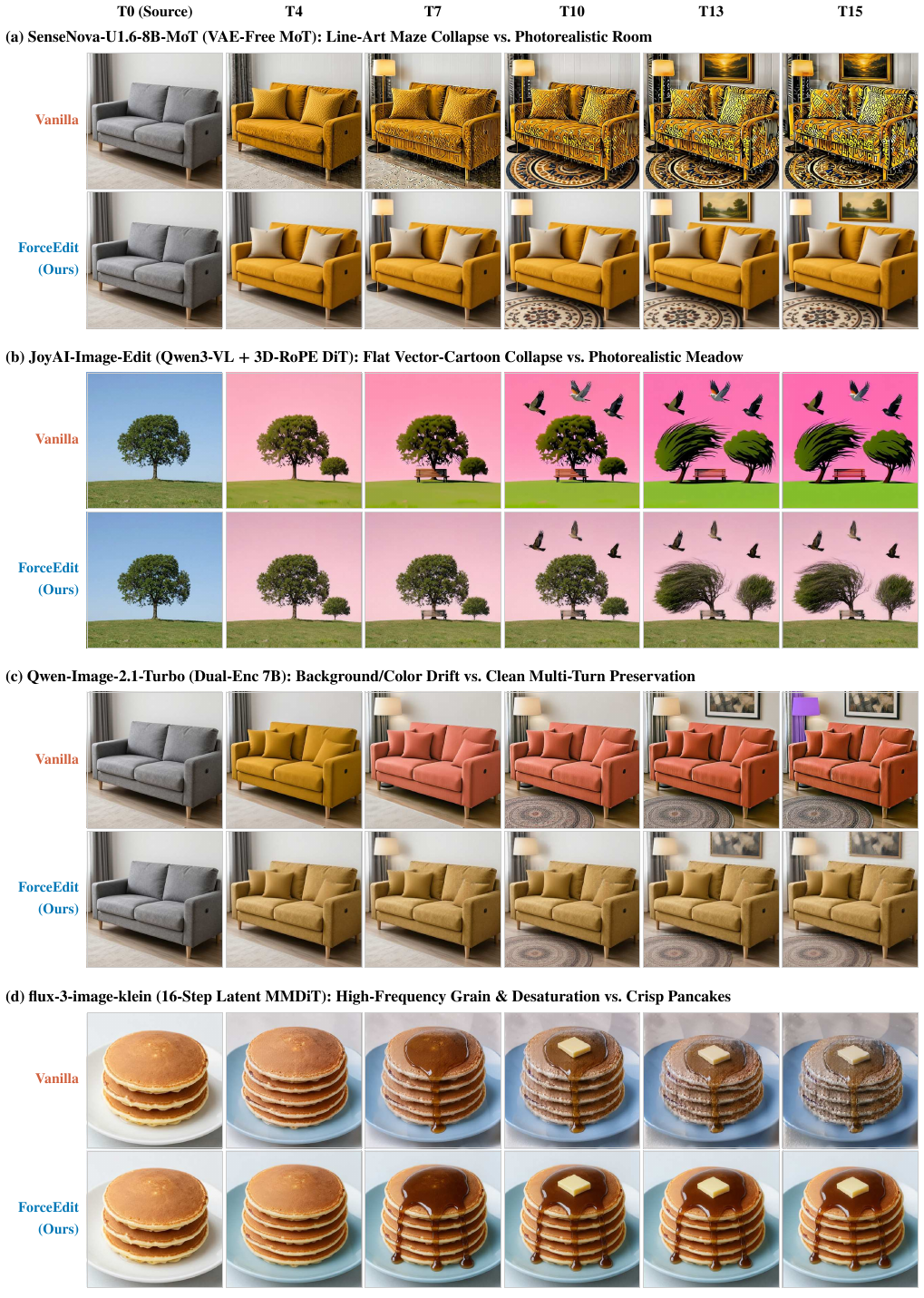}
\caption{\textbf{Distinct Multi-Turn Failure Modes on LME-Local-15 (Turns~0, 4, 7, 10, 13, 15).} \ours rescues (a)~SenseNova-U1.6-8B-MoT's yellow-black line-art maze collapse, (b)~JoyAI-Image-Edit's flat vector-cartoon clipart collapse, (c)~Qwen-Image-2.1-Turbo's chromatic sofa/lamp drift, and (d)~\texttt{flux-3-image-klein}'s desaturation and high-frequency grain collapse.}
\label{fig:app_community_lme}
\end{figure*}

Figures~\ref{fig:app_community_stress200} and~\ref{fig:app_community_lme} contrast native failure signatures across all four families:
\begin{itemize}[leftmargin=1.2em,itemsep=1pt,topsep=1.5pt,parsep=0pt]
\item \textbf{Latent DiT / MMDiT.} Unanchored models collapse into neon silhouettes (Fibo-2.0), chromatic static (flux-3-image-klein), or ink burnout (FLUX.1-Kontext-dev); PAB alone still drifts in hair hue or texture.
\item \textbf{Dual-Encoder DiT.} Qwen-Image-2.1-Turbo shifts warm scenes toward coral/purple stylization, while JoyAI-Image-Edit degenerates into flat vector clipart and a near-black void.
\item \textbf{VAE-Free MoT.} SenseNova-U1.6-8B-MoT collapses into yellow-black cubist line-art mazes on both interiors and portraits, while PAB alone leaves scribble artifacts around eyeglasses.
\item \textbf{Hybrid AR + DiT.} GLM-Image drifts into monochrome woodcut textures and VQ-codebook checkerboards (scanlines under DSF only), whereas full \ours preserves identity, lighting, and every edit across all families.
\end{itemize}

\clearpage
\section{1,000-Turn Stylized Storytelling and Practical Boundaries}
\label{app:story1000}

\begin{figure*}[!p]
\centering
\includegraphics[width=0.96\textwidth,height=0.84\textheight,keepaspectratio]{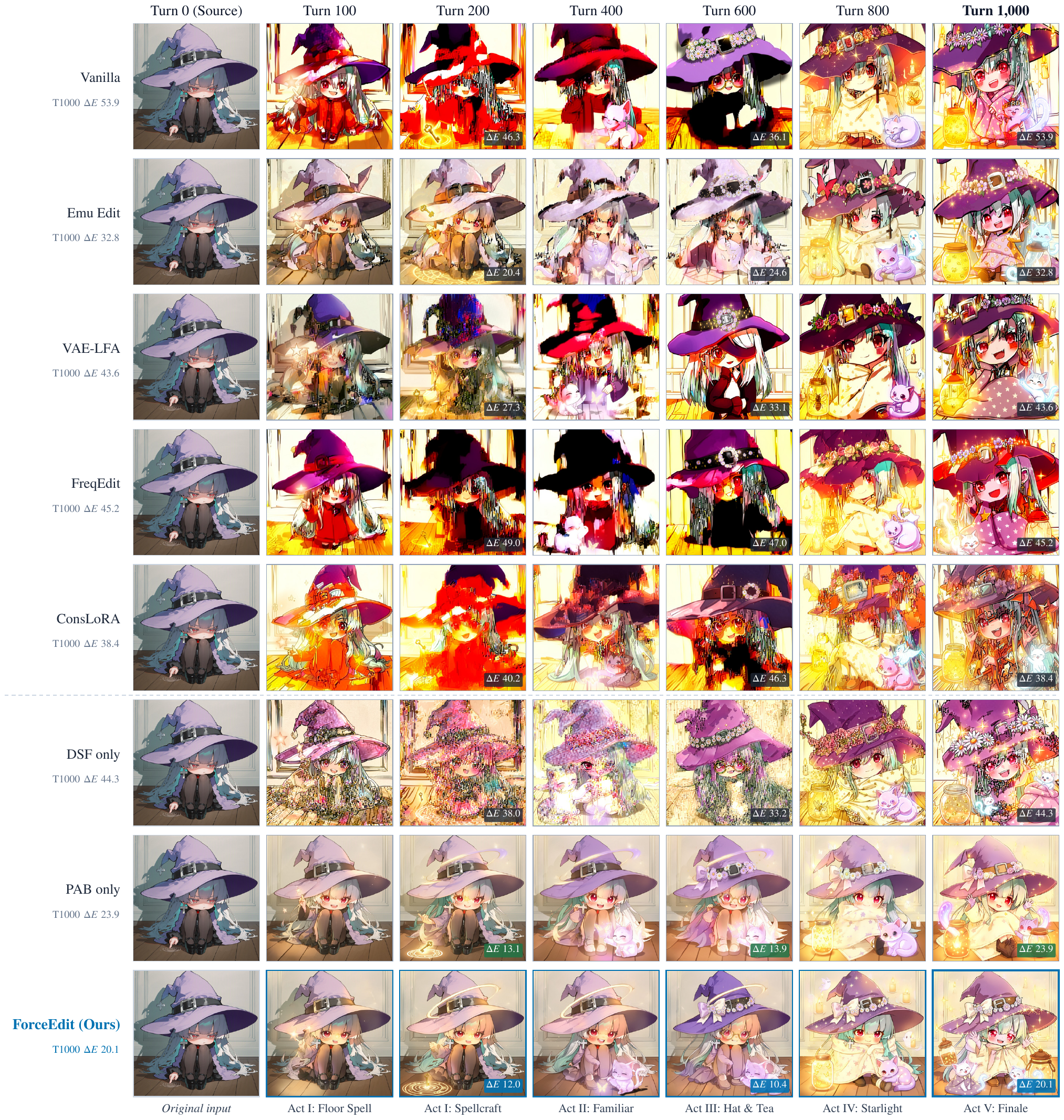}
\caption{\textbf{DSF and PAB complement each other to keep prompt-unrelated details intact across 1,000 active edits.} With zero keep turns (\kleinnine, $768{\times}768$; upper-wall $\Delta E$), Vanilla, Emu Edit, VAE-LFA, FreqEdit, and ConsLoRA all burn out or drift off-frame ($\Delta E$ $32.8$--$53.9$). DSF alone stops dark burnout yet drifts structurally, while PAB alone holds framing yet softens tone; together, \ours preserves wall paneling, hat folds and buckle details, and crisp linework ($\Delta E$ $20.1$) across all five narrative acts.}
\label{fig:app_witch1000}
\end{figure*}

Beyond photographic benchmarks, we evaluate all eight methods on \kleinnine (Vanilla, Emu Edit, VAE-LFA, FreqEdit, ConsLoRA, DSF only, PAB only, and full \ours) on an interactive 1,000-turn stylized anime storytelling trajectory ($768{\times}768$, 1,000 consecutive pixel-re-encoded active edits with \emph{zero} keep turns, shared seeds and prompts across every method). The sequence unfolds across five causally linked narrative acts: awakening a fingertip floor spell (Turns~1--200), summoning and playing with a spectral kitten familiar (Turns~201--400), rotating cozy tea, spellbook, and hat-band ornaments (Turns~401--600), adding floating candles, butterflies, a firefly jar, and a star-patterned blanket (Turns~601--800), and winding down to a cozy nap before a joyful Turn-1,000 finale wave (Turns~801--1,000). Figure~\ref{fig:app_witch1000} contrasts all eight methods from Turn~0 through Turn~1,000.

This 8,000-edit comparative rollout highlights both the decoupled mechanism of \ours and practical boundaries in open-ended multi-turn editing:
\begin{itemize}[leftmargin=1.2em,itemsep=2pt,topsep=3pt,parsep=0pt]
\item \textbf{Error-drift immunity on prompt-unrelated details.} Training-free pixel copying (Emu Edit), low-frequency latent EMA (VAE-LFA), wavelet velocity injection (FreqEdit), and consistency-tuned LoRA (ConsLoRA) cannot arrest directional operator bias or state drift across 1,000 active edits, while DSF only removes dark burnout yet still fragments unanchored geometry. Training-free PAB alone already rescues global structure, and pairing DSF with PAB achieves the cleanest background fidelity and crispest linework across all five acts without framing drift.
\item \textbf{Trajectory coherence still relies on fine-grained prompting.} Eliminating compounding drift is necessary but not alone sufficient for a smooth, semantically coherent narrative arc. Sustaining logical continuity across hundreds of interactive steps still benefits from carefully scoped, fine-grained instructions that specify clean in-place object transitions (preventing unbounded prop clutter) and avoid conflicting chromatic cues (which can otherwise tint nearby local attributes such as eye or lighting hues).
\item \textbf{Backbone-dependent style capacity and task-adaptive tuning.} Long-horizon stylistic consistency also remains bounded by each backbone's intrinsic rendering prior. For example, \kleinnine adheres closely to fine 2D anime linework over long sequences, whereas unified multimodal backbones such as \sense more readily pull stylized faces toward their rounder painterly prior under repeated local redraws; similarly, localized storytelling versus large full-body or scene-wide re-posing impose different anchoring trade-offs. In practice, ultra-long interactive sessions achieve the best fidelity when prompt specificity and PAB hyperparameters (mask thresholds, anchor blending strength, and global-reset behavior) are adapted to the input art style and target motion regime. Importantly, because \ours requires neither paired supervision nor architecture-specific changes, the same recipe transfers unchanged to stronger future base editors as their stylistic priors improve.
\end{itemize}

\section{Sparse-Token Routing vs.\ Decoupled Debiasing and Anchoring}
\label{app:sparse_compare}

\begin{figure}[!htbp]
\centering
\includegraphics[width=\textwidth]{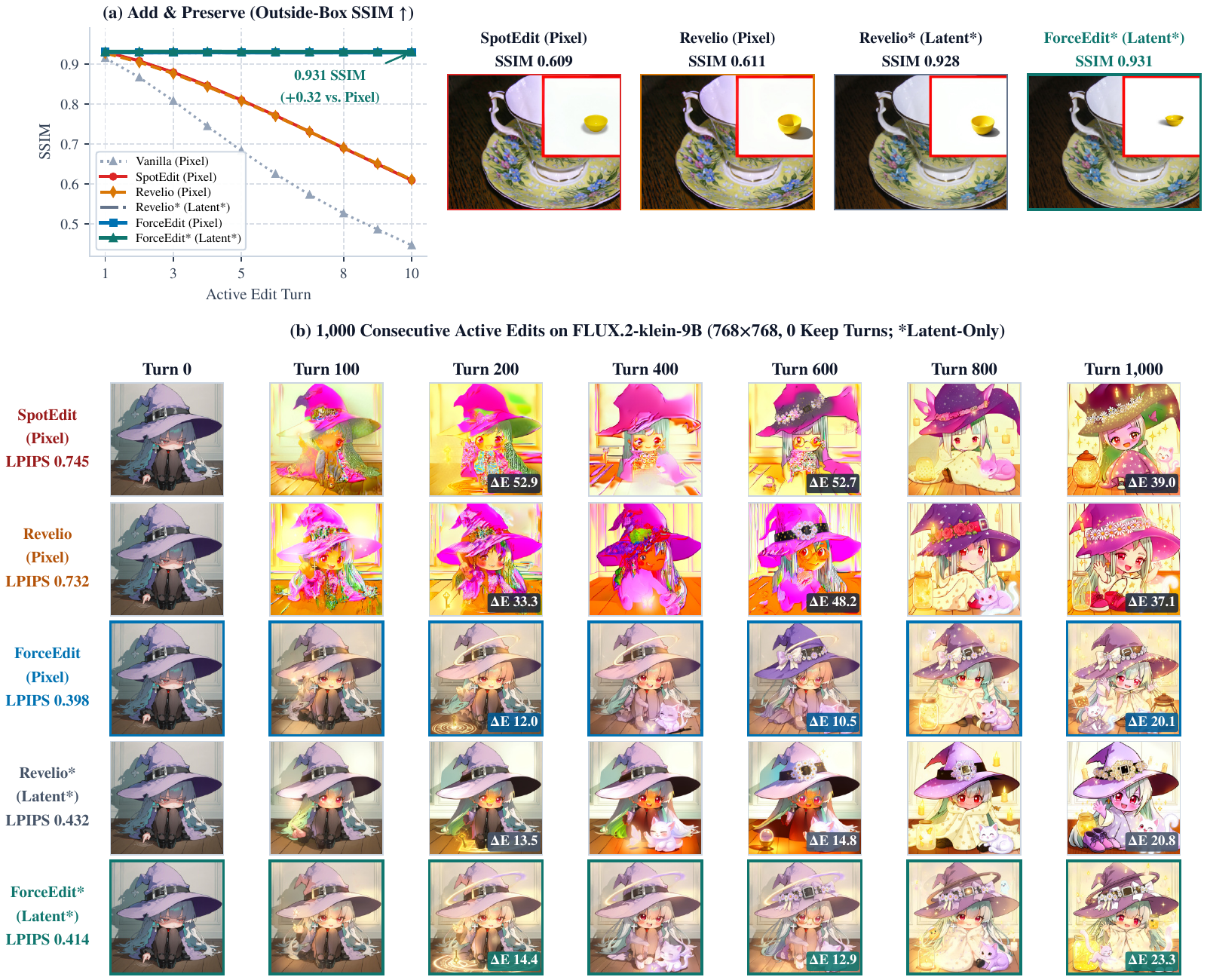}
\caption{\textbf{Why sparse token routing cannot replace operator debiasing and clean progressive anchoring.} \textbf{(a)}~On Add \& Preserve ($100{\times}10$), pixel-re-encoded SpotEdit and Revelio freeze and compound per-turn VAE shifts into purple porcelain casts and wood-grain checkerboards despite skipping $>94\%$ of tokens, whereas \ours preserves crisp structure and stronger inside-box adherence in both \texttt{Pixel} and \texttt{Latent}$^*$ modes. \textbf{(b)}~Over 1,000 active edits, pixel-re-encoded sparse editors shatter into neon glitches by Turn~200, and even closed latent-only Revelio$^*$ compounds uncalibrated foreground bias into orange burnout (Turns~400--600) and purple skin by Turn~1,000; DSF+PAB keeps natural tones, crisp linework, and requested glowing corner candles intact across both passing regimes.}
\label{fig:app_sparse_compare}
\end{figure}

Concurrent sparse-token editors such as SpotEdit~\citep{qin2026spotedit} and Revelio~\citep{lin2026revelio} skip transformer updates on unedited latent tokens to speed up single-turn local editing and limit background drift inside closed latent-only loops. This raises a natural mechanistic question: \emph{can skipping compute on untouched tokens replace operator debiasing and progressive anchoring?} To isolate the effects of token routing versus state representation, we evaluate official \texttt{SpotEdit} (\kleinnine, 4 steps, velocity reuse with per-turn cache reset) and official \texttt{Revelio} (\texttt{chih-hao-lin/revelio-klein-9b}, dual rank-64 LoRAs trained on 564k labeled edits) alongside \ours under \emph{both} realistic pixel re-encoding (\texttt{Pixel}) and closed latent-only passing (\texttt{Latent}$^*$, where local \ours turns commit $\mathbf{z}_{\text{out}}{=}\mathbf{z}_{\text{anchor}}^{(e)}$ directly in latent space without VAE re-encoding, matching Revelio's latent copy on untouched tokens) across shared \kleinnine seeds (Table~\ref{tab:app_sparse_compare}, Fig.~\ref{fig:app_sparse_compare}). Three mechanistic insights emerge:
\begin{itemize}[leftmargin=1.2em,itemsep=1.5pt,topsep=2pt,parsep=0pt]
\item \textbf{Token copying preserves codec drift, not a clean state.} Skipping DiT updates assumes the incoming latent is lossless. Whenever turns cross an 8-bit VAE decode/encode boundary, copying untouched tokens merely freezes and stacks per-turn codec shift---turning white porcelain purple and wood grain into checkerboards on Add \& Preserve (Fig.~\ref{fig:app_sparse_compare}a) and shattering 1,000-turn scenes into neon glitches by Turn~200 (Fig.~\ref{fig:app_sparse_compare}b). Progressive anchoring instead pulls unedited regions back to a clean state across the codec boundary.
\item \textbf{Closed latent passing---not sparse routing---explains short-horizon keep PSNR.} Bypassing inter-turn VAE re-encoding removes background codec noise, allowing \texttt{Revelio}$^*$ to stay crisp over short local chains. Once \ours operates under the exact same closed latent passing (\texttt{Latent}$^*$), however, ForceEdit$^*$ matches or surpasses \texttt{Revelio}$^*$ across keep fidelity, semantic stability, and edit adherence, confirming that sparse token copying confers no intrinsic stability advantage over progressive anchoring once representation passing is held fixed.
\item \textbf{Skipping background compute leaves foreground operator bias uncalibrated.} Because sparse editors distill from an uncalibrated base model, every token that \emph{is} selected for editing still inherits directional color bias. Over 1,000 consecutive active edits that repeatedly revisit the character and floor, even closed latent-only \texttt{Revelio}$^*$ compounds foreground bias into orange burnout (Turns~400--600) and solid purple skin with bleached walls by Turn~1,000. Removing operator bias via a single $<$1.5\,GPU-h DSF LoRA keeps both \texttt{Pixel} and \texttt{Latent}$^*$ \ours natural and sharp, showing that sparse routing (compute savings) and \ours (debiasing + clean anchoring) address orthogonal axes.
\end{itemize}

\begin{table}[!htbp]
\centering
\caption{\textbf{Sparse token copying remains vulnerable to codec re-encoding and foreground color bias, whereas decoupled debiasing and progressive anchoring stabilize both passing regimes (\kleinnine, 4 steps).} Under pixel re-encoding, copying unedited tokens stacks VAE shift across turns; once inter-turn VAE re-encoding is removed ($^*$), matched latent-only ForceEdit$^*$ still leads semantic fidelity, edit adherence, and 1,000-turn stability because DSF removes directional bias inside edited tokens (\textbf{bold}: best per regime).}
\label{tab:app_sparse_compare}
\setlength{\tabcolsep}{2.7pt}
\footnotesize
\begin{adjustbox}{max width=\textwidth}
\begin{tabular}{@{}llccccccccccccc@{}}
\toprule
& & \multicolumn{4}{c}{\textbf{LME-Local-15 (20$\times$15)}} & \multicolumn{3}{c}{\textbf{MSE-Bench (20$\times$5)}} & \multicolumn{3}{c}{\textbf{Add \& Preserve (100$\times$10)}} & \multicolumn{3}{c}{\textbf{Witch-1000 (1k Active)}} \\
\cmidrule(lr){3-6}\cmidrule(lr){7-9}\cmidrule(lr){10-12}\cmidrule(lr){13-15}
\textbf{Method} & \textbf{Passing} & PSNR$\uparrow$ & LPIPS$\downarrow$ & T15 DINO$\downarrow$ & Edit$\uparrow$ & LPIPS$\downarrow$ & DRS$\uparrow$ & Edit$\uparrow$ & SSIM10$\uparrow$ & LPIPS10$\downarrow$ & COA$\uparrow$ & Mean LPIPS$\downarrow$ & Mean $\Delta E$$\downarrow$ & T1k LPIPS$\downarrow$ \\
\midrule
SpotEdit~\citep{qin2026spotedit} & Pixel & 34.65 & 0.0148 & 0.3754 & 4.30 & 0.7337 & 4.02 & 4.60 & 0.609 & 0.281 & 8.60\% & 0.745 & 61.3 & 0.761 \\
Revelio~\citep{lin2026revelio} & Pixel & 35.17 & 0.0147 & 0.3791 & 4.25 & 0.7436 & 4.09 & 4.75 & 0.611 & 0.282 & 9.70\% & 0.732 & 65.6 & 0.735 \\
\rowcolor{klein9hi}
\textbf{\ours (Ours)} & \textbf{Pixel} & \textbf{41.76} & \textbf{0.0029} & \textbf{0.3143} & \textbf{4.45} & \textbf{0.6978} & \textbf{4.14} & \textbf{4.90} & \textbf{0.929} & \textbf{0.016} & \textbf{9.80\%} & \textbf{0.398} & \textbf{29.6} & \textbf{0.576} \\
\midrule
Revelio$^*$~\citep{lin2026revelio} & Latent$^*$ & 59.43 & 0.0000 & 0.3500 & 4.30 & 0.7293 & 4.09 & \textbf{4.80} & 0.928 & 0.015 & 9.50\% & 0.432 & 33.6 & 0.615 \\
\rowcolor{klein4hi}
\textbf{ForceEdit$^*$ (Ours)} & \textbf{Latent$^*$} & \textbf{59.94} & \textbf{0.0000} & \textbf{0.3217} & \textbf{4.50} & \textbf{0.7183} & \textbf{4.18} & 4.65 & \textbf{0.931} & \textbf{0.014} & \textbf{10.20\%} & \textbf{0.414} & \textbf{30.8} & \textbf{0.600} \\
\bottomrule
\end{tabular}
\end{adjustbox}
\end{table}

\subsection{Orthogonal Composition with Sparse Acceleration}
\label{app:sparse_ortho}

Sparse token routing and \ours address complementary halves of the multi-turn loop: routing skips redundant transformer work on static regions, whereas debiasing and progressive anchoring keep the underlying state clean across pixel re-encoding. Evaluating two composition regimes across image and video editors (Table~\ref{tab:app_sparse_ortho}) reveals three high-level insights:
\begin{itemize}[leftmargin=1.2em,itemsep=1.5pt,topsep=2pt,parsep=0pt]
\item \textbf{PAB's zero-decode mask already enables training-free acceleration, bounded by attention sensitivity.} Reusing cached reference K/V and pruning untouched tokens via PAB's latent mask accelerates few-step image editing without extra weights or fidelity loss. On multi-step video diffusion, however, dense-trained spatiotemporal attention degrades foreground motion under frozen K/V, showing why video sparsity benefits from sparse-adapted execution weights.
\item \textbf{Replacing a sparse editor's noisy copy source with a clean progressive anchor delivers speed and stability together.} Composing official Revelio with \ours/3D-PAB retains Revelio's full sparse speedup while eliminating pixel-re-encoding collapse across both 1,000-turn images and 100-turn active video, confirming that compute sparsity need not trade off against long-horizon fidelity.
\item \textbf{Residual late-turn artifacts localize to the uncalibrated sparse executor.} Mild skin tinting at Turn~1,000 and subtle facial over-sharpening at video Turn~100 trace to Revelio's uncalibrated executor LoRA rather than anchor drift, pointing directly to applying DSF to the sparse executor itself.
\end{itemize}

\begin{table}[!htbp]
\centering
\caption{\textbf{Orthogonal composition of \ours with sparse token routing under pixel re-encoding.} Zero-shot Sparse-PAB evaluates training-free pruning on dense backbones, while \texttt{Revelio + \ours/3D-PAB} pairs trained sparse execution with clean progressive anchoring (exclusive-GPU timing on unified pipelines; \textbf{bold}: best per block).}
\label{tab:app_sparse_ortho}
\setlength{\tabcolsep}{3.0pt}
\footnotesize
\begin{adjustbox}{max width=\textwidth}
\begin{tabular}{@{}lccc@{\hspace{6pt}}cccc@{\hspace{6pt}}cc@{}}
\toprule
\multicolumn{10}{@{}l}{\textbf{(a) Image: \kleinnine (4 steps, Pixel Re-encoding)} --- Add \& Preserve ($15{\times}10$, blind Qwen3-VL COA@10) \& Witch-1000 (1k Active)} \\
\cmidrule(lr){1-4}\cmidrule(lr){5-8}\cmidrule(lr){9-10}
\textbf{Method} & \textbf{DiT (Spd$\uparrow$)} & \textbf{Act.\%} & \textbf{VRAM} & \textbf{PSNR10$\uparrow$} & \textbf{SSIM10$\uparrow$} & \textbf{LPIPS10$\downarrow$} & \textbf{COA@10$\uparrow$} & \textbf{T1k $\Delta E$$\downarrow$} & \textbf{T1k LPIPS$\downarrow$} \\
\midrule
Dense \ours (Ref.) & 2139\,ms (1.00$\times$) & 100.0\% & \textbf{34.2\,G} & 32.21 & 0.935 & 0.0156 & \textbf{9.33\%} & 20.11 & \textbf{0.576} \\
Sparse-PAB (zero-shot, \texttt{s1}) & 962\,ms (2.22$\times$) & 5.1\% & 35.0\,G & 32.67 & 0.937 & 0.0144 & 8.67\% & -- & -- \\
Sparse-PAB (zero-shot, \texttt{s0}) & 746\,ms (2.87$\times$) & 6.2\% & 35.0\,G & 32.46 & 0.937 & 0.0143 & 8.67\% & -- & -- \\
Revelio~\citep{lin2026revelio} (official) & 496\,ms (4.31$\times$) & 2.3\% & 35.3\,G & 20.17 & 0.590 & 0.3084 & \textbf{9.33\%} & 37.07 & 0.735 \\
Revelio + PAB & 484\,ms (4.42$\times$) & \textbf{1.5\%} & 35.3\,G & \textbf{32.90} & \textbf{0.938} & \textbf{0.0140} & \textbf{9.33\%} & \textbf{14.47} & 0.605 \\
\rowcolor{klein9hi}
\textbf{Revelio + \ours} & \textbf{482\,ms (4.44$\times$)} & \textbf{1.5\%} & 35.3\,G & \textbf{32.90} & \textbf{0.938} & \textbf{0.0140} & \textbf{9.33\%} & 14.91 & 0.598 \\
\midrule
\multicolumn{10}{@{}l}{\textbf{(b) Video: EditAnything v2 / LTX-2.5~22B (8 steps, 73f, Pixel Re-encoding)} --- 3-Clip T10 Mean \& Painter T100 Active (0 Keep)} \\
\cmidrule(lr){1-4}\cmidrule(lr){5-8}\cmidrule(lr){9-10}
\textbf{Method} & \textbf{DiT (Spd$\uparrow$)} & \textbf{Act.\%} & \textbf{VRAM} & \textbf{PSNR10$\uparrow$} & \textbf{SSIM10$\uparrow$} & \textbf{LPIPS10$\downarrow$} & \textbf{Flick.10$\downarrow$} & \textbf{T100 PSNR$\uparrow$} & \textbf{T100 LP / Flk$\downarrow$} \\
\midrule
Dense 3D-PAB (Ref.) & 7.48\,s (1.00$\times$) & 100.0\% & \textbf{22.4\,G} & \textbf{18.71} & \textbf{0.902} & \textbf{0.1041} & \textbf{4.80} & 24.43 & 0.0184 / 2.59 \\
Sparse-3D-PAB (zero-shot, \texttt{s1}) & \textbf{3.36\,s (2.22$\times$)} & 44.1\% & 26.6\,G & 17.49 & 0.856 & 0.1514 & 6.50 & 16.68 & 0.0964 / 9.80 \\
Revelio Video~\citep{lin2026revelio} (official) & 4.21\,s (1.77$\times$) & 18.8\% & 25.7\,G & 15.53 & 0.803 & 0.2044 & 7.20 & 8.40 & 0.3572 / 31.71 \\
\rowcolor{klein4hi}
\textbf{Revelio + 3D-PAB} & 4.20\,s (1.78$\times$)$^\dagger$ & \textbf{18.6\%} & 25.5\,G & 17.81 & 0.876 & 0.1250 & 6.06 & \textbf{27.63} & \textbf{0.0140 / 2.39} \\
\bottomrule
\end{tabular}
\end{adjustbox}
\vspace{1pt}
{\scriptsize \emph{Note:} $^\dagger$On the 100-turn \emph{painter} active stress test, \texttt{Revelio + 3D-PAB} runs at $4.08$\,s/turn ($1.83\times$ DiT speedup over dense, $13.3\%$ active tokens, $24.5$\,GiB VRAM).}
\end{table}

\section{Zero-Shot 3D Extension to Multi-Turn Video Editing}
\label{app:video_pab}

Because PAB steers rectified-flow latents directly without modifying network weights, lifting 2D states $(C,H,W)$ to 3D spatiotemporal video latents $(C,T,H,W)$ with lightweight $3{\times}3{\times}3$ temporal mask median filtering transfers zero-shot across two distinct video architectures: Wan2.2-5B (\texttt{Lucy-Edit-Dev}) and LTX-2.5~22B (\texttt{EditAnything v2}).

\subsection{Wan2.2-5B (Lucy-Edit-Dev, 81 Frames)}
\label{app:video_wan}

\begin{figure}[!htbp]
\centering
\includegraphics[width=\textwidth]{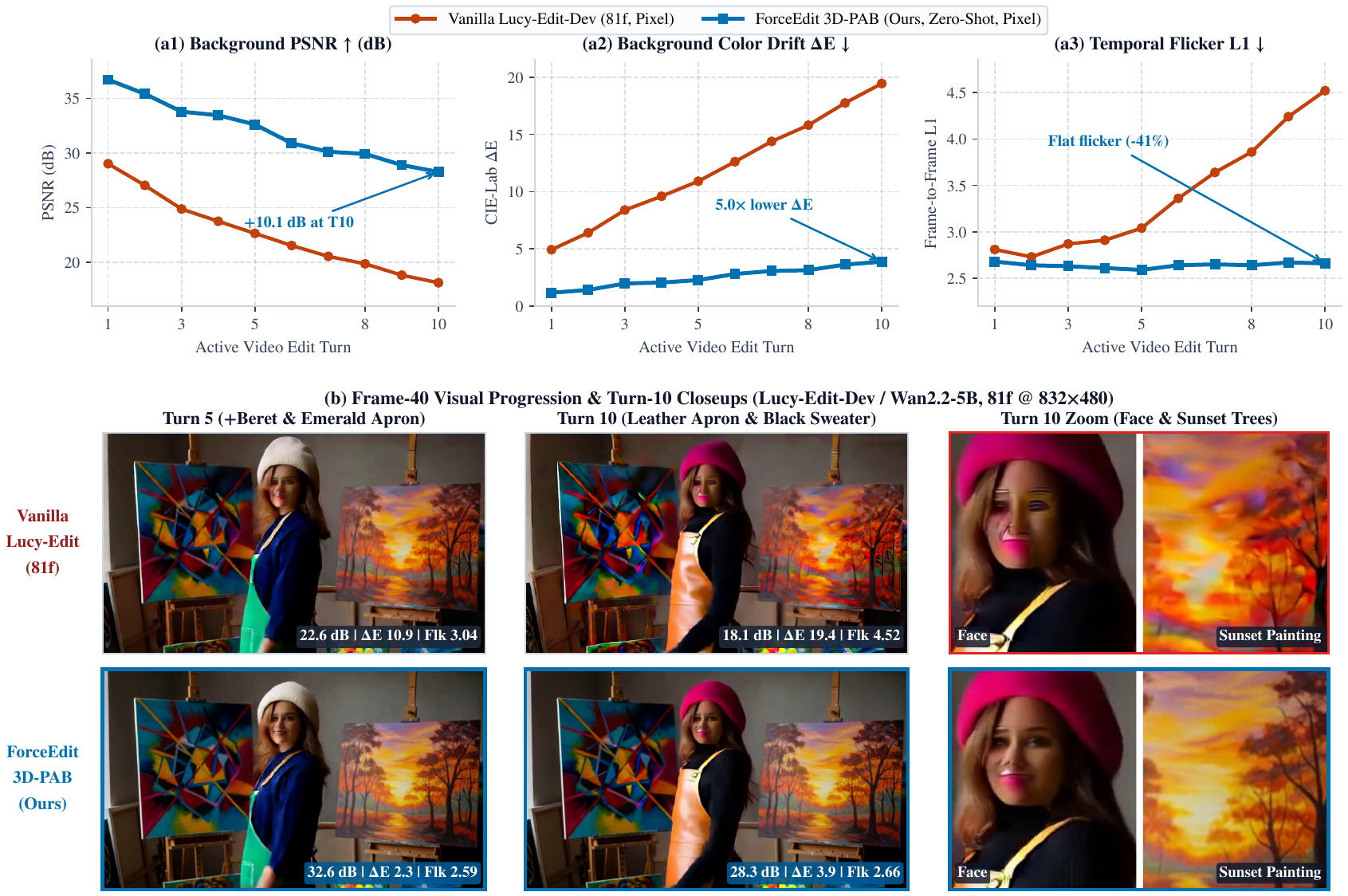}
\caption{\textbf{Zero-shot 3D-PAB decouples active foreground edits from background spatial and temporal drift on 81-frame video (Lucy-Edit-Dev, 10 active edits).} \textbf{(a)}~Unanchored turns compound spatial color shift directly into rising frame-to-frame flicker, whereas a single 3D progressive anchor holds flicker flat across all 10 active edits. \textbf{(b)}~Mid-turn, end-turn, and closeup comparisons show vanilla smearing sunset tree branches and warping facial details while 3D-PAB keeps studio paintings and portrait likeness crisp.}
\label{fig:app_video_pab}
\end{figure}

On 81-frame \texttt{Lucy-Edit-Dev}~\citep{decart2025lucyedit} ($832{\times}480$, 30~steps, 8-bit pixel re-encoding across 10 consecutive active wardrobe edits), unanchored editing turns spatial drift directly into \textbf{compounding temporal instability}: per-turn 3D-VAE shifts perturb background edges inconsistently across frames, driving monotonic flicker growth alongside smeared studio paintings and distorted facial motion. Holding a single clean 3D progressive anchor keeps untouched background trajectories temporally stationary across all 81 frames at constant VRAM while every edit is applied (Table~\ref{tab:app_video_pab}, Fig.~\ref{fig:app_video_pab}).

\begin{table}[!htbp]
\centering
\caption{\textbf{Zero-shot 3D-PAB halts spatial drift and compounding temporal flicker across 10 active 81-frame video edits (Lucy-Edit-Dev, $832{\times}480$, pixel re-encoding).} Evaluated over the untouched studio paintings at constant memory (one 3D anchor clip, $+0.03$\,GiB VRAM; \textbf{bold}: best per milestone).}
\label{tab:app_video_pab}
\setlength{\tabcolsep}{4.8pt}
\footnotesize
\begin{adjustbox}{max width=\textwidth}
\begin{tabular}{@{}lccccccccccccc@{}}
\toprule
& \multicolumn{4}{c}{\textbf{Turn 1 (Active Edit)}} & \multicolumn{4}{c}{\textbf{Turn 5 (5 Active Edits)}} & \multicolumn{4}{c}{\textbf{Turn 10 (10 Active Edits)}} & \textbf{Peak} \\
\cmidrule(lr){2-5}\cmidrule(lr){6-9}\cmidrule(lr){10-13}\cmidrule(lr){14-14}
\textbf{Method (81f, $832{\times}480$)} & PSNR$\uparrow$ & SSIM$\uparrow$ & $\Delta E$$\downarrow$ & Flick.$\downarrow$ & PSNR$\uparrow$ & SSIM$\uparrow$ & $\Delta E$$\downarrow$ & Flick.$\downarrow$ & PSNR$\uparrow$ & SSIM$\uparrow$ & $\Delta E$$\downarrow$ & Flick.$\downarrow$ & VRAM \\
\midrule
Vanilla Lucy-Edit-Dev & 29.02 & 0.878 & 4.93 & 2.81 & 22.65 & 0.721 & 10.91 & 3.04 & 18.14 & 0.532 & 19.45 & 4.52 & 33.74\,GiB \\
\rowcolor{klein4hi}
\textbf{\ours 3D-PAB (zero-shot)} & \textbf{36.70} & \textbf{0.973} & \textbf{1.17} & \textbf{2.68} & \textbf{32.61} & \textbf{0.955} & \textbf{2.28} & \textbf{2.59} & \textbf{28.27} & \textbf{0.923} & \textbf{3.88} & \textbf{2.66} & \textbf{33.77\,GiB} \\
\bottomrule
\end{tabular}
\end{adjustbox}
\end{table}

\subsection{LTX-2.5 22B (EditAnything v2) vs.\ Revelio Video through Turn 100}
\label{app:video_ltx25}

\begin{figure}[!p]
\centering
\includegraphics[width=\textwidth,height=0.82\textheight,keepaspectratio]{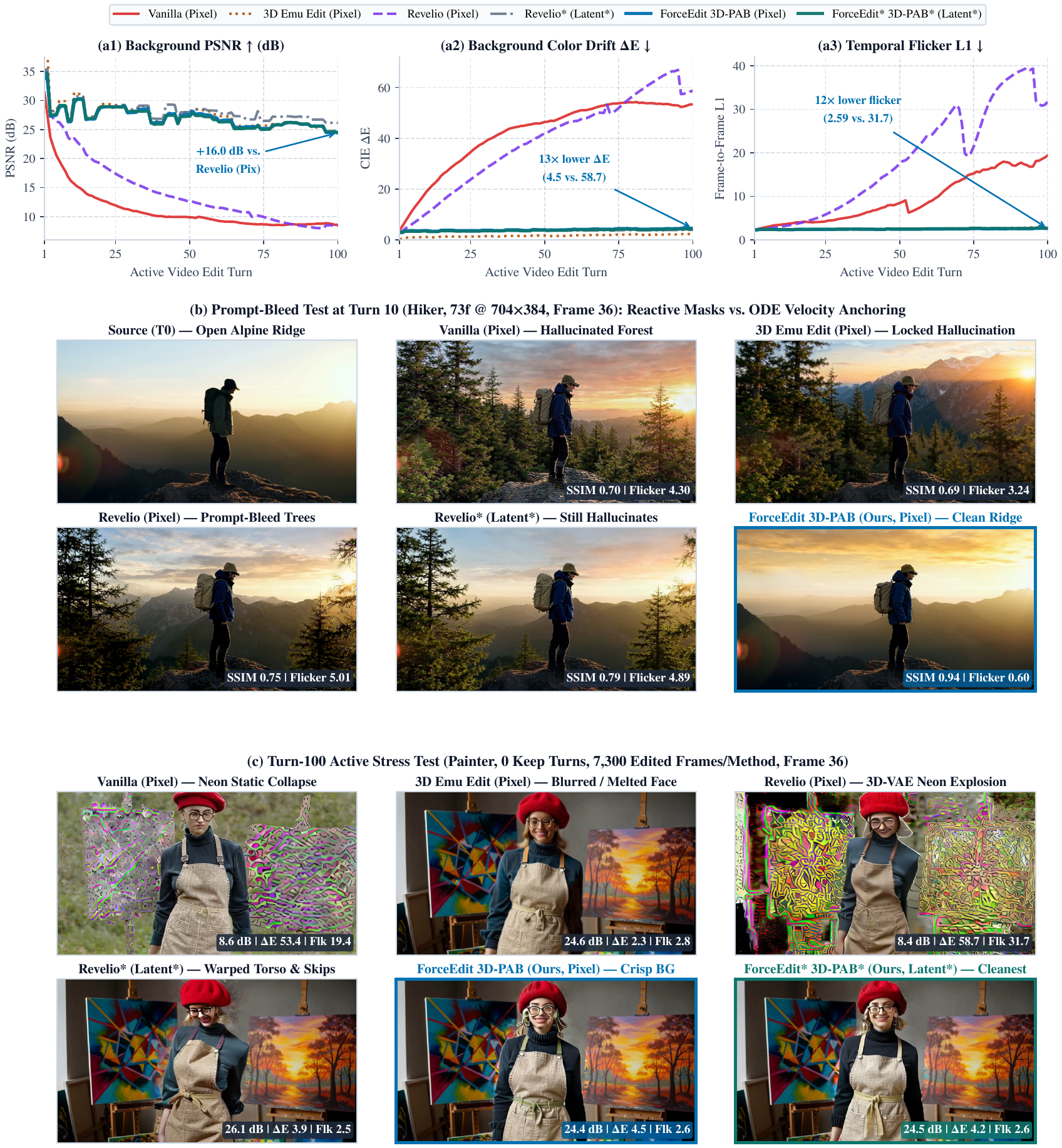}
\caption{\textbf{Multi-turn video comparison on LTX-2.5~22B (EditAnything v2, 73~frames).} \textbf{(a)}~Background PSNR, $\Delta E$, and flicker over 100 active turns (\emph{painter}). \textbf{(b)}~\emph{Hiker} (Turn~10): reactive and sparse masks commit ``forest green'' prompt bleed as hallucinated ridge trees, whereas velocity-anchored 3D-PAB keeps the skyline clear. \textbf{(c)}~\emph{Painter} (Turn~100, 0 keep): 3D-PAB avoids the neon collapse, blur, and posture drift seen in baselines.}
\label{fig:app_video_ltx25}
\end{figure}

We evaluate official \texttt{EditAnything v2}~\citep{editanything2026ltx} (LTX-2.5~22B, 8~steps, 73~frames at $704{\times}384$) across three diverse 10-turn scenes (\emph{painter}, \emph{hiker}, \emph{car}) and a 100-turn active stress test (\emph{painter}, zero keep turns), benchmarking zero-shot \texttt{3D-PAB} against official \texttt{Revelio Video}~\citep{lin2026revelio} under both pixel re-encoding (\texttt{Pixel}) and closed latent passing (\texttt{Latent}$^*$; Table~\ref{tab:app_video_ltx25}, Fig.~\ref{fig:app_video_ltx25}). Three core insights stand out:
\begin{itemize}[leftmargin=1.2em,itemsep=1.5pt,topsep=2pt,parsep=0pt]
\item \textbf{Reactive masks lock in prompt-bleed hallucinations; ODE anchoring stops them early.} When an edit leaks semantically into the background (e.g., ``forest green'' growing pine trees over a barren alpine ridge; Fig.~\ref{fig:app_video_ltx25}b), both pixel-copying and learned sparse routing mistake the large divergence for a real edit and permanently commit it; pulling background velocities back toward the clean anchor prevents the hallucination from forming.
\item \textbf{Sparse token copying amplifies 3D-VAE drift and leaves foregrounds unanchored.} Skipping DiT updates assumes lossless inputs: across 8-bit video round-trips, copying untouched tokens compounds 3D-VAE noise into neon collapse by Turn~100, while even under closed latent passing, unanchored sparse foregrounds warp torso geometry and silently skip $8/100$ fine edits (Fig.~\ref{fig:app_video_ltx25}c). A single clean progressive anchor stabilizes both regimes at zero extra VRAM.
\item \textbf{Compute sparsity and long-horizon stability are orthogonal.} Trained sparse routing cuts per-step DiT compute at extra VRAM, whereas zero-shot \texttt{3D-PAB} stabilizes trajectories without retraining. Composing official \texttt{Revelio Video} with \texttt{3D-PAB} confirms both benefits simultaneously---preserving Revelio's sparse speedup while halting pixel-re-encoded collapse and flicker through Turn~100 (Table~\ref{tab:app_sparse_ortho}b).
\end{itemize}

\begin{table}[!htbp]
\centering
\caption{\textbf{Zero-shot 3D-PAB eliminates prompt-bleed hallucinations, 3D-VAE collapse, and temporal flicker across diverse clips and 100 active video edits (EditAnything v2 / LTX-2.5~22B, 8~steps, 73~frames).} Evaluated across three 10-turn clips (\emph{painter}, \emph{hiker}, \emph{car}) and a 100-turn active stress test (\emph{painter}, 0 keep turns) with blind \texttt{Qwen3-VL-8B} Quality/Edit scores. Sparse routing speeds up DiT steps but remains vulnerable to pixel re-encoding and unanchored foreground drift, whereas 3D-PAB stabilizes both passing regimes at zero extra VRAM (\textbf{bold}: best per regime).}
\label{tab:app_video_ltx25}
\setlength{\tabcolsep}{2.6pt}
\footnotesize
\begin{adjustbox}{max width=\textwidth}
\begin{tabular}{@{}llcccccc@{\hspace{6pt}}cc@{\hspace{6pt}}ccccc@{}}
\toprule
& & \multicolumn{6}{c}{\textbf{3-Clip Benchmark at Turn 10 (2,190f/method)}} & \multicolumn{2}{c}{\textbf{Efficiency}} & \multicolumn{5}{c}{\textbf{T100 Active Stress Test (7,300f/method)}} \\
\cmidrule(lr){3-8}\cmidrule(lr){9-10}\cmidrule(lr){11-15}
\textbf{Method} & \textbf{Pass} & PSNR$\uparrow$ & SSIM$\uparrow$ & $\Delta E$$\downarrow$ & LPIPS$\downarrow$ & Flick.$\downarrow$ & Q/E$\uparrow$ & DiT Spd$\uparrow$ & VRAM$\downarrow$ & PSNR$\uparrow$ & $\Delta E$$\downarrow$ & Flick.$\downarrow$ & Face LP$\downarrow$ & Full DINO$\downarrow$ \\
\midrule
EditAnything v2~\citep{editanything2026ltx} & Pixel & 12.35 & 0.758 & 26.97 & 0.2416 & 8.29 & 4.56/5.00 & 1.00$\times$ & \textbf{22.4\,G} & 8.58 & 53.37 & 19.39 & 0.6082 & 0.5012 \\
Revelio Video~\citep{lin2026revelio} & Pixel & 15.53 & 0.803 & 18.96 & 0.2044 & 7.20 & 4.33/5.00 & \textbf{2.33$\times$} & 25.7\,G & 8.40 & 58.73 & 31.71 & 0.6475 & 0.5153 \\
\rowcolor{klein9hi}
\textbf{\ours 3D-PAB (Ours)} & \textbf{Pixel} & \textbf{18.71} & \textbf{0.902} & \textbf{12.86} & \textbf{0.1041} & \textbf{4.80} & \textbf{5.00}/\textbf{5.00} & 1.01$\times$ & \textbf{22.4\,G} & \textbf{24.43} & \textbf{4.48} & \textbf{2.59} & \textbf{0.5399} & \textbf{0.3405} \\
\midrule
Revelio$^*$ Video~\citep{lin2026revelio} & Lat.$^*$ & 17.30 & 0.848 & 14.48 & 0.1635 & 6.81 & \textbf{5.00}/\textbf{5.00} & \textbf{2.33$\times$} & 25.7\,G & \textbf{26.12} & \textbf{3.87} & \textbf{2.54} & 0.6039 & 0.2932 \\
\rowcolor{klein4hi}
\textbf{ForceEdit$^*$ 3D-PAB$^*$ (Ours)} & \textbf{Lat.$^*$} & \textbf{18.94} & \textbf{0.902} & \textbf{12.29} & \textbf{0.1014} & \textbf{5.07} & 4.89/\textbf{5.00} & 1.00$\times$ & \textbf{22.4\,G} & 24.45 & 4.19 & 2.63 & \textbf{0.5013} & \textbf{0.2637} \\
\bottomrule
\end{tabular}
\end{adjustbox}
\end{table}

\section{Measured Preservation and Error Accumulation}
\label{app:measured}
\begin{figure*}[!htbp]
\centering
\includegraphics[width=\textwidth]{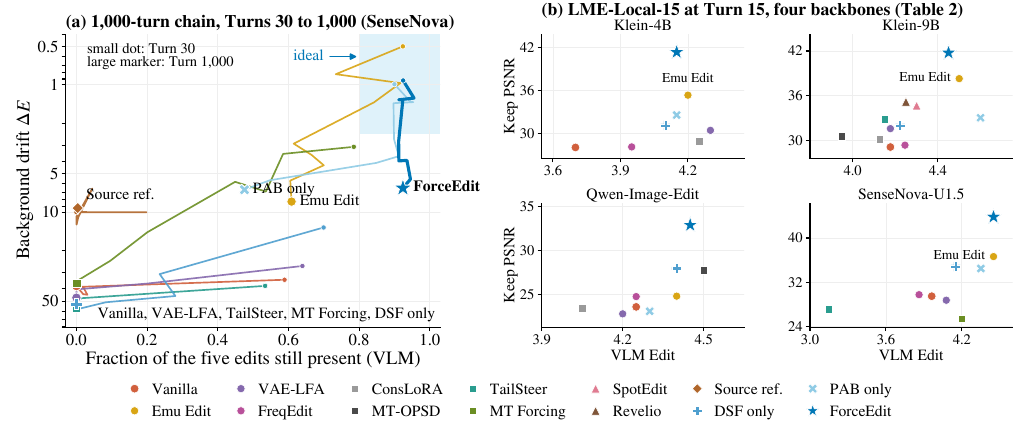}
\caption{\textbf{Preservation versus editing, measured.} (a)~On the 1,000-turn \sense chain, each method is traced from Turn~30 to Turn~1,000 by the fraction of its five edits that a VLM still finds (x) and by the drift of unedited pixels (y). Unanchored editors lose both, source referencing keeps the background only by undoing every edit, and pixel copying slowly loses edits; \ours keeps its edits with low drift. (b)~At Turn~15 of LME-Local-15, \ours has the highest keep PSNR on all four backbones at a VLM edit score close to the best (values from Table~\ref{tab:public}; coinciding markers are shifted slightly sideways).}
\label{fig:dual_axis_real}
\end{figure*}
\begin{table}[!htbp]
\centering
\caption{\textbf{Measured accumulation of the background color shift on LME-Local-15.} For each backbone and method: median $|\boldsymbol{\mu}_{15}|$ (uniform CIE-Lab shift of unedited pixels at Turn~15), median log--log slope of $|\boldsymbol{\mu}_E|$ over turns, and mean cosine between consecutive per-turn shifts ($>0$: the shift keeps its direction; $<0$: it reverses). Chains whose unedited area is below 15\% are excluded.}
\label{tab:error_stats}
\setlength{\tabcolsep}{3.2pt}
\footnotesize
\begin{tabular}{@{}lcccccccccccc@{}}
\toprule
 & \multicolumn{3}{c}{\klein} & \multicolumn{3}{c}{\kleinnine} & \multicolumn{3}{c}{\qwen} & \multicolumn{3}{c}{\sense} \\
\cmidrule(lr){2-4}\cmidrule(lr){5-7}\cmidrule(lr){8-10}\cmidrule(lr){11-13}
\textbf{Method} & $|\boldsymbol{\mu}_{15}|$ & Slope & Cos. & $|\boldsymbol{\mu}_{15}|$ & Slope & Cos. & $|\boldsymbol{\mu}_{15}|$ & Slope & Cos. & $|\boldsymbol{\mu}_{15}|$ & Slope & Cos. \\
\midrule
Vanilla & 8.36 & 0.48 & +0.55 & 8.54 & 0.77 & +0.36 & 8.75 & 0.67 & +0.22 & 16.54 & 0.89 & +0.96 \\
Emu Edit & 3.67 & 0.61 & +0.42 & 1.85 & 1.12 & +0.18 & 11.55 & 1.63 & -0.04 & 0.46 & 0.66 & +0.69 \\
VAE-LFA & 4.14 & 0.20 & -0.15 & 3.18 & 0.39 & +0.13 & 6.51 & 0.51 & +0.05 & 5.87 & 0.31 & +0.06 \\
FreqEdit & 8.34 & 0.45 & +0.56 & 9.95 & 0.73 & +0.37 & 9.21 & 0.69 & +0.26 & 16.35 & 0.88 & +0.96 \\
ConsLoRA & 8.61 & 0.67 & +0.46 & 9.16 & 0.75 & +0.45 & 9.80 & 0.71 & +0.23 & -- & -- & -- \\
TailSteer & -- & -- & -- & -- & -- & -- & -- & -- & -- & 8.00 & 0.98 & +0.57 \\
MT Forcing & -- & -- & -- & -- & -- & -- & -- & -- & -- & 2.18 & 0.42 & -0.16 \\
DSF only & 5.00 & 0.40 & +0.44 & 7.39 & 0.72 & +0.41 & 7.51 & 0.78 & +0.48 & 5.47 & 0.71 & +0.49 \\
PAB only & 3.35 & 0.17 & -0.34 & 3.12 & 0.23 & -0.25 & 8.66 & 0.74 & -0.20 & 1.42 & -0.01 & -0.33 \\
\midrule
\textbf{\ours} & 2.13 & -0.02 & -0.27 & 2.26 & 0.01 & -0.16 & 0.47 & 0.08 & -0.33 & 0.25 & 0.06 & -0.43 \\
\bottomrule
\end{tabular}
\end{table}

\end{document}